\documentclass{midl} 

\usepackage{pgfplots}
\usepackage{caption}
\usepgfplotslibrary{groupplots}
\pgfplotsset{compat=1.18}
\definecolor{stockc}{HTML}{9E9E9E}
\definecolor{condc}{HTML}{2F4F6F}  
\usepackage{mwe} 
\usepackage{xcolor}
\newcommand{\ie}{i.e.\@\xspace}
\newcommand{\eg}{e.g.\@\xspace}

\newcommand{\nothing}[1]{#1}
\usepackage{hyperref}
\usepackage{xcolor}
\usepackage[most]{tcolorbox}
\usepackage{booktabs}
\usepackage{amssymb}
\usepackage{booktabs,longtable,array}
\newif\ifshowmarkers
\showmarkerstrue

\usepackage{twemojis}
\usepackage{pgfplots}
\usepgfplotslibrary{groupplots}
\pgfplotsset{compat=1.17}
\definecolor{genc}{HTML}{4C78A8}   
\definecolor{domc}{HTML}{E08A2E}   
\definecolor{oursc}{HTML}{C0392B}  

\usepackage{tikz}
\usetikzlibrary{positioning,arrows.meta,calc,fit,backgrounds}
\usepackage{xcolor}
\definecolor{s0}{HTML}{E8E8E8}
\definecolor{s1}{HTML}{D6E6F5}
\definecolor{s2}{HTML}{A9CBE8}
\definecolor{s3}{HTML}{6FA3D2}
\definecolor{edge}{HTML}{2F4F6F}
\definecolor{humanbg}{HTML}{FFF4E0}
\definecolor{humanedge}{HTML}{C08A2E}
\newcommand{\keychip}[1]{{\setlength{\fboxsep}{2pt}\fcolorbox{edge}{white}{\scriptsize\sffamily #1}}}

\jmlrvolume{-- Under Review}
\jmlryear{2027}
\jmlrworkshop{Full Paper -- MIDL 2027 submission}
\editors{Under Review for MIDL 2027}

\title[VetDINOv3]{VetDINOv3: Specialising on Vet Data to Generalise To Human Radiographs}

\midlauthor{
\Name{Nicole McNally\nametag{$^{1}$}}
\orcid{0009-0009-0112-9758}
\Email{nicole.mcnally@effem.com}\\
\Name{Xiaoli Qiao\nametag{$^{1}$}}
\orcid{0009-0002-6992-9283}\\
\Name{Tim Elsner\nametag{$^{2}$}}
\orcid{0000-0003-1309-8003}\\
\Name{Andre Dourson\midljointauthortext{Equal contribution}\nametag{$^{1}$}}
\orcid{0009-0007-1721-6472}\\
\Name{Michael Fitzke\midlotherjointauthor\nametag{$^{1}$}}
\orcid{0009-0009-5849-1336}\\
\addr $^{1}$ Mars Petcare, \addr $^{2}$ Vyyo AI
}

\begin{document}

\maketitle

\begin{abstract}
Recent advances in (medical) computer vision have largely been driven by increasing computational resources, foregoing explicit inductive biases. Explicit inductive data-aware biases and regularisation are now often left to data-scarce regimes. In specialised domains such as veterinary radiology, however, where tens of millions of images are available despite limited domain diversity, neither strategy alone may be optimal.
In this work, we combine both paradigms, and show the effectiveness of using the generalist, domain-agnostic, and mostly bias-free pre-training paradigm of DINO, followed by a domain-specific adaptation. For this, we introduce additional data-specific biases and regularisation that help our model to move from pixels towards semantics in veterinary radiology tasks. This specialisation encourages our model to develop a stronger anatomical understanding, leading away from pixels and to a more semantic features.
Our resulting model outperforms both existing domain-specific approaches and generalists across downstream tasks. Initially counter-intuitive, our stronger guidance and data biases obtained through specialisation on our data, produce a model that even outperforms specialised human radiograph approaches despite never seeing human radiographs.
These findings show that general-purpose scaling principles and carefully designed domain-specific inductive biases are complementary rather than competing strategies.
\end{abstract}

\begin{keywords}
Self-supervised learning, Veterinary radiology, Visual representation learning, Domain-specific inductive biases, Multi-view learning, Anatomical priors
\end{keywords}












\begin{figure}[htbp]
    \centering
    \definecolor{cGen}{HTML}{8C8C8C}   
    \definecolor{cHum}{HTML}{4C72B0}   
    \definecolor{cVet}{HTML}{DD8452}   
    \definecolor{cOurs}{HTML}{C44E52}  
    \begin{minipage}[c]{0.38\linewidth}
        \centering
        \begin{minipage}[t]{0.49\linewidth}
            \centering
            \includegraphics[width=0.95\linewidth]{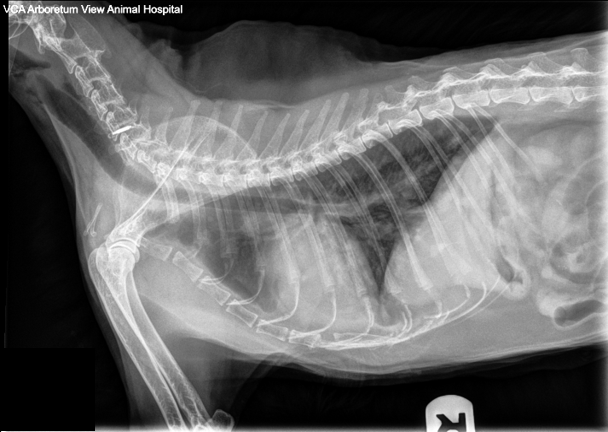}
            \par\smallskip
            {\scriptsize Original Image}
        \end{minipage}\hfill
        \begin{minipage}[t]{0.49\linewidth}
            \centering
            \includegraphics[width=0.95\linewidth]{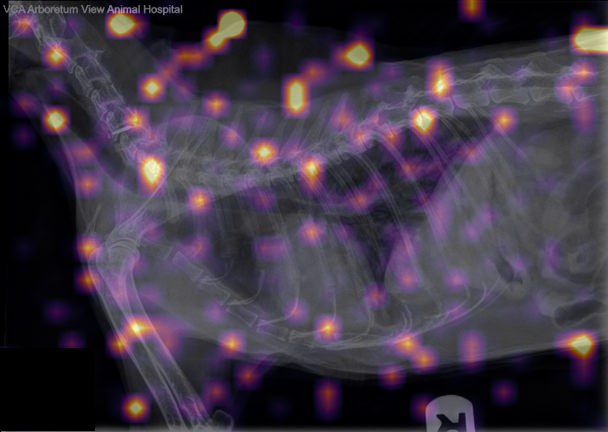}
            \par\smallskip
            {\scriptsize DINOv3, Baseline}
        \end{minipage}
        \par\smallskip
        \begin{minipage}[t]{0.49\linewidth}
            \centering
            \includegraphics[width=0.95\linewidth]{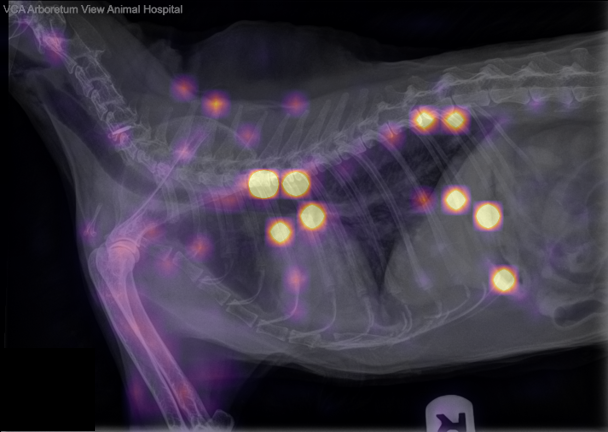}
            \par\smallskip
            {\scriptsize Ours, Single-view}
        \end{minipage}\hfill
        \begin{minipage}[t]{0.49\linewidth}
            \centering
            \includegraphics[width=0.95\linewidth]{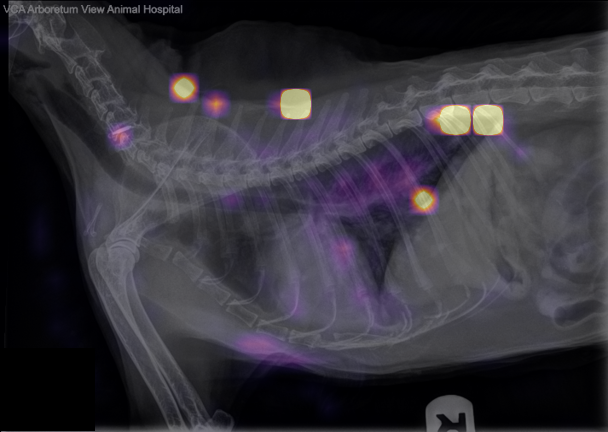}
            \par\smallskip
            {\scriptsize Ours, Multi-view}
        \end{minipage}
    \end{minipage}\hfill
    \begin{minipage}[c]{0.42\linewidth}
        \centering
        \resizebox{\linewidth}{!}{%
        \begin{tikzpicture}
        \begin{axis}[
            width=7.2cm, height=6.4cm,
            xmode=log, xmin=0.05, xmax=100,
            ymode=log, ymin=1,    ymax=15,
            xtick={0.1,1,10,100},
            ytick={1,2,5,10},
            xticklabels={}, yticklabels={},
            major tick length=0pt,
            minor tick length=0pt,
            xlabel={Veterinary retrival},
            ylabel={Human retrival},
            label style={font=\small},
            grid=major, grid style={gray!15},
            axis line style={gray!60},
            clip=false,
            legend style={font=\scriptsize, at={(0.5,1.03)}, anchor=south,
                          draw=none, legend columns=4, column sep=3pt},
            legend cell align=left,
            every node near coord/.append style={font=\scriptsize},
        ]

        \addplot[only marks, mark=*, mark size=2.4pt, color=cGen,
                 nodes near coords, point meta=explicit symbolic,
                 visualization depends on={value \thisrow{anchor}\as\anc},
                 every node near coord/.append style={anchor=\anc, text=cGen!80!black}]
            table[x=x, y=y, meta=label, row sep=\\] {
            x     y     label     anchor \\
            0.7   2.0   DINOv3-L  west   \\
        };
        \addlegendentry{Generalist}

        \addplot[only marks, mark=square*, mark size=2.2pt, color=cHum,
                 nodes near coords, point meta=explicit symbolic,
                 visualization depends on={value \thisrow{anchor}\as\anc},
                 every node near coord/.append style={anchor=\anc, text=cHum!80!black}]
            table[x=x, y=y, meta=label, row sep=\\] {
            x     y     label       anchor \\
            0.1   4.9   RAD-DINO    west   \\
            11.5  10.6  MedSigLIP   north  \\
        };
        \addlegendentry{Human specialist}

        \addplot[only marks, mark=diamond*, mark size=2.8pt, color=cVet,
                 nodes near coords, point meta=explicit symbolic,
                 visualization depends on={value \thisrow{anchor}\as\anc},
                 every node near coord/.append style={anchor=\anc, text=cVet!80!black}]
            table[x=x, y=y, meta=label, row sep=\\] {
            x     y     label     anchor \\
            59.2  2.7   VET-DINO  east   \\
        };
        \addlegendentry{Vet specialist}

        \addplot[only marks, mark=star, mark size=4pt, line width=1.1pt, color=cOurs,
                 nodes near coords, point meta=explicit symbolic,
                 visualization depends on={value \thisrow{anchor}\as\anc},
                 every node near coord/.append style={anchor=\anc, text=cOurs, font=\scriptsize\bfseries}]
            table[x=x, y=y, meta=label, row sep=\\] {
            x     y     label   anchor \\
            98.9  10.6  Ours    east   \\
        };
        \addlegendentry{Ours}

        \node[font=\scriptsize\itshape, text=cOurs, align=right, anchor=north east]
            at (axis cs:99,9.3) {no human radiographs\\seen in training};

        \end{axis}
        \end{tikzpicture}%
        }
    \end{minipage}\hfill
    \begin{minipage}[c]{0.18\linewidth}
        \centering
        \includegraphics[width=0.95\linewidth]{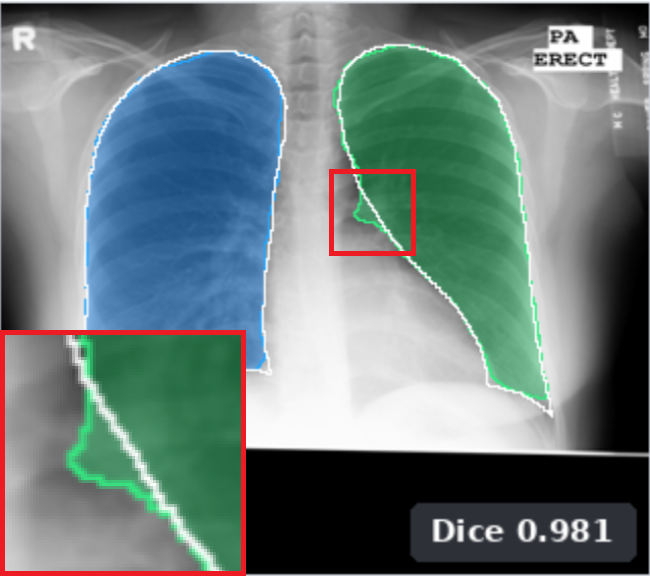}
        \par\smallskip
        {\scriptsize Google MedSigLIP}
        \par\smallskip
        \includegraphics[width=0.95\linewidth]{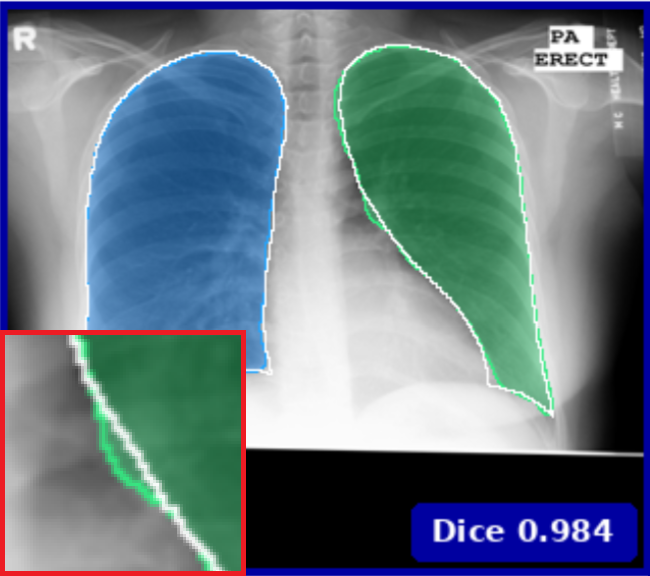}
        \par\smallskip
        {\scriptsize Ours}
    \end{minipage}

    \captionsetup{
        font=small,
        justification=raggedright,
        singlelinecheck=false
    }
    \caption{
        \textbf{Specialisation enhances feature quality and helps generalisation.}
        Leveraging studies, \ie multiple views, provides additional semantic context.
        Our approach yields clearer and better anatomical features, visualized through final-layer CLS-to-feature-token attention (left). The resulting anatomical understanding even translates to human radiology (centre, top-1 retrieval, log scale).
        The resulting patch-wise features allow more precise human segmentation, despite our model never specialising on human images (right).
    }
    \label{fig:qualitative_results}
\end{figure}
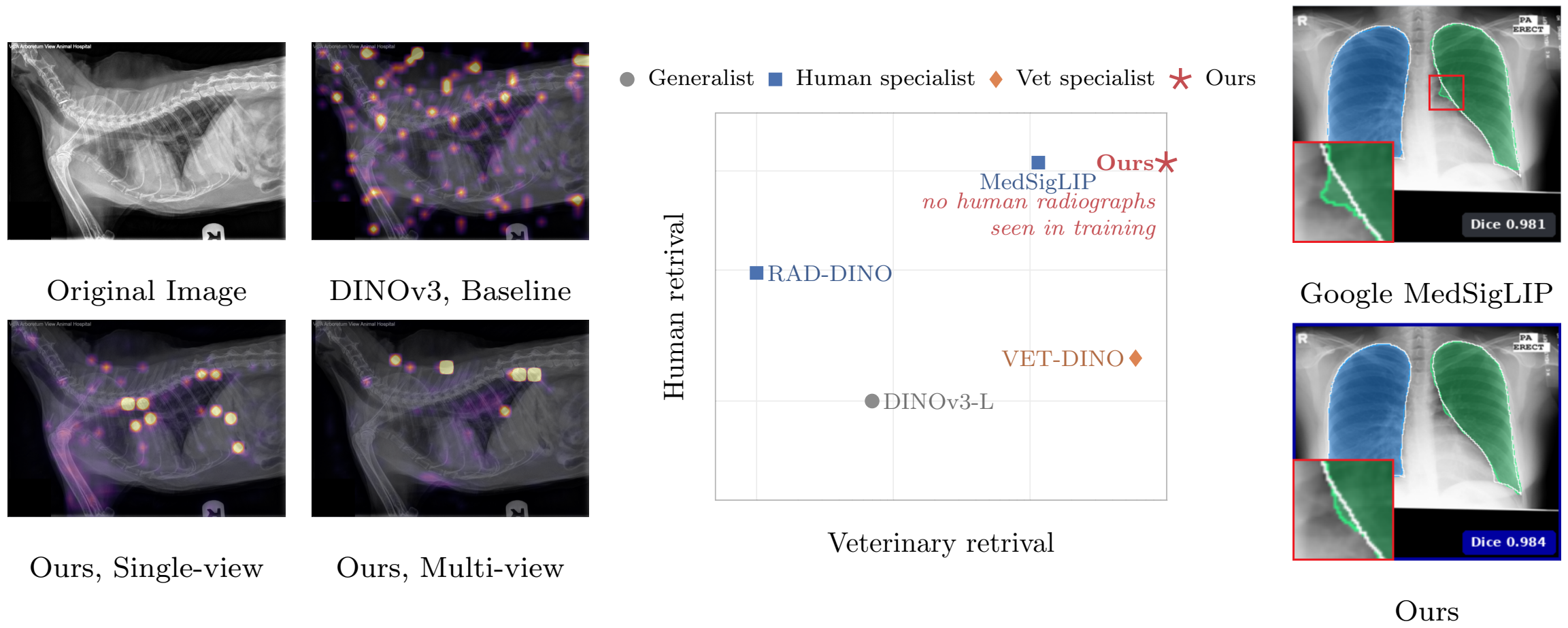

\section{Introduction}
General-purpose self-supervised learning has emerged as a leading paradigm for visual representation learning, with approaches such as SimCLR \cite{simCLR}, masked autoencoders \cite{mae}, and the DINO family \cite{dino} demonstrating the effectiveness of learning transferable visual features without explicit supervision. Much of this progress has been driven by scaling training data and computational resources while reducing explicit inductive biases and assumptions about the underlying data. \textbf{Fewer biases and data priors have been the key to better generalisation.} This development is consistent with the ``Bitter Lesson'' \cite{bitter}, according to which general-purpose methods that leverage increasing resources ultimately tend to outperform approaches that rely heavily on human knowledge. The recent progression from DINOv2 \cite{dinov2} to DINOv3 \cite{dinov3} further illustrates this paradigm, with substantial improvements driven largely by increased data and computational scale.

While adapting general-purpose foundation models to domain-specific data has become common practice \cite{Azizi_2021_ICCV, ilse2025data, perez2025exploring, wu2025medical}, less attention has been paid to explicitly \textit{reintroducing} domain- and data specific inductive biases that have been deliberately reduced through architectural and regularisation choices during generalist pre-training. Such biases are instead typically associated with specialised approaches operating in data-scarce regimes, where exploiting known structures and properties of the data can compensate for the limited number of available training examples \cite{yan2022sam, fu2022anatomy, battaglia2018relational}. This leaves a relatively unexplored regime between the two paradigms: domains in which substantial quantities of training data are available, but in which the diversity of the data remains limited and its underlying structure is well understood. (Veterinary) Radiology is a particularly suitable example of this regime.

Our approach is loosely inspired by how radiologists acquire their expertise: medical professionals typically accumulate around two decades of general visual experience before building upon this foundation through specialised, strongly supervised training in the interpretation of radiographs. Rather than learning features from scratch, they refine their existing visual understanding through domain-specific knowledge and supervision.

We demonstrate that this training recipe substantially outperforms both generalist and specialist models in veterinary radiology. Remarkably, \textit{despite never having encountered human radiographs during specialisation}, our final model learns representations that \textbf{outperform even specialised human radiology models}. Against initial intuition, this shows that \textbf{proper re-introduction of data-given biases and priors can help with generalisation}. We hypothesise that our view-based training objective, as it encourages the model to map corresponding anatomical regions across different views to consistent representations, moves beyond pixel-level similarities. The resulting deeper  understanding of anatomy yields representations that are more robust to cross-species domain shifts: Specialisation can bring deeper understanding and hence generalises better to other domains.
%
%
\section{Related Work}
Our method uses a general-purpose pre-trained model (first section) to fine-tune a domain-specific expert (second section) using semantic variability to attain cross-domain generalisation (third section). Hence, these are the parts of related work we cover. A more detailed overview can be found in App.~ \ref{app:rw}.

\textbf{General-purpose pre-training.}
Self-supervised learning produces transferable visual representations through several routes: contrastive objectives \cite{simCLR, he2020momentum}, joint-embedding methods that need no negatives \cite{grill2020bootstrap, caron2020unsupervised, zbontar2021barlow, bardes2021vicreg}, self-distillation \cite{dino, zhou2021ibot, dinov2, darcet2024vision, dinov3, dinomx}, and masked or latent prediction \cite{mae, beit, xie2022simmim, assran2023self, balestriero2025lejepa, el2024scalable}. Scaling data and model capacity is a main driver of transferability in both vision-only and image-text pre-training \cite{fan2025scaling, zhai2022scaling, dehghani2023scaling, sun2017revisiting, kolesnikov2020big, zhai2023sigmoid, radford2021learning}, in conjunction with fewer biases following the ``Bitter Lesson'' \cite{bitter}. However, while powerful, these models still fall short in specialised medical domains \cite{liu2025does, baharoontowards}.

\textbf{Domain-specific medical training.}
Other approaches specialise existing general-purpose encoders to medical images through continued self-supervised pre-training \cite{rodas2025diet, li2025meddinov3}. This mirrors domain-adaptive pre-training in NLP \cite{gururangan2020don}. Large-scale medical pre-training improves downstream performance and data efficiency \cite{perez2025exploring, azizi2021big, azizi2023robust}, and has produced dedicated foundation models in radiology \cite{saporta2026curia, dancette2025curia, damron2026dale} and pathology \cite{chen2024towards, vorontsov2024foundation, filiot2024phikon, alber2025atlas, alber2026atlas, karasikov2025training, xu2024whole, zimmermann2024virchow2}. Veterinary imaging, by contrast, remains largely underexplored \cite{celniak2023improving, dourson2025vet}.

\textbf{Semantic variability and cross-domain generalisation.}
Hand-crafted augmentations change only low-level appearance \cite{simCLR, cubuk2019autoaugment}. Semantic augmentation \cite{wang2019implicit, trabucco2024effective} and multiple natural observations of the same entity \cite{tschannen2020self, tian2020contrastive, sermanet2018time, azizi2021big, dourson2025vet} instead build invariance to high-level variation. Robustness to distribution shift depends mainly on the diversity and coverage of the training data rather than on its size \cite{gulrajani2020search, zhou2022domain, fang2022data, miller2021accuracy, mayilvahanan2024does}. Too little variability encourages shortcut learning, for example on site- or device-specific artefacts in radiology \cite{geirhos2020shortcut, zech2018variable, degrave2021ai}. Prior work specialises general-purpose models for medicine, and has used veterinary-to-human transfer only as a pre-training source for data-scarce tasks \cite{celniak2023improving}. We ask the reverse question: whether specialising on a structurally rich domain with large inter-species variability, namely veterinary radiographs, improves representations beyond that domain, including on human X-rays.
\section{Adapting DINOv3 to Tens of Millions of Vet Radiographs}\label{sec:method}
\begin{figure*}[t]
\centering
\resizebox{!}{0.3\textheight}{%
\begin{tikzpicture}[
    font=\sffamily,
    stage/.style={draw=edge, line width=0.8pt, rounded corners=4pt,
                  minimum width=4.2cm, minimum height=2.6cm,
                  align=center, text width=3.9cm, inner sep=4pt},
    arr/.style={-{Stealth[length=3mm]}, line width=1.2pt, draw=edge},
    lane/.style={font=\sffamily\small\bfseries, rotate=90, anchor=south},
    img/.style={inner sep=0pt, draw=edge, line width=0.4pt},
    imglabel/.style={anchor=north, font=\sffamily\scriptsize\itshape, text=gray},
    analog/.style={text=humanedge, font=\sffamily\scriptsize\itshape},
  ]

  \node[stage, fill=s0] (S0) {%
    {\bfseries Stage 0}\\[-1pt] {\small DINOv3 init}\\[1pt]
    {\scriptsize\itshape\textcolor{humanedge}{$\approx$ educated adult}}\\[3pt]
    \scriptsize generalist backbone,\\ no domain assumptions\\[3pt]
    \textcolor{edge}{\itshape goal: general visual features}};

  \node[stage, fill=s1, right=0.9cm of S0] (S1) {%
    {\bfseries Stage 1}\\[-1pt] {\small Learning to read}\\[1pt]
    {\scriptsize\itshape\textcolor{humanedge}{$\approx$ medical student}}\\[3pt]
    \keychip{multi-view objective}\\[1pt]
    \keychip{anatomy-conditioned crops}\\[3pt]
    \textcolor{edge}{\scriptsize\itshape goal: domain knowledge, view invariance}};

  \node[stage, fill=s2, right=0.9cm of S1] (S2) {%
    {\bfseries Stage 2}\\[-1pt] {\small Consolidating}\\[1pt]
    {\scriptsize\itshape\textcolor{humanedge}{$\approx$ resident}}\\[3pt]
    \keychip{Gram anchoring}\\[3pt]
    \textcolor{edge}{\scriptsize\itshape goal: dense, high-quality\\patch features (not only CLS)}};

  \draw[arr] (S0) -- (S1);
  \draw[arr] (S1) -- (S2);

  \node[lane, text=edge] at ($(S0.west)+(-0.25,0)$) {Model};

  \node[img, anchor=north east] at ($(S0.south)+(-0.05,-0.5)$)
    {\includegraphics[width=1.25cm,height=1.25cm]{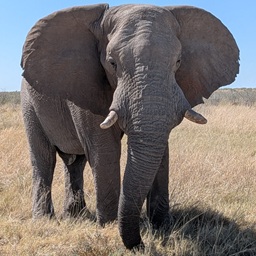}};
  \node[img, anchor=north west] at ($(S0.south)+(0.05,-0.5)$)
    {\includegraphics[width=1.25cm,height=1.25cm]{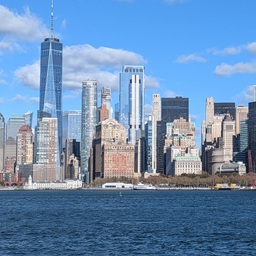}};
  \node[img, anchor=north east] at ($(S0.south)+(-0.05,-1.85)$)
    {\includegraphics[width=1.25cm,height=1.25cm]{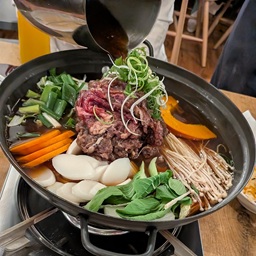}};
  \node[img, anchor=north west] at ($(S0.south)+(0.05,-1.85)$)
    {\includegraphics[width=1.25cm,height=1.25cm]{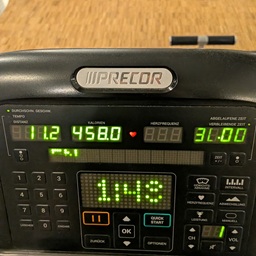}};

  \node[img, anchor=north east] (XL) at ($(S1.south)+(-0.05,-0.5)$)
    {\includegraphics[width=1.95cm]{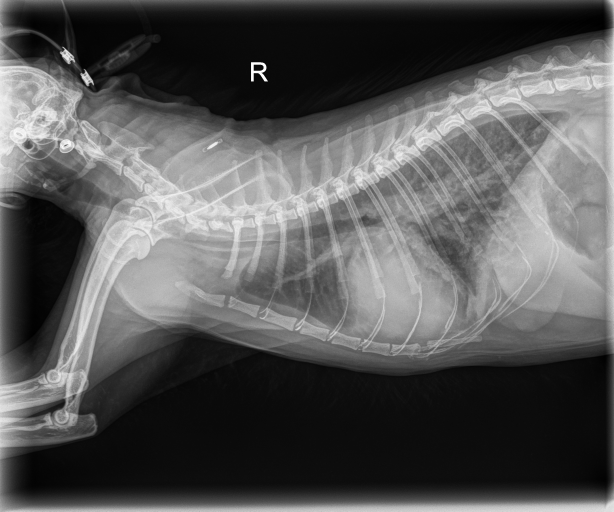}};
  \node[img, anchor=north west] (XR) at ($(S1.south)+(0.05,-0.5)$)
    {\includegraphics[width=1.95cm]{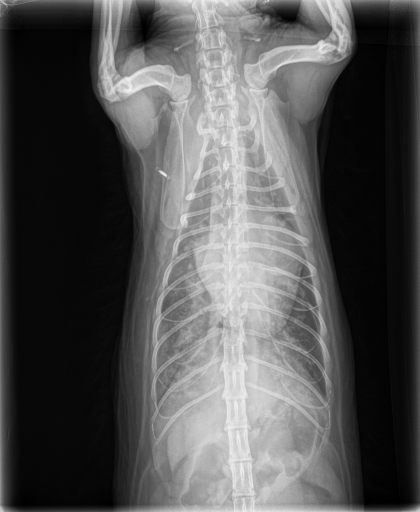}};
  \begin{scope}[shift={(XL.south west)},
                x={($(XL.south east)-(XL.south west)$)},
                y={($(XL.north west)-(XL.south west)$)}]
    \draw[green!70!black, line width=0.8pt] (0.47,0.26) rectangle (0.74,0.52);
    \node[anchor=north west, inner sep=0.5pt] at (0.47,0.52) {\twemoji[height=0.2cm]{red heart}};
    \draw[red, line width=0.8pt] (0.15,0.0) rectangle (0.41,0.26);
  \end{scope}
  \begin{scope}[shift={(XR.south west)},
                x={($(XR.south east)-(XR.south west)$)},
                y={($(XR.north west)-(XR.south west)$)}]
    \draw[green!70!black, line width=0.8pt] (0.49,0.29) rectangle (0.77,0.53);
    \node[anchor=north west, inner sep=0.5pt] at (0.49,0.53) {\twemoji[height=0.2cm]{red heart}};
   
    \node[font=\sffamily\scriptsize\bfseries, text=green!60!black]
    at ($(S1.south)+(-0.0,-0.15)$) {same representation};
    \node[font=\sffamily\scriptsize\bfseries, text=red]
    at ($(S1.south)+(-0.6,-1.0)$) {bad crop};
    
  \end{scope}

  \node[inner sep=0pt, anchor=north] at ($(S2.south)+(0,-0.5)$)
    {\includegraphics[width=3.6cm,height=3.6cm,keepaspectratio]{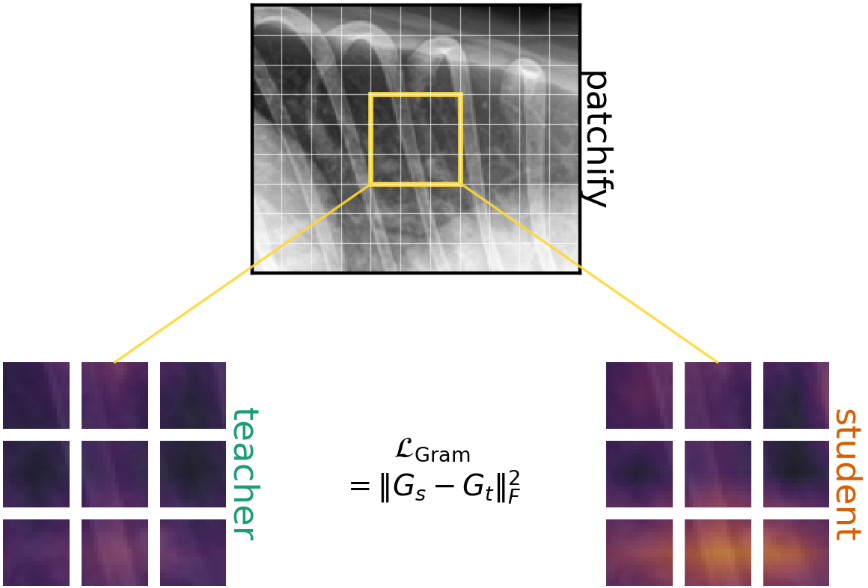}};

  \node[imglabel] at ($(S0.south)+(0,-3.2)$) {"learn to see"};
  \node[imglabel] at ($(S1.south)+(0,-3.2)$) {"learn to understand x-rays and what they mean"};
  \node[imglabel] at ($(S2.south)+(0,-3.2)$) {"features should look like this"};

  \node[lane, text=gray] at ($(S0.south west)+(-0.25,-1.8)$) {Data Prior};
\end{tikzpicture}}
\caption{\textbf{Training VetDINOv3 in three stages, loosely following radiologist training.}
Starting from a general-purpose DINOv3 backbone (Stage~0), the model first learns to read radiographs
from multi-view studies with anatomy-conditioned crops (Stage~1), then consolidates dense features via
Gram anchoring (Stage~2).}
\label{fig:stages}
\end{figure*}
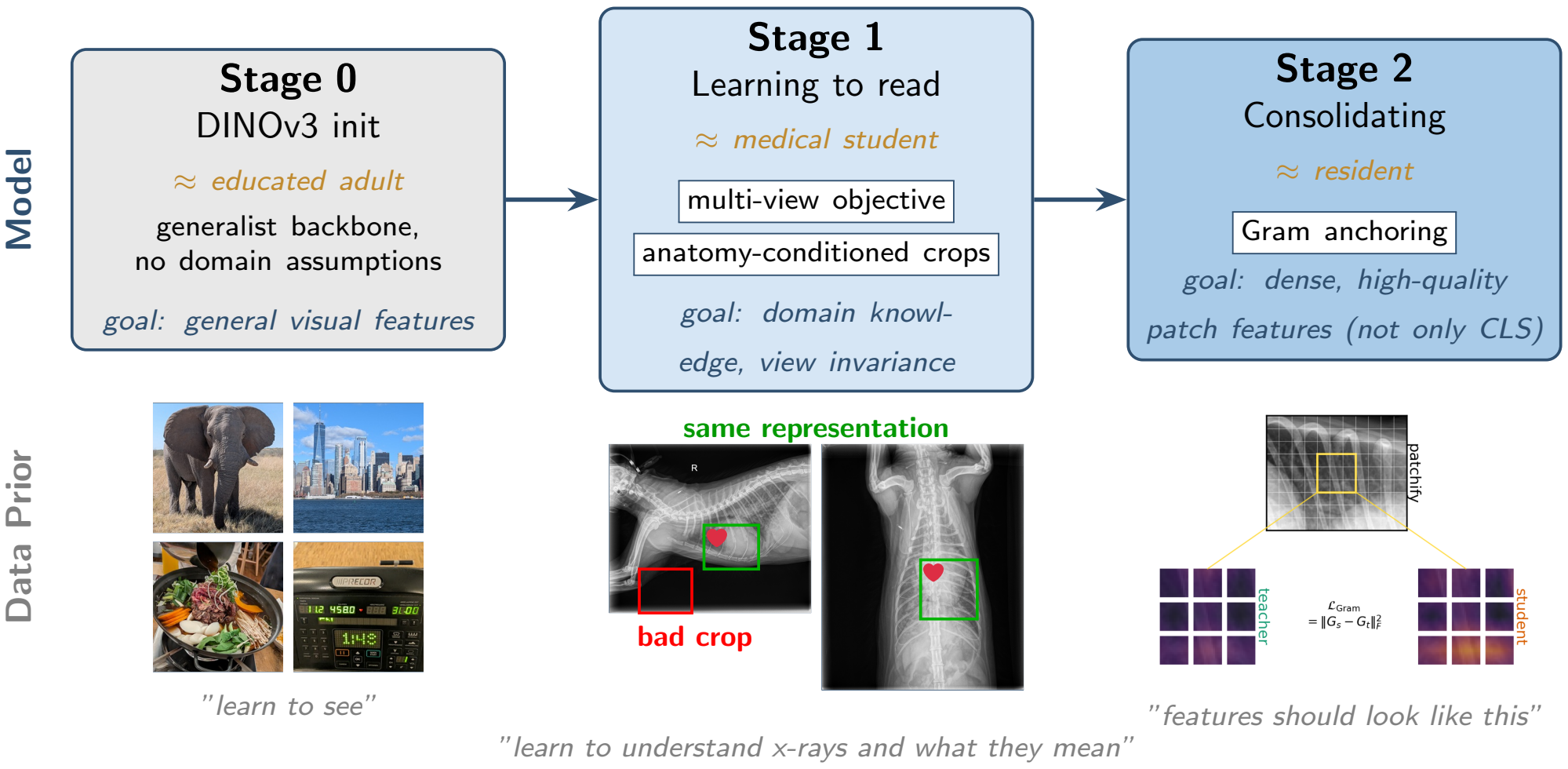

We adapt a general-purpose backbone to veterinary radiographs in successive stages, adding more domain-specific control in each stage (Fig.~\ref{fig:stages}). The staging loosely follows how a radiologist is trained: general visual experience comes first, domain-specific reading developed jointly with an anatomic understanding second, and consolidation of fine detail last. Note that we describe technical training detail, such as hyper parameters, in App. \ref{sec:training}.

\subsection{Stage 0: A Generalist Starting Point}
We start from the publicly released DINOv3 ViT-L/16 backbone \cite{dinov3}. Its training makes no assumptions about radiographs: it was trained on web images (including a small fraction of radiology images) without domain-specific priors, and its features are a general visual representation. In its training, a student network learns to match a teacher network on different views of the same image. The features it learns are strong enough that the model picks out relevant objects in images without ever being told what they are.

We keep only the backbone and re-initialise the DINO and iBOT projection heads. The training objective of all later stages is the DINOv3 stage-1 objective, \ie the DINO loss on the class token across two global and ten local crops \cite{dino}, the iBOT loss on masked patch tokens \cite{zhou2021ibot}, and the KoLeo regulariser \cite{dinov2}.

\subsection{Stage 1: Learning to Read Radiographs}
Stage 1 introduces two priors that are specific to radiology. Neither adds a new loss term. Both only change which image content the two global crops show, but drive our model towards better anatomical understanding: Different views give an even better training signal than different crops of the same image subject.

\textbf{Multi-view pairs.}
Vanilla DINO takes both global crops from one image, so the model only learns invariance to photometric and geometric augmentations. A radiographic study, however, contains several radiographs of the same patient taken from standardised projections (\eg lateral and ventrodorsal). Following VET-DINO \cite{dourson2025vet}, a training sample is therefore a study rather than an image: We draw two different radiographs of the study, take one global crop from each, and alternate the ten local crops between them. Studies with a single radiograph are excluded. The DINO loss now asks for the same representation of the same anatomy seen from different viewpoints. This enforces a more semantic view on the anatomic geometry of the images, going beyond what any pixel-based crop could achieve.

\textbf{Anatomy-conditioned global crops.}
Two global crops from two different projections may cover entirely different anatomy, for example the thorax in one view and the pelvis in the other, and the DINO loss then asks for one embedding of two unrelated structures, resulting in a bad training signal. The image position does not solve this: at the same pixel location, the two views of a study show the same anatomical structure only 13\% of the time. Additionaly, about 60\% of an average radiograph is background (collimation, air or table), \ie useless for a training signal to learn semantics. A radiologist does not compare non-matching or empty regions of two views either. We therefore condition the position of the global crops on anatomy.

Every training radiograph carries a $64\times64$ anatomy map with 124 classes (individual vertebrae and intervertebral spaces from C1 to the sacrum, left and right limb bones and joints, and thoracic and abdominal organs), predicted by an in-house Mask2Former segmentation model \cite{mask2former}. With probability $p=0.5$, we choose an anatomy class that is present in both radiographs of the pair with at least four grid cells each, and centre both global crops on it with a centre jitter of 0.1 of the crop size. Otherwise, the crops are placed as in stock DINO. Crop scale and aspect ratio are always drawn from the stock DINOv3 distribution, so conditioning changes only the location of a crop, not its size.

The class is drawn with probability proportional to its area for balance:  The label vocabulary resolves the spine into 55 of the 124 classes (each vertebra and each disc space), making a uniform probability heavily biased.
Conditioning keeps the anatomical overlap between the two global crops constant across crop scales and removes almost all pairs that share no anatomy at all (Fig.~\ref{fig:anatcrops}, Sec.~\ref{sec:ablations}).

\subsection{Stage 2: Consolidating Dense Features}
Long self-supervised training tends to favour the global class token at the expense of the dense patch features, which lose spatial locality over time \cite{dinov3, darcet2024vision}. Features hence become less useful for certain tasks and more difficult to interpret. Gram anchoring fixates the feature representations just enough to avoid collapse, while allowing enough degrees of freedom to improve.

We observed the same in stage 1: global probes plateau early, while dense probes peak and then drift slowly downwards (Sec.~\ref{sec:ablations}). Downstream tasks such as localisation and segmentation depend on exactly these patch features. Stage 2 therefore adds Gram anchoring \cite{dinov3}, which regularises the patch-to-patch similarity structure of the student towards that of an earlier model. 
As in DINOv3, the Gram teacher sees the crop at twice the resolution and its features are downsampled to the student's token grid. The loss constrains only the \emph{relative} relation between patches, so the features themselves remain free to improve.

Rather than using the last stage-1 checkpoint as the Gram teacher, we select the stage-1 checkpoint with the best dense features, measured as the mean of held-out anatomy mIoU at 256 and 512px and mass-localisation Dice (App.~\ref{sec:training} for details). 
\section{Evaluation}\label{sec:eval}
Self-supervised losses are hard to interpret and cannot be compared across objectives; anatomy-conditioned crops, for example, change the difficulty of the iBOT and DINO tasks in opposite directions. We therefore evaluate all models on downstream tasks only, to validate our three main findings: 
(i) large-scale general-purpose pre-training remains highly valuable in a domain with tens of millions of images; 
(ii) domain-specific priors, here multiple views of one study and anatomy-conditioned crops, add to it rather than compete with it;
(iii) our narrow expert domain focus does not mean we restrict our learned features, but rather enforce that the model has to develop an anatomical understanding. We show that features produced by our model, now less pixel-based and more oriented towards anatomy, are hence able to generalise to the human domain, outperforming human radiology models.

\textbf{Findings data.}
Classification is evaluated on 9,987 radiographs from studies not contained in any training release. Presence or absence of radiographic findings was extracted from the accompanying veterinary radiology reports with an LLM (OpenAI o3). We retain the 67 findings with at least 30 positive images.

\textbf{Baselines}
We compare against the generalist backbones DINOv2-L/14 \cite{dinov2} and DINOv3-L/16 and -H+/16 \cite{dinov3}, and against two domain-specific ones: RAD-DINO (ViT-B/14), trained on human chest radiographs \cite{perez2025exploring}, and VET-DINO-L/14, the multi-view recipe of \cite{dourson2025vet} scaled to ViT-L and 12M veterinary radiographs at 224\,px. For fine-tuning, we add RAPTOR-L/14, an in-house CLIP-style model trained on veterinary radiographs and their reports. All backbones use their own input normalisation and the same token grid ($16\times16$ or $32\times32$ tokens). We evaluate the EMA teacher.

\textbf{Frozen probes.}
For classification, we train a $k$NN classifier (cosine, $k{=}20$), logistic regression on mean-pooled tokens, and an \emph{attentive} probe (cross-attention over all patch tokens) on five random 70/30 splits shared by all backbones. We report macro AUROC (mean $\pm$ s.d.) and paired bootstrap 95\% confidence intervals for differences between backbones. Two dense probes test the patch features: \emph{mass localisation} (light head on the patch grid, 800 radiographs, Dice against rasterised bounding boxes) and \emph{anatomy segmentation} (per-patch linear classifier for the 124 anatomy classes of Sec.~\ref{sec:method}, 600 held-out studies, mIoU at 256 and 512\,px), both averaged over five seeds. Qualitative results in App.~\ref{fig:seg_qualitative}.

\textbf{Fine-tuning.}
We fully fine-tune each backbone on an image-level split of 6,064 / 1,479 / 1,491 images (train / calibration / test) with one shared, untuned recipe specified in App.~\ref{app:tech}. We report macro AUROC and AP over 3 seeds with paired bootstrap confidence intervals.

\textbf{Cross-view anatomical correspondence.}
Prior work assessed whether a model recognises the same anatomy in different views only qualitatively \cite{dourson2025vet} (results in App.~\ref{fig:anatomical_crop_selection}), we actually quantify it to show: Our model gets strong performance in matching parts from different view that have a highly different visual representation (see Fig.~\ref{fig:baseline}d). 

\subsection{Comparison with Generalist and Domain-Specific Encoders}\label{sec:comparison}
\begin{table}[t]
\centering
\small
\setlength{\tabcolsep}{3.5pt}
\caption{\textbf{VetDINOv3 embeddings outperform generalist and domain-specific encoders.} Frozen findings probes: macro AUROC over 67 findings on 9,987 radiographs, mean over 5 random 70/30 splits. Dice: mass localisation against rasterised boxes; mIoU: 124-class anatomy on 600 held-out studies at 256\,px. Fine-tuned: full fine-tuning, same recipe for every backbone, 3 seeds. Cross-view: top-1 anatomical correspondence on 2,000 held-out study pairs at a 32$\times$32 token grid, all anchors / exact vertebra / left--right bones (chance .044 / .006). DINOv2 pretrained on LVD-142M, DINOv3 on LVD-1689M. \textbf{Bold} indicates best.}
\label{tab:baselines}
\begin{tabular}{@{}lccccccccc@{}}
\toprule
 & \multicolumn{3}{c}{frozen AUROC} & \multicolumn{2}{c}{frozen dense} & fine-tuned & \multicolumn{3}{c}{cross-view top-1}\\
\cmidrule(lr){2-4}\cmidrule(lr){5-6}\cmidrule(lr){7-7}\cmidrule(l){8-10}
backbone & attn. & linear & kNN & Dice & mIoU & AUROC & all & vert. & sided \\
\midrule
\multicolumn{10}{@{}l}{\textit{Generalist}}\\
DINOv2-L/14   & .793 & .720 & .637 & .211 & .184 & .840 & .309 & .124 & .230 \\
DINOv3-L/16   & \nothing{.804} & .721 & .652 & .183 & .232 & .834 & \nothing{.340} & \nothing{.156} & \nothing{.249} \\
DINOv3-H+/16  & .802 & .726 & .654 & .180 & \nothing{.234} & -- & .318 & .152 & .242 \\
\midrule
\multicolumn{10}{@{}l}{\textit{Domain-specific}}\\
RAD-DINO B/14 & .763 & \nothing{.732} & .630 & .185 & .191 & .832 & .280 & .127 & .176 \\
VET-DINO-L/14 & .779 & .721 & \nothing{.690} & \nothing{.244} & .167 & .864 & .241 & .093 & .139 \\
\midrule
\multicolumn{10}{@{}l}{\textit{Ours}}\\
VetDINOv3-L   & \textbf{.833} & \textbf{.798} & \textbf{.699} & \textbf{.483} & \textbf{.361} & \textbf{.889} & \textbf{.478} & \textbf{.361} & \textbf{.323} \\
\bottomrule
\end{tabular}
\end{table}
\begin{figure}[t]
\centering
\begin{tikzpicture}
\begin{groupplot}[
    group style={group size=2 by 2, horizontal sep=1.6cm, vertical sep=1.5cm},
    width=0.47\linewidth, height=4.6cm,
    xtick=data,
    xticklabel style={font=\scriptsize},
    yticklabel style={font=\scriptsize, /pgf/number format/fixed, /pgf/number format/precision=2},
    label style={font=\small},
    enlarge x limits=0.3,
    grid=major, grid style={gray!20},
    every axis plot/.append style={only marks, thick, mark size=2.2pt,
      error bars/y dir=both, error bars/y explicit, error bars/error bar style={thin}},
    legend style={font=\scriptsize, draw=none, fill=none},
  ]
  \nextgroupplot[
      symbolic x coords={att,lin,knn},
      xticklabels={attentive, linear, kNN},
      ylabel={macro AUROC},
      ymin=0.60, ymax=0.85,
      title={\small (a) frozen probes, findings},
      legend to name=baselinelegend, legend columns=6,
      legend style={/tikz/every even column/.append style={column sep=6pt}},
    ]
    \addplot[genc, mark=square, xshift=-12.5pt] coordinates
      {(att,0.793) +- (0,0.005) (lin,0.720) +- (0,0.003) (knn,0.637) +- (0,0.007)};
    \addplot[genc, mark=o, xshift=-7.5pt] coordinates
      {(att,0.804) +- (0,0.003) (lin,0.721) +- (0,0.007) (knn,0.652) +- (0,0.008)};
    \addplot[genc, mark=triangle, xshift=-2.5pt] coordinates
      {(att,0.802) +- (0,0.005) (lin,0.726) +- (0,0.006) (knn,0.654) +- (0,0.003)};
    \addplot[domc, mark=diamond, xshift=2.5pt] coordinates
      {(att,0.763) +- (0,0.005) (lin,0.732) +- (0,0.003) (knn,0.630) +- (0,0.004)};
    \addplot[domc, mark=pentagon, xshift=7.5pt] coordinates
      {(att,0.779) +- (0,0.001) (lin,0.721) +- (0,0.005) (knn,0.690) +- (0,0.006)};
    \addplot[oursc, mark=*, xshift=12.5pt] coordinates
      {(att,0.833) +- (0,0.006) (lin,0.798) +- (0,0.008) (knn,0.699) +- (0,0.004)};
    \legend{DINOv2-L, DINOv3-L, DINOv3-H+, RAD-DINO, VET-DINO-L, VetDINOv3-L (ours)}
  \nextgroupplot[
      symbolic x coords={full,ten},
      xticklabels={100\% labels, 10\% labels},
      ylabel={macro AUROC},
      ymin=0.70, ymax=0.90,
      title={\small (b) fine-tuned, findings},
      enlarge x limits=0.5,
    ]
    \addplot[genc, mark=square, xshift=-12.5pt] coordinates
      {(full,0.840) +- (0,0.005) (ten,0.740) +- (0,0.002)};
    \addplot[genc, mark=o, xshift=-7.5pt] coordinates
      {(full,0.834) +- (0,0.001) (ten,0.723) +- (0,0.003)};
    \addplot[domc, mark=diamond, xshift=2.5pt] coordinates
      {(full,0.832) +- (0,0.001) (ten,0.729) +- (0,0.001)};
    \addplot[domc, mark=pentagon, xshift=7.5pt] coordinates
      {(full,0.864) +- (0,0.001) (ten,0.762) +- (0,0.008)};
    \addplot[oursc, mark=*, xshift=12.5pt] coordinates
      {(full,0.889) +- (0,0.002) (ten,0.793) +- (0,0.007)};
  \nextgroupplot[
      symbolic x coords={dice,a256,a512},
      xticklabels={mass Dice, mIoU 256\,px, mIoU 512\,px},
      ylabel={score},
      ymin=0, ymax=0.55,
      title={\small (c) frozen probes, dense},
    ]
    \addplot[genc, mark=square, xshift=-12.5pt] coordinates
      {(dice,0.211) +- (0,0.019) (a256,0.184) +- (0,0.004) (a512,0.181) +- (0,0.001)};
    \addplot[genc, mark=o, xshift=-7.5pt] coordinates
      {(dice,0.183) +- (0,0.023) (a256,0.232) +- (0,0.004) (a512,0.223) +- (0,0.005)};
    \addplot[genc, mark=triangle, xshift=-2.5pt] coordinates
      {(dice,0.180) +- (0,0.012) (a256,0.234) +- (0,0.005) (a512,0.233) +- (0,0.004)};
    \addplot[domc, mark=diamond, xshift=2.5pt] coordinates
      {(dice,0.185) +- (0,0.007) (a256,0.191) +- (0,0.004) (a512,0.186) +- (0,0.003)};
    \addplot[domc, mark=pentagon, xshift=7.5pt] coordinates
      {(dice,0.244) +- (0,0.037) (a256,0.167) +- (0,0.003) (a512,0.100) +- (0,0.002)};
    \addplot[oursc, mark=*, xshift=12.5pt] coordinates
      {(dice,0.483) +- (0,0.022) (a256,0.361) +- (0,0.005) (a512,0.325) +- (0,0.002)};
  \nextgroupplot[
      symbolic x coords={top,vert,sided},
      xticklabels={all anchors, vertebrae, sided bones},
      ylabel={cross-view top-1},
      ymin=0, ymax=0.55,
      title={\small (d) cross-view correspondence},
    ]
    \addplot[genc, mark=square, xshift=-12.5pt] coordinates
      {(top,0.309) (vert,0.124) (sided,0.230)};
    \addplot[genc, mark=o, xshift=-7.5pt] coordinates
      {(top,0.340) (vert,0.156) (sided,0.249)};
    \addplot[genc, mark=triangle, xshift=-2.5pt] coordinates
      {(top,0.318) (vert,0.152) (sided,0.242)};
    \addplot[domc, mark=diamond, xshift=2.5pt] coordinates
      {(top,0.280) (vert,0.127) (sided,0.176)};
    \addplot[domc, mark=pentagon, xshift=7.5pt] coordinates
      {(top,0.241) (vert,0.093) (sided,0.139)};
    \addplot[oursc, mark=*, xshift=12.5pt] coordinates
      {(top,0.478) (vert,0.361) (sided,0.323)};
    \addplot[gray, mark=-, mark size=14pt, thin] coordinates
      {(top,0.044) (vert,0.006) (sided,0.013)};
\end{groupplot}
\node[anchor=south] at ($(group c1r1.north)!0.5!(group c2r1.north)+(0,0.55cm)$)
  {\pgfplotslegendfromname{baselinelegend}};
\end{tikzpicture}
\caption{\textbf{Ours beats both generalist and domain-specific encoders on every task.}
(a)~Frozen probes on 9,987 radiographs with 67 report-derived findings, mean $\pm$ s.d. over 5 random splits. 
(b)~Full fine-tuning with one shared recipe, mean $\pm$ s.d.\ over 3 seeds; DINOv3-H+ was not fine-tuned
(c)~Mass localisation against rasterised boxes and 124-class anatomy segmentation on 600 held-out studies, frozen backbone, 5 seeds. 
(d)~Share of anchor patches whose most similar patch in another radiograph of the same study carries the same anatomy clas; grey bars: chance.
}
\label{fig:baseline}
\end{figure}
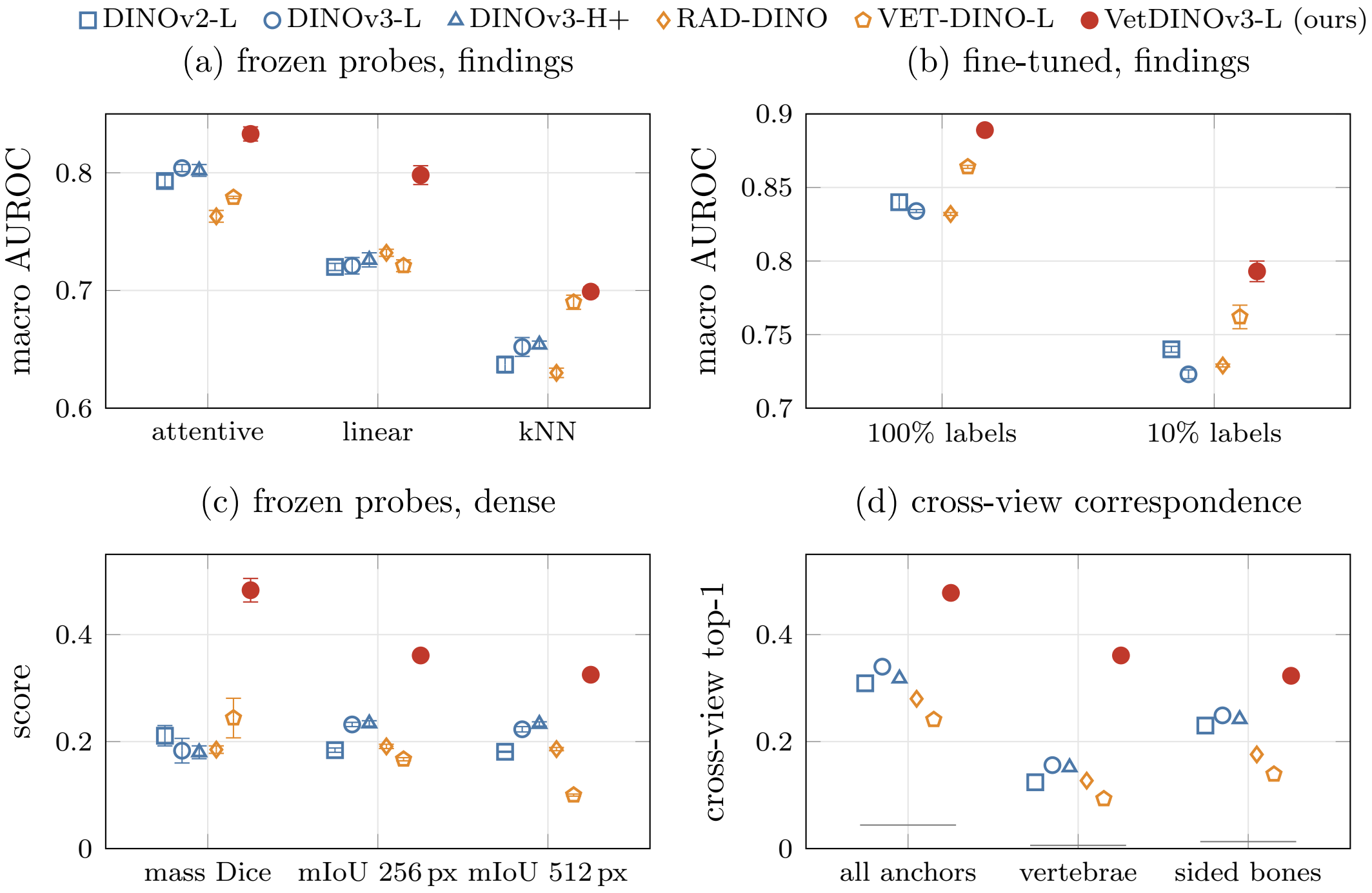
VetDINOv3-L outperforms every baseline on every task, with all paired 95\% confidence intervals excluding zero (Tables~\ref{tab:baselines} and \ref{tab:paired} (Appendix), Fig.~\ref{fig:baseline}). The gains are largest for the patch features: mass-localisation Dice roughly doubles, and on individual vertebrae our model matches more than twice as many anchors to the correct vertebra as any baseline. For frozen classification, the linear probe gains most, \ie the findings become considerably more linearly separable.
The advantage persists under full fine-tuning (App.~\ref{app:further_eval}, Table~\ref{tab:labeleff}), where our model also surpasses the report-supervised RAPTOR-L. With 10\% of the labels, it retains the largest share of its full-label performance and more than doubles the AP of DINOv3-L. This shows that a good initialisation matters most when labels are scarce.

\subsection{Ablations}\label{sec:ablations}
We ablate each stage with controlled ViT-L runs that differ only in the ablated component, generally showing strong benefits for all our components in training.
\begin{figure}[t]
\centering
\begin{tikzpicture}
\begin{groupplot}[
    group style={group size=2 by 1, horizontal sep=2.9cm},
    width=0.35\linewidth, height=4.6cm,
    xticklabel style={font=\scriptsize},
    yticklabel style={font=\scriptsize, /pgf/number format/fixed, /pgf/number format/precision=2},
    label style={font=\small},
    grid=major, grid style={gray!20},
    legend style={font=\scriptsize, draw=none, fill=none},
  ]
  \nextgroupplot[
      ybar, bar width=5.5pt,
      symbolic x coords={all,vert,sided,organ}, xtick=data,
      xticklabels={all anchors, vertebrae, sided bones, organs},
      xticklabel style={
          font=\scriptsize,
          rotate=15,
          anchor=east
      },
      ymin=0, ymax=0.50, ylabel={cross-view top-1},
      enlarge x limits=0.18,
      title={\small (a) cross-view correspondence, 512\,px},
      legend to name=mvlegend, legend columns=3,
      legend style={/tikz/every even column/.append style={column sep=6pt}},
      legend image code/.code={\draw[#1] (0cm,-0.1cm) rectangle (0.25cm,0.1cm);},
    ]
    \addplot[draw=genc, fill=genc!30] coordinates
      {(all,0.340) (vert,0.156) (sided,0.249) (organ,0.406)};
    \addplot[draw=black!60, fill=black!20] coordinates
      {(all,0.369) (vert,0.187) (sided,0.245) (organ,0.443)};
    \addplot[draw=oursc, fill=oursc] coordinates
      {(all,0.388) (vert,0.211) (sided,0.284) (organ,0.456)};
    \legend{DINOv3-L as released, single-view, multi-view}
  \nextgroupplot[
      symbolic y coords={xh,xl,knn,lin,att}, ytick={xh,xl,knn,lin,att},
      yticklabels={cross-view 512, cross-view 256, kNN, linear, attentive},
      enlarge y limits=0.15,
      xmin=-1, xmax=3.6, xtick={-1,0,1,2,3},
      xlabel={multi-view $-$ single-view (points)},
      title={\small (b) paired difference, 95\% CI},
      extra x ticks={0}, extra x tick labels={},
      extra x tick style={grid=major, grid style={black!60, thin}},
    ]
    \addplot[oursc, only marks, thick, mark=*, mark size=2.2pt,
             error bars/x dir=both, error bars/x explicit, error bars/error bar style={thick}]
      coordinates {
        (2.07,xh) += (0.17,0) -= (0.17,0)
        (2.32,xl) += (0.23,0) -= (0.23,0)
        (0.73,knn) += (0.48,0) -= (0.44,0)
        (-0.07,lin) += (0.52,0) -= (0.54,0)
        (0.22,att) += (0.51,0) -= (0.47,0)
      };
    \node[font=\scriptsize, anchor=west] at (axis cs:2.29,xh) {$+2.1$};
    \node[font=\scriptsize, anchor=west] at (axis cs:2.60,xl) {$+2.3$};
    \node[font=\scriptsize, anchor=west] at (axis cs:1.26,knn) {$+0.7$};
    \node[font=\scriptsize, anchor=west] at (axis cs:0.50,lin) {$-0.1$};
    \node[font=\scriptsize, anchor=west] at (axis cs:0.78,att) {$+0.2$};
\end{groupplot}
\node[anchor=south] at ($(group c1r1.north)!0.5!(group c2r1.north)+(0,0.55cm)$)
  {\pgfplotslegendfromname{mvlegend}};
\end{tikzpicture}
\caption{\textbf{Pairing different views of radiographs leads to better correspondences.} Same training specification. Single-view crops on the same image; for the multi-view arm, the two global crops come from two different radiographs of the same study (without additional anatomy conditioning).
(a)~Cross-view correspondence: share of anchor patches whose most similar patch in the other view carries the same anatomy class.
(b)~Paired study-level bootstrap for cross-view (macro AUROC over 67 findings).}
\label{fig:multiview}
\end{figure}
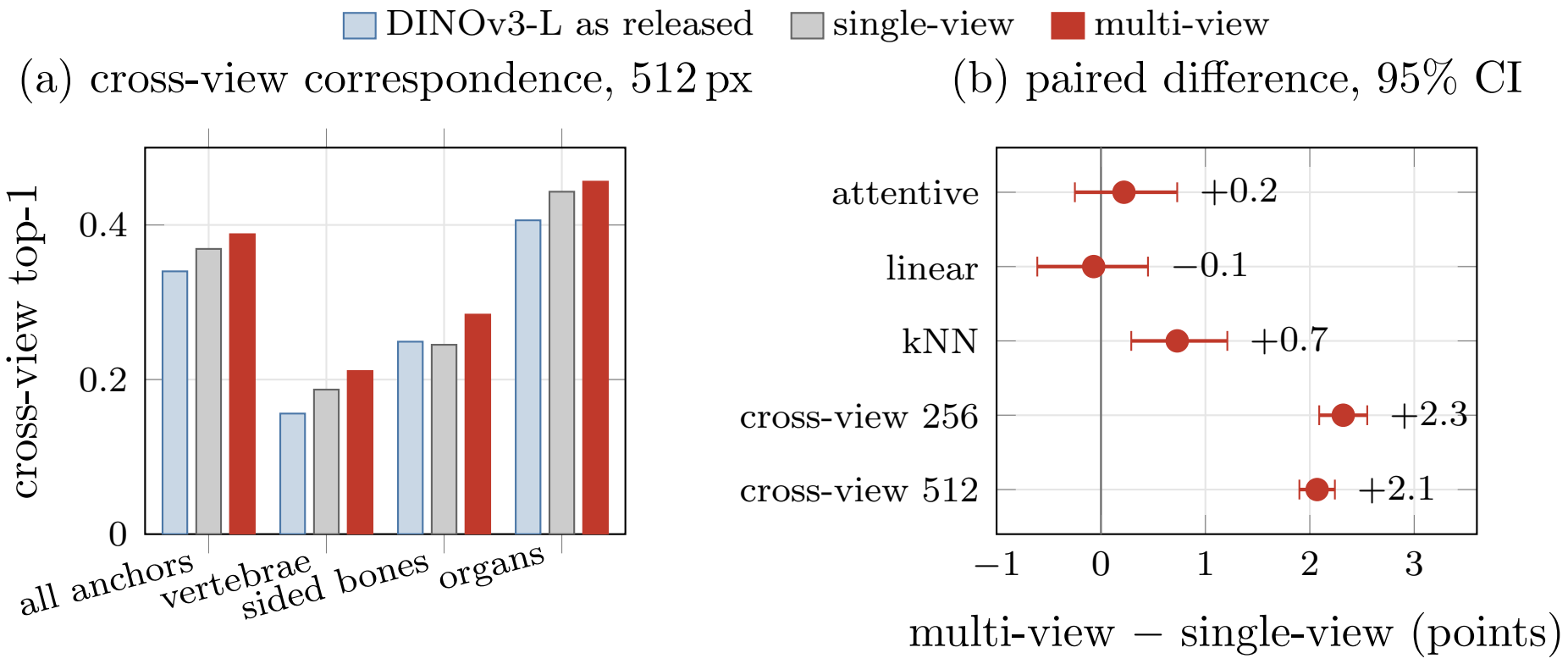
Training from scratch with the stage-1 recipe does worse than DINOv3 initialisation on every probe after 57.3M images, most clearly on dense features (Appendix, Fig.~\ref{fig:scratch}). In-domain training more than doubles mass Dice and adds 3 points to the attentive probe over the released backbone. Multi-view pairs improve cross-view correspondence by 2.1 points (95\% CI [+1.9, +2.2]) across all anatomy groups (Fig.~\ref{fig:multiview}), and they also improve mass Dice and kNN without changing the other findings probes. Anatomy-conditioned crops reduce the share of pairs with no shared anatomy from 8.7\% to 2.7\% (App.~\ref{app:further_eval}, Fig.~\ref{fig:anatcrops}). Stage 1 plateaus quickly, and continuing it on 70M images gains nothing. Gram anchoring (stage 2), by contrast, raises anatomy mIoU from 0.332 to 0.361 at 256\,px, and the attentive and linear probes by 1.1 and 1.4 points. Adding a high-resolution stage (512/640\,px, 41M images) leaves the frozen probes at or below stage 2, costs 1.7 points of cross-view correspondence and gives only a small per-finding AP gain (App.~\ref{app:highres}).
\subsection{Transfer to Human Radiology}\label{sec:human}
We aim to show that our veterinary training recipe does not turn our model into an overspecialised expert, but that our added priors steer the strong generalist pre-training into a direction that carries over to an unseen domain. We therefore evaluate VetDINOv3-L, \textbf{which has seen no human radiograph after its DINO pre-trianing}, on three public human radiology benchmarks: 14-finding classification on NIH ChestX-ray14 \cite{wang2017chestx}
, musculoskeletal abnormality detection on MURA v1.1 \cite{rajpurkar2017mura}
, and pneumonia detection on RSNA Pneumonia \cite{shih2019augmenting} 
. We fine-tune VetDINOv3-L and, as matched control, its initialisation DINOv3-L \cite{dinov3} with the identical recipe on all training labels, and compare against the human medical encoder MedSigLIP-448 \cite{sellergren2026open} fine-tuned in-house, RAD-DINO \cite{perez2025exploring}, and published results.
%
Veterinary pretraining improves over its DINOv3-L initialisation on all three benchmarks (Table~\ref{tab:human}).
\begin{table}[t]
\centering
\small
\setlength{\tabcolsep}{4pt}
\caption{\textbf{Veterinary pretraining transfers to human radiology benchmarks.} ChestX-ray14: macro AUROC on the official test set; MURA: study-level Cohen's $\kappa$ on the official validation set; RSNA: AUROC on a patient-disjoint test split. Our runs are fully fine-tuned on all training labels, VetDINOv3 at 512\,px; the exact setup of each entry (ensembles, test-time augmentation) is given in App.~\ref{app:human}, Fig.~\ref{fig:sota}.}
\label{tab:human}
\begin{tabular}{@{}llccc@{}}
\toprule
 & & ChestX-ray14 & MURA & RSNA \\
model & pretraining data & AUROC & $\kappa$ & AUROC \\
\midrule
RAD-DINO B      & human chest X-rays   & .818 & --   & .906 \\
MedSigLIP-448   & human medical images & .832 & .690 & .913 \\
DINOv3-L                    & web images           & .828 & .703 & .911 \\
VetDINOv3-L (ours)                        & web $\to$ veterinary & .845 & \textbf{.760} & -- \\
VetDINOv3-L, 4-model ensemble (ours)      & web $\to$ veterinary & \textbf{.850} & -- & \textbf{.916} \\
\bottomrule
\end{tabular}
\end{table}

\textbf{Segmentation of human radiographs.} We also investigate segmentation, as it evaluates the patches of features directly. We train a DPT decoder \cite{ranftl2021vision} on each frozen backbone for bone fractures on FracAtlas \cite{abedeen2023fracatlas}, pneumothorax on SIIM-ACR \cite{sae2024automated}, lungs and heart on ChestX-ray14 with CheXmask labels \cite{gaggion2024chexmask}, and lungs on the Montgomery set \cite{jaeger2014two} (Fig.~\ref{fig:humanseg}). Lungs and heart are segmented almost perfectly by all models (Dice 0.95--0.98). The differences appear for small pathological structures: on the fracture and pneumothorax examples, VetDINOv3-L reaches Dice 0.756 and 0.664, while RAD-DINO and MedSigLIP miss both structures entirely. Further examples are given in App.~\ref{app:human}.
%
%

\textbf{Anatomical Correspondence Across Species}\label{sec:xspecies}
To show that our model truly learns to generalise anatomical knowledge through our priors, we demonstrate that a cardiac patch retrieves the heart in an orthogonal view of the same animal or human radiograph. We test this on 710 held-out canine thoracic studies with one lateral and one ventrodorsal view, and 710 frontal/lateral studies from Open-I \cite{demner2016preparing}, whose frontal (PA) views we segment with a public chest X-ray model \cite{cohen2020torchxrayvision}. For a heart patch in $A$, we retrieve the most similar patch in $B$ and count if it is cardiac. Human laterals have no masks, so there we use cycle consistency $A\!\to\!B\!\to\!A$. Baselines additionally include the image-text model MedSigLIP \cite{sellergren2026open}. All models use a $32\times32$ token grid (see App.~\ref{app:xspecies}). Details on how anatomical features are shared across species in App.~\ref{app:cross_spec}.

%
\textbf{Limitations.} Our proprietary dataset limits reproducibility. While our results demonstrate cross-species transfer, the individual contributions of domain-adaptive pre-training and anatomical priors remain difficult to disentangle.
\section{Conclusion}
General-purpose scaling and strong domain-specific inductive biases are complementary rather than competing strategies. The most effective recipe utilise both at different stages in training. Counter intuitive, proper specialisation to the domain builds a much richer understanding of a more general matter, in our case even allowing \textit{even better} generalisation to unknown domains like human radiographs.
For this work specifically, an already trained generalist model is turned into an expert, much as a person first learns to see and is then trained as a radiologist. We adapted the generalist DINOv3 to veterinary radiographs with domain-specific priors, including multi-view pairs and anatomy-conditioned crops, instead of simply scaling data and compute. 
This induces much stronger semantic knowledge and moves further away from raw pixel-based features and towards anatomical understanding. 

The features of our resulting model outperform those of both generalist and domain-specific encoders on multiple downstream tasks, and the strong performance even carries over to the untrained human radiology: Our model does not become overly specialised, but instead learns more semantically driven features that can carry over to other fields as well.

Even with tens of millions of images, a narrow domain can benefit from assumptions about its data that a generalist would usually avoid. Our work shows that this goes against a common fallacy of the Bitter Lesson in machine learning: It argues against encoding human knowledge \textit{in place of} scaling, not against using such knowledge to \textit{guide} the learning.

\bibliography{midl-samplebibliography}

\appendix
\section{Extended Related Work}\label{app:rw}
We review the literature along three axes relevant to our work: general-purpose pre-training, domain-specific medical training, and the role of semantic variability in cross-domain generalisation.

\paragraph{General-Purpose pre-training}

In \textbf{Self-supervised visual representation learning}, contrastive approaches such as SimCLR and MoCo enforce similarity between augmented views of the same image while distinguishing them from other samples \cite{simCLR, he2020momentum}, whereas subsequent joint-embedding methods relax the reliance on explicit negative samples through asymmetric prediction, clustering, redundancy reduction, or feature regularisation \cite{grill2020bootstrap, caron2020unsupervised, zbontar2021barlow, bardes2021vicreg}. Self-distillation methods such as DINO and iBOT employ teacher-student architectures to learn semantically meaningful global and dense local representations \cite{dino, zhou2021ibot}, with subsequent developments improving scalability, spatial feature quality, and the flexibility of the underlying training framework \cite{dinov2, darcet2024vision, dinov3, dinomx}. An alternative line of research learns visual representations by predicting unobserved image content, either directly in pixel space, through discrete visual tokens, or in a learned representation space \cite{mae, beit, xie2022simmim, assran2023self, balestriero2025lejepa, el2024scalable}.

Across these methodological directions, increasing the \textbf{Scaling visual representation learning} of training data and model capacity has emerged as a central driver of representation quality and downstream transferability \cite{fan2025scaling, zhai2022scaling, dehghani2023scaling, sun2017revisiting, kolesnikov2020big}. Similar benefits have been demonstrated in language-supervised representation learning, where large-scale image-text pre-training enables broadly transferable visual encoders \cite{zhai2023sigmoid, radford2021learning}. Collectively, these findings motivate the use of scalable, domain-agnostic learning objectives for constructing general-purpose visual foundation models.

General-purpose visual foundation models do not consistently capture the specialised semantics and structural properties of medical images. Limitations remain particularly evident in domains requiring substantial specialisation, such as whole-slide histopathology, electron microscopy, and positron emission tomography \cite{liu2025does, baharoontowards}. These observations motivate further adaptation of general-purpose representations to the medical imaging domain.

\paragraph{Domain-Specific Medical Training}
Most closely related to our work are approaches that leverage existing pre-trained representations and subsequently adapt them through continued self-supervised pre-training \cite{rodas2025diet, li2025meddinov3}. More broadly, large-scale self-supervised pre-training on medical images has demonstrated the potential of domain-specific representations to improve downstream performance and data efficiency \cite{perez2025exploring, azizi2021big, azizi2023robust}. The benefits of continued domain-adaptive pre-training have also been demonstrated beyond computer vision, particularly in natural language processing \cite{gururangan2020don}.

\textbf{Modality-specific representation learning.}
Within radiology, recent works investigate the development of broadly transferable representations through large-scale self-supervised or multimodal pre-training \cite{perez2025exploring, saporta2026curia, dancette2025curia}. Anatomical relationships between slices of volumetric acquisitions can be exploited to encourage two-dimensional encoders to capture aspects of three-dimensional anatomical structure without requiring fully volumetric architectures \cite{damron2026dale}.


Domain-specific foundation models have also become prominent in pathology, where self-supervised pre-training on histopathological images enables transferable representations across diagnostic and biomarker prediction \cite{chen2024towards, vorontsov2024foundation, filiot2024phikon, alber2025atlas, alber2026atlas}. Further developments exploit characteristic properties of histopathological data, such as multiple magnification levels and the hierarchical structure of whole-slide images, while investigating the relationship between training data scale and data-efficient specialisation \cite{karasikov2025training, xu2024whole, zimmermann2024virchow2}.

Compared to human medical imaging, specialised visual representation learning for veterinary imaging remains relatively underexplored. Existing approaches leverage multi-view anatomical relationships or inter-species and inter-pathology transfer, illustrating the potential of domain-specific self-supervision in particularly data-constrained medical imaging settings \cite{celniak2023improving, dourson2025vet}.

%
\paragraph{Semantic Variability and Cross-Domain Generalisation}
Self-supervised and supervised representation learning typically obtains invariances through conventional data augmentation, \ie hand-crafted, low-level transformations such as cropping, colour jittering, or blurring \cite{simCLR, cubuk2019autoaugment}. These transformations alter image appearance while leaving the depicted content essentially unchanged, and thus only cover a narrow band of the variability encountered in practice. Semantic data augmentation instead varies high-level attributes such as pose, shape, or identity, either implicitly in feature space \cite{wang2019implicit} or through generative models \cite{trabucco2024effective}.

\textbf{Invariance through multiple observations.}
A complementary source of invariance arises from naturally occurring, different observations of the same underlying entity, such as multiple viewpoints of a scene, temporally adjacent video frames, or several images of the same patient \cite{tschannen2020self, tian2020contrastive, sermanet2018time, azizi2021big}. This encourages representations that encode the entity itself rather than its particular pixels. In medical imaging, multi-view and multi-study relationships have accordingly been exploited as anatomically grounded positive pairs \cite{azizi2021big, dourson2025vet}.

\textbf{Distribution coverage and cross-domain transfer.}
Generalisation beyond the training domain has been studied extensively under the notions of domain generalisation and distribution shift \cite{gulrajani2020search, zhou2022domain}. Empirical evidence suggests that robustness to distribution shifts is determined primarily by the diversity and coverage of the training distribution rather than by its size or the training objective \cite{fang2022data, miller2021accuracy}, and that apparent out-of-distribution generalisation is often explained by proximity to the training data \cite{mayilvahanan2024does}. Conversely, models trained on insufficiently varied data are prone to shortcut learning, relying on spurious, domain-specific cues instead of transferable semantic structures \cite{geirhos2020shortcut}; in radiology, such shortcuts include acquisition-site and device-specific artefacts \cite{zech2018variable, degrave2021ai}. Cross-species transfer between veterinary and human imaging has so far mostly been considered as a pre-training source for data-scarce target tasks \cite{celniak2023improving}.

Together, these observations indicate that the apparent narrowness of a training domain does not necessarily imply narrowness of the learned representations: a domain that exhibits large semantic variability around a shared underlying structure may cover a broader portion of the relevant data manifold than a nominally more general one. While previous approaches predominantly investigate how general-purpose representations can be specialised for medical imaging, we investigate the complementary question of how specialisation on a structurally rich medical imaging domain can improve representations beyond the domain itself.

\section{Technical and Training Details}\label{sec:training}
Our model is built on the pre-trained DINOv3 ViT-L/16 backbone with 303M parameters and four register tokens \cite{dinov3}.
\paragraph{Data.}
The proprietary training corpus consists of retrospective clinical radiographs from veterinary practices, stored as the original PNG/JPEG files (median short side 512 px). Every study that contains an image of any evaluation set was removed from training. Because the two global crops come from two views of the same study, this exclusion is applied on the study level, across both study identifier systems in our archive. Studies with a single radiograph are dropped. The corpus still grew while training. Stage 1 used 43.1M radiographs from 10.4M studies for its first 311k iterations and a refreshed release of 52.4M radiographs for the remaining iterations and for stage 2. Each image is cropped to an automatically detected content box that removes empty borders before augmentation (this affects 32\% of the images and removes 4\% of the image area on average).

\paragraph{Optimisation.}
Global crops are $256\times256$\,px and local crops $112\times112$\,px. All runs use a global batch of 4,096 studies, AdamW, weight decay increasing from 0.04 to 0.4, and teacher momentum increasing from 0.992 to 1. In stage 1, the learning rate is warmed up over 25M images to $5\times10^{-4}$ and then held constant, as in DINOv3, so that any checkpoint can start stage 2. The last layer of the DINO head is frozen for the first 600 iterations. Stage 1 ran for 352.5k iterations (1.44B images, about 33 passes over the data). Stage 2 ran for 40k iterations (164M images) with Gram loss weight 2 and the Gram teacher taken from stage-1 iteration 320k; its learning rate follows a cosine schedule from $5\times10^{-4}$ to $10^{-6}$.

\paragraph{Compute.}
We train with FSDP on nodes of $8\times$A100 80\,GB GPUs connected by InfiniBand: 16 nodes for most of stage 1 (0.70--0.81\,s per iteration), and 32 nodes for the last part of stage 1 and for stage 2 (0.54 and 0.91\,s per iteration). Stages 1 and 2 together took approximately 13,000 A100 GPU-hours.

\paragraph{Gram Anchoring.}
The Gram teacher is refreshed with the current EMA teacher every 10k iterations, at most three times, and the learning rate is annealed to $10^{-6}$ over the stage, so stage 2 also serves as the final cool-down of training.

\subsection{Fine-tuning for Evaluation}\label{app:tech}
AdamW (lr $5\times10^{-5}$, layer-wise decay 0.85, head lr $5\times10^{-4}$, weight decay 0.05), batch 32, cosine schedule with 10\% warm-up, attentive pooling head, stochastic depth 0.1, $32\times32$ tokens, 10 epochs (50 with a fixed 10\% label subset of 603 images). Checkpoints are selected on the calibration split.

\section{Further Evaluation}\label{app:further_eval}

\subsection{Increasing Resolution}\label{app:highres}
We show the impact of a hypothetical third stage using high resolution in Fig. \ref{tab:s2s3_summary}. Impact on findings is measurable, but low, hence we did not include this in our general scaling recipe. We assume this to be the result of the additional compute from the additional tokens introduced through the higher resolution.
\begin{table}[ht]
\centering
\small
\caption{Summary of Stage~3 vs.\ Stage~2 on the validation set. AP and AUC are macro-averages over findings; $\Delta$ is Stage~3 minus Stage~2. ``Up/down'' counts findings whose AP increased/decreased; $p$ is a two-sided sign test on the per-finding $\Delta$AP (ties excluded).}
\label{tab:s2s3_summary}
\setlength{\tabcolsep}{3.5pt}
\begin{tabular}{lrcccccr}
\toprule
 & & \multicolumn{2}{c}{AP} & Med. & & Med. & \\ \cmidrule(lr){3-4}
Group & $N$ & S2 & S3 & $\Delta$AP & Up/down & $\Delta$AUC & $p$ \\
\midrule
All findings & 127 & 0.309 & 0.313 & +0.0030 & 98/27 & +0.0006 & $1.2\times10^{-10}$ \\
\midrule
Small candidates & 26 & 0.221 & 0.224 & +0.0022 & 17/9 & +0.0009 & 0.169 \\
Other findings & 101 & 0.332 & 0.337 & +0.0034 & 81/18 & +0.0006 & $1.0\times10^{-10}$ \\
\midrule
$n_{+}<100$ & 8 & 0.134 & 0.131 & +0.0001 & 4/3 & +0.0002 & 1.000 \\
$100\le n_{+}<1{,}000$ & 41 & 0.250 & 0.255 & +0.0029 & 29/11 & +0.0005 & 0.006 \\
$1{,}000\le n_{+}<5{,}000$ & 44 & 0.281 & 0.287 & +0.0052 & 38/6 & +0.0008 & $9.4\times10^{-7}$ \\
$n_{+}\ge 5{,}000$ & 34 & 0.459 & 0.461 & +0.0018 & 27/7 & +0.0006 & $8.2\times10^{-4}$ \\
\bottomrule
\end{tabular}
\end{table}

{\footnotesize
\setlength{\tabcolsep}{4pt}
\begin{longtable}{>{\raggedright\arraybackslash}p{3.6cm}rrrrrrr}
\caption{Per-finding validation results for Stage~2 (S2) and Stage~3 (S3). $n_{+}$: number of positive validation studies. $\Delta$ = S3 $-$ S2; changes of $|\Delta\mathrm{AP}|\ge 0.01$ are in bold. $^{\dagger}$Small-finding candidate. Estimates for findings with $n_{+}<100$ are unstable.}
\label{tab:s2s3_perfinding}\\
\toprule
 & & \multicolumn{3}{c}{AP} & \multicolumn{3}{c}{AUC} \\ \cmidrule(lr){3-5}\cmidrule(lr){6-8}
Finding & $n_{+}$ & S2 & S3 & $\Delta$ & S2 & S3 & $\Delta$ \\
\midrule
\endfirsthead
\multicolumn{8}{l}{\textit{(continued)}}\\
\toprule
 & & \multicolumn{3}{c}{AP} & \multicolumn{3}{c}{AUC} \\ \cmidrule(lr){3-5}\cmidrule(lr){6-8}
Finding & $n_{+}$ & S2 & S3 & $\Delta$ & S2 & S3 & $\Delta$ \\
\midrule
\endhead
\midrule
\multicolumn{8}{r}{\textit{continued on next page}}\\
\endfoot
\bottomrule
\endlastfoot
Abdominal Effusion & 5{,}476 & 0.639 & 0.642 & +0.0030 & 0.981 & 0.981 & +0.0004 \\
Abdominal Lymphadenopathy & 512 & 0.142 & 0.143 & +0.0010 & 0.926 & 0.931 & +0.0046 \\
Abdominal Mass Unspecified & 2{,}407 & 0.236 & 0.245 & +0.0087 & 0.929 & 0.931 & +0.0022 \\
Aggressive Bone Lesion & 4{,}606 & 0.418 & 0.430 & \textbf{+0.0119} & 0.909 & 0.909 & +0.0007 \\
Alveolar Pattern & 18{,}358 & 0.686 & 0.694 & +0.0077 & 0.954 & 0.955 & +0.0012 \\
Aortic Arch Enlargement & 603 & 0.067 & 0.072 & +0.0051 & 0.954 & 0.952 & $-$0.0022 \\
Articular Fracture$^{\dagger}$ & 891 & 0.243 & 0.245 & +0.0021 & 0.933 & 0.935 & +0.0014 \\
Aspiration Pneumonia Pattern & 1{,}843 & 0.221 & 0.226 & +0.0050 & 0.957 & 0.958 & +0.0008 \\
Avulsion Fracture$^{\dagger}$ & 516 & 0.146 & 0.160 & \textbf{+0.0140} & 0.939 & 0.939 & $-$0.0002 \\
Bronchial Pattern & 48{,}987 & 0.530 & 0.531 & +0.0006 & 0.848 & 0.848 & +0.0000 \\
Capital Physeal Fracture$^{\dagger}$ & 135 & 0.424 & 0.418 & $-$0.0060 & 0.991 & 0.991 & $-$0.0006 \\
Cardiomegaly & 21{,}157 & 0.763 & 0.767 & +0.0039 & 0.966 & 0.967 & +0.0009 \\
Caudal Abdominal Mass & 991 & 0.193 & 0.204 & \textbf{+0.0115} & 0.944 & 0.945 & +0.0014 \\
Caudal Vena Cava Enlargement & 352 & 0.179 & 0.181 & +0.0020 & 0.958 & 0.961 & +0.0022 \\
Cervical Tracheal Narrowing & 3{,}469 & 0.189 & 0.190 & +0.0017 & 0.947 & 0.947 & +0.0001 \\
Constipation/Obstipation & 3{,}890 & 0.352 & 0.358 & +0.0065 & 0.928 & 0.929 & +0.0010 \\
Coxofemoral Luxation & 1{,}254 & 0.259 & 0.264 & +0.0050 & 0.971 & 0.970 & $-$0.0010 \\
Cranial Abdominal Mass & 2{,}586 & 0.226 & 0.228 & +0.0019 & 0.912 & 0.913 & +0.0012 \\
Decreased Serosal Detail & 13{,}898 & 0.619 & 0.619 & +0.0009 & 0.946 & 0.946 & +0.0002 \\
Degenerative Joint Disease & 37{,}182 & 0.715 & 0.715 & $-$0.0001 & 0.940 & 0.940 & $-$0.0003 \\
Discospondylitis$^{\dagger}$ & 193 & 0.306 & 0.300 & $-$0.0059 & 0.951 & 0.958 & +0.0070 \\
Elbow Dysplasia$^{\dagger}$ & 872 & 0.254 & 0.248 & $-$0.0058 & 0.992 & 0.991 & $-$0.0003 \\
Emphysematous Cystitis$^{\dagger}$ & 29 & 0.109 & 0.133 & \textbf{+0.0239} & 0.992 & 0.996 & +0.0046 \\
Esophageal Dilation & 5{,}693 & 0.481 & 0.489 & +0.0083 & 0.907 & 0.911 & +0.0038 \\
Esophageal Foreign Body & 234 & 0.338 & 0.361 & \textbf{+0.0230} & 0.971 & 0.972 & +0.0005 \\
Fat-Opacity Mass Lipoma & 6{,}430 & 0.268 & 0.261 & $-$0.0062 & 0.903 & 0.902 & $-$0.0011 \\
Femoral Neck Fracture$^{\dagger}$ & 169 & 0.148 & 0.157 & +0.0092 & 0.981 & 0.982 & +0.0011 \\
Foreign Body in the Colon & 1{,}059 & 0.111 & 0.109 & $-$0.0027 & 0.925 & 0.925 & $-$0.0005 \\
Foreign Body in the Small Intestine & 3{,}046 & 0.367 & 0.372 & +0.0057 & 0.961 & 0.962 & +0.0005 \\
Foreign Material in the Colon & 2{,}487 & 0.195 & 0.198 & +0.0034 & 0.933 & 0.932 & $-$0.0011 \\
Foreign Material in the Small Intestine & 3{,}842 & 0.222 & 0.226 & +0.0036 & 0.924 & 0.925 & +0.0012 \\
Fragmented Coronoid Process$^{\dagger}$ & 235 & 0.095 & 0.092 & $-$0.0025 & 0.993 & 0.993 & $-$0.0001 \\
Gallbladder Calculi Choleliths$^{\dagger}$ & 2{,}418 & 0.330 & 0.341 & \textbf{+0.0101} & 0.934 & 0.939 & +0.0054 \\
Gastric Dilatation-Volvulus & 393 & 0.783 & 0.787 & +0.0040 & 0.999 & 0.999 & $-$0.0002 \\
Gastric Distention & 43{,}682 & 0.439 & 0.439 & +0.0005 & 0.803 & 0.803 & $-$0.0002 \\
Gastric Foreign Body Discrete & 3{,}964 & 0.265 & 0.229 & \textbf{$-$0.0366} & 0.874 & 0.869 & $-$0.0044 \\
Gastric Foreign Material Debris & 6{,}544 & 0.132 & 0.129 & $-$0.0028 & 0.839 & 0.836 & $-$0.0029 \\
Heart Base Mass Effect & 195 & 0.113 & 0.120 & +0.0074 & 0.961 & 0.961 & +0.0003 \\
Hemivertebra & 4{,}066 & 0.526 & 0.520 & $-$0.0056 & 0.988 & 0.989 & +0.0003 \\
Hepatic Mineralization$^{\dagger}$ & 848 & 0.195 & 0.159 & \textbf{$-$0.0359} & 0.927 & 0.926 & $-$0.0007 \\
Hepatomegaly & 28{,}838 & 0.687 & 0.686 & $-$0.0010 & 0.948 & 0.948 & +0.0000 \\
Hip Dysplasia/Coxofemoral Laxity & 1{,}253 & 0.384 & 0.378 & $-$0.0066 & 0.989 & 0.987 & $-$0.0012 \\
Hypertrophic Osteodystrophy$^{\dagger}$ & 62 & 0.180 & 0.180 & +0.0005 & 0.993 & 0.993 & +0.0004 \\
Hypovolemia Pattern & 1{,}587 & 0.257 & 0.261 & +0.0041 & 0.961 & 0.961 & +0.0003 \\
Ingesta in the Stomach & 58{,}421 & 0.536 & 0.538 & +0.0013 & 0.834 & 0.835 & +0.0011 \\
Interstitial Pattern Diffuse & 36{,}542 & 0.463 & 0.465 & +0.0014 & 0.850 & 0.851 & +0.0002 \\
Intervertebral Disc Disease & 34{,}913 & 0.445 & 0.446 & +0.0014 & 0.850 & 0.851 & +0.0013 \\
Intrathoracic Tracheal Narrowing & 2{,}533 & 0.202 & 0.201 & $-$0.0010 & 0.961 & 0.961 & $-$0.0004 \\
Intussusception & 12 & 0.001 & 0.001 & +0.0000 & 0.951 & 0.949 & $-$0.0020 \\
Irregular or Granular Material in the Small Intestine & 4{,}665 & 0.085 & 0.085 & $-$0.0002 & 0.841 & 0.844 & +0.0029 \\
Irregular Small Intestinal Gas Patterns & 3{,}160 & 0.068 & 0.069 & +0.0003 & 0.876 & 0.876 & +0.0001 \\
Kidneys Not Well Visualized & 13{,}743 & 0.157 & 0.159 & +0.0014 & 0.812 & 0.813 & +0.0012 \\
Large Kidney & 974 & 0.311 & 0.338 & \textbf{+0.0267} & 0.949 & 0.953 & +0.0040 \\
Left Atrial Enlargement & 13{,}643 & 0.735 & 0.740 & +0.0049 & 0.977 & 0.977 & +0.0006 \\
Left Ventricular Enlargement & 1{,}502 & 0.085 & 0.089 & +0.0043 & 0.957 & 0.957 & $-$0.0005 \\
Limb Fracture & 4{,}111 & 0.573 & 0.584 & \textbf{+0.0112} & 0.970 & 0.970 & +0.0002 \\
Linear Foreign Body & 680 & 0.226 & 0.222 & $-$0.0038 & 0.972 & 0.971 & $-$0.0004 \\
Lobar Lung Torsion & 6 & 0.351 & 0.306 & \textbf{$-$0.0444} & 0.983 & 0.988 & +0.0047 \\
Low Lung Volume/Hypoinflation Atelectasis & 14{,}119 & 0.361 & 0.363 & +0.0019 & 0.899 & 0.900 & +0.0008 \\
Luxation Generic & 6{,}286 & 0.283 & 0.288 & +0.0051 & 0.894 & 0.894 & +0.0002 \\
Main Pulmonary Artery Enlargement & 497 & 0.180 & 0.183 & +0.0029 & 0.954 & 0.955 & +0.0007 \\
Mediastinal Lymphadenopathy & 598 & 0.336 & 0.337 & +0.0004 & 0.978 & 0.981 & +0.0028 \\
Mediastinal Mass Effect & 1{,}623 & 0.343 & 0.350 & +0.0072 & 0.963 & 0.966 & +0.0035 \\
Mediastinal Widening & 2{,}447 & 0.204 & 0.209 & +0.0052 & 0.949 & 0.949 & +0.0007 \\
Medical Device Present & 6{,}284 & 0.346 & 0.346 & +0.0003 & 0.876 & 0.877 & +0.0007 \\
Megacolon & 139 & 0.313 & 0.332 & \textbf{+0.0191} & 0.996 & 0.996 & $-$0.0003 \\
Microcardia & 1{,}528 & 0.248 & 0.254 & +0.0064 & 0.965 & 0.965 & +0.0007 \\
Microchip Present$^{\dagger}$ & 1{,}942 & 0.010 & 0.011 & +0.0004 & 0.655 & 0.663 & +0.0081 \\
Microhepatia & 2{,}182 & 0.080 & 0.084 & +0.0040 & 0.903 & 0.905 & +0.0026 \\
Mid Abdominal Mass & 1{,}837 & 0.403 & 0.414 & \textbf{+0.0108} & 0.961 & 0.963 & +0.0020 \\
Mild Small Intestinal Distention & 22{,}140 & 0.269 & 0.271 & +0.0018 & 0.839 & 0.839 & $-$0.0001 \\
Misshapen Kidney & 3{,}185 & 0.179 & 0.187 & +0.0081 & 0.943 & 0.943 & +0.0002 \\
Orthopedic Implant Present & 3{,}861 & 0.420 & 0.425 & +0.0052 & 0.913 & 0.915 & +0.0012 \\
Osteochondrosis Dissecans Generic$^{\dagger}$ & 145 & 0.049 & 0.061 & \textbf{+0.0130} & 0.968 & 0.968 & +0.0002 \\
Panosteitis$^{\dagger}$ & 439 & 0.509 & 0.504 & $-$0.0046 & 0.998 & 0.998 & $-$0.0003 \\
Pathologic Fracture$^{\dagger}$ & 386 & 0.146 & 0.139 & $-$0.0068 & 0.925 & 0.927 & +0.0019 \\
Pelvic Fracture & 629 & 0.500 & 0.517 & \textbf{+0.0170} & 0.991 & 0.990 & $-$0.0007 \\
Pericardial Effusion & 76 & 0.099 & 0.097 & $-$0.0019 & 0.994 & 0.994 & $-$0.0001 \\
Peripheral Lymphadenopathy & 1{,}743 & 0.130 & 0.143 & \textbf{+0.0131} & 0.871 & 0.873 & +0.0020 \\
Pharyngeal Soft-Tissue Thickening/Mass & 220 & 0.143 & 0.144 & +0.0013 & 0.991 & 0.989 & $-$0.0025 \\
Pleural Effusion & 6{,}757 & 0.789 & 0.791 & +0.0018 & 0.983 & 0.984 & +0.0006 \\
Pleural Mass Effect & 459 & 0.114 & 0.114 & +0.0000 & 0.959 & 0.958 & $-$0.0012 \\
Pneumomediastinum & 470 & 0.679 & 0.695 & \textbf{+0.0157} & 0.995 & 0.996 & +0.0011 \\
Pneumoperitoneum & 1{,}079 & 0.677 & 0.695 & \textbf{+0.0179} & 0.980 & 0.983 & +0.0032 \\
Pneumothorax & 1{,}841 & 0.779 & 0.795 & \textbf{+0.0160} & 0.991 & 0.991 & +0.0000 \\
Prostatic Enlargement & 2{,}311 & 0.521 & 0.523 & +0.0014 & 0.990 & 0.990 & +0.0003 \\
Pulmonary Bullae/Blebs$^{\dagger}$ & 313 & 0.024 & 0.026 & +0.0024 & 0.909 & 0.915 & +0.0052 \\
Pulmonary Interstitial Nodules under 1 cm$^{\dagger}$ & 8{,}216 & 0.383 & 0.395 & \textbf{+0.0124} & 0.914 & 0.917 & +0.0033 \\
Pulmonary Mass over 1 cm & 4{,}480 & 0.474 & 0.493 & \textbf{+0.0191} & 0.955 & 0.960 & +0.0052 \\
Pulmonary Vascular Abnormality & 7{,}390 & 0.412 & 0.414 & +0.0026 & 0.923 & 0.924 & +0.0006 \\
Pyloric Outflow Obstruction & 197 & 0.043 & 0.049 & +0.0060 & 0.965 & 0.970 & +0.0049 \\
Regional Muscle Atrophy & 5{,}020 & 0.172 & 0.176 & +0.0036 & 0.898 & 0.900 & +0.0018 \\
Renal Asymmetry & 2{,}666 & 0.149 & 0.163 & \textbf{+0.0137} & 0.937 & 0.939 & +0.0018 \\
Renal Mineralization$^{\dagger}$ & 6{,}875 & 0.302 & 0.315 & \textbf{+0.0136} & 0.929 & 0.931 & +0.0014 \\
Renal Pelvis Dilatation & 35 & 0.006 & 0.006 & +0.0001 & 0.923 & 0.915 & $-$0.0078 \\
Rib Anomaly & 3{,}665 & 0.069 & 0.086 & \textbf{+0.0163} & 0.833 & 0.870 & +0.0363 \\
Rib Fracture$^{\dagger}$ & 1{,}616 & 0.241 & 0.244 & +0.0032 & 0.902 & 0.900 & $-$0.0021 \\
Right Atrial Enlargement & 599 & 0.077 & 0.078 & +0.0008 & 0.957 & 0.958 & +0.0011 \\
Right Ventricular Enlargement & 647 & 0.076 & 0.085 & +0.0081 & 0.955 & 0.956 & +0.0008 \\
Sacroiliac Luxation/Subluxation & 248 & 0.405 & 0.387 & \textbf{$-$0.0180} & 0.998 & 0.998 & $-$0.0003 \\
Shoulder OCD$^{\dagger}$ & 89 & 0.282 & 0.267 & \textbf{$-$0.0156} & 0.997 & 0.997 & +0.0006 \\
Small Intestinal Obstruction & 3{,}421 & 0.483 & 0.491 & +0.0081 & 0.983 & 0.984 & +0.0005 \\
Small Intestinal Plication & 603 & 0.333 & 0.346 & \textbf{+0.0131} & 0.984 & 0.985 & +0.0008 \\
Small Kidney & 4{,}931 & 0.268 & 0.287 & \textbf{+0.0189} & 0.944 & 0.945 & +0.0013 \\
Soft-Tissue Swelling Non-mass & 21{,}606 & 0.557 & 0.563 & +0.0061 & 0.889 & 0.891 & +0.0019 \\
Splenomegaly & 5{,}526 & 0.300 & 0.296 & $-$0.0036 & 0.927 & 0.925 & $-$0.0010 \\
Spondylosis Deformans & 70{,}305 & 0.734 & 0.737 & +0.0026 & 0.903 & 0.904 & +0.0014 \\
Sternal Lymph Node Enlargement & 793 & 0.193 & 0.197 & +0.0033 & 0.961 & 0.965 & +0.0031 \\
Sternal/Xiphoid Conformation Variant & 718 & 0.204 & 0.208 & +0.0040 & 0.944 & 0.944 & $-$0.0006 \\
Stifle Effusion & 8{,}486 & 0.835 & 0.835 & $-$0.0001 & 0.995 & 0.995 & +0.0000 \\
Subcutaneous Emphysema & 6{,}934 & 0.518 & 0.529 & \textbf{+0.0110} & 0.886 & 0.890 & +0.0039 \\
Subcutaneous Mass & 5{,}387 & 0.212 & 0.211 & $-$0.0013 & 0.867 & 0.867 & +0.0004 \\
Subcutaneous Nodule$^{\dagger}$ & 3{,}409 & 0.058 & 0.059 & +0.0009 & 0.819 & 0.823 & +0.0034 \\
Subluxation & 11{,}857 & 0.238 & 0.241 & +0.0028 & 0.841 & 0.842 & +0.0012 \\
Thin Pleural Fissure Lines$^{\dagger}$ & 5{,}181 & 0.246 & 0.248 & +0.0024 & 0.924 & 0.925 & +0.0005 \\
Tortuous Aorta & 462 & 0.083 & 0.085 & +0.0027 & 0.975 & 0.974 & $-$0.0006 \\
Tracheal Deviation & 4{,}647 & 0.224 & 0.226 & +0.0017 & 0.942 & 0.942 & +0.0001 \\
Tracheal Dorsal Membrane Redundancy/Dynamic Collapse & 7{,}297 & 0.340 & 0.342 & +0.0017 & 0.952 & 0.952 & +0.0000 \\
Tracheal Narrowing Unspecified & 767 & 0.087 & 0.081 & $-$0.0063 & 0.944 & 0.945 & +0.0011 \\
Transitional Vertebra Lumbosacral$^{\dagger}$ & 3{,}888 & 0.073 & 0.083 & +0.0097 & 0.820 & 0.852 & +0.0317 \\
Ununited Anconeal Process$^{\dagger}$ & 135 & 0.353 & 0.371 & \textbf{+0.0188} & 0.997 & 0.998 & +0.0001 \\
Urinary Bladder Calculi$^{\dagger}$ & 3{,}825 & 0.543 & 0.570 & \textbf{+0.0276} & 0.962 & 0.965 & +0.0032 \\
Urinary Bladder Gas & 607 & 0.422 & 0.452 & \textbf{+0.0294} & 0.979 & 0.981 & +0.0018 \\
Uterine Enlargement & 763 & 0.737 & 0.752 & \textbf{+0.0159} & 0.996 & 0.997 & +0.0010 \\
Vascular Ring Anomaly Signs & 16 & 0.042 & 0.063 & \textbf{+0.0207} & 0.995 & 0.993 & $-$0.0016 \\
Vertebral Fracture$^{\dagger}$ & 538 & 0.096 & 0.093 & $-$0.0030 & 0.937 & 0.937 & +0.0004 \\
Vertebral Segmentation Anomaly Non-LS & 4{,}844 & 0.229 & 0.237 & +0.0080 & 0.892 & 0.909 & +0.0171 \\
\end{longtable}
}

\begin{table}[t]
\centering
\small
\setlength{\tabcolsep}{4pt}
\caption{\textbf{Paired differences, VetDINOv3-L minus each baseline}, in points (AUROC or top-1 $\times$100). Fine-tuned: 2{,}000 resamples of the 1{,}491 test images, predictions averaged over 3 seeds. Cross-view: per-study top-1, 10,000 resamples of the 2,000 studies. DINOv2 pretrained on LVD-142M, DINOv3 on LVD-1689M, RAD-DINO on human chest X-rays, VET-DINO on 12M veterinary radiographs.}
\label{tab:paired}
\begin{tabular}{@{}lcccccc@{}}
\toprule
 & \multicolumn{3}{c}{frozen AUROC} & \multicolumn{2}{c}{fine-tuned AUROC} & cross-view\\
\cmidrule(lr){2-4}\cmidrule(lr){5-6}\cmidrule(l){7-7}
ours vs. & attn. & linear & kNN & 100\% & 10\% & top-1 \\
\midrule
DINOv2-L/14   & \textbf{+4.0} & \textbf{+7.8} & \textbf{+6.2} & \textbf{+4.6} & \textbf{+6.3} & \textbf{+16.0} \\
DINOv3-L/16   & \textbf{+2.9} & \textbf{+7.7} & \textbf{+4.6} & \textbf{+5.3} & \textbf{+7.9} & \textbf{+13.6} \\
RAD-DINO B/14 & \textbf{+7.0} & \textbf{+6.6} & \textbf{+6.9} & \textbf{+5.5} & \textbf{+7.8} & \textbf{+19.5} \\
VET-DINO-L/14 & \textbf{+5.4} & \textbf{+7.6} & \textbf{+0.9} & \textbf{+2.5} & \textbf{+4.3} & \textbf{+22.0} \\
\bottomrule
\end{tabular}
\end{table}
\begin{table}[t]
\centering
\small
\setlength{\tabcolsep}{4pt}
\caption{\textbf{VetDINOv3-L outperforms regardless of label budget.} Full fine-tuning with 6,064 (100\%) or 603 (10\%) training images, the 10\% subset fixed across backbones and seeds; macro AUROC and AP over 67 findings on 1,491 test images, mean over 3 seeds. Retained: 10\%-label AUROC as a share of the 100\%-label AUROC above chance, $(A_{10}-0.5)/(A_{100}-0.5)$. $\Delta$: ours minus backbone at 10\% labels, points with 95\% paired bootstrap CI.}
\label{tab:labeleff}
\begin{tabular}{@{}llccccccc@{}}
\toprule
 & & \multicolumn{2}{c}{AUROC} & \multicolumn{2}{c}{AP} & retained & \multicolumn{2}{c}{$\Delta$ at 10\%}\\
\cmidrule(lr){3-4}\cmidrule(lr){5-6}\cmidrule(lr){7-7}\cmidrule(l){8-9}
backbone & pretraining data & 10\% & 100\% & 10\% & 100\% & AUROC & AUROC & AP \\
\midrule
DINOv2-L/14  & {\footnotesize LVD-142M}              & .740 & .840 & .085 & .156 & 70\% & \textbf{+6.3} & \textbf{+10.6} \\
DINOv3-L/16  & {\footnotesize LVD-1689M}             & .723 & .834 & .083 & .153 & 67\% & \textbf{+7.9} & \textbf{+10.5} \\
\midrule
RAD-DINO B/14 & {\footnotesize human chest X-ray}    & .729 & .832 & .086 & .144 & 69\% & \textbf{+7.8} & \textbf{+10.9} \\
VET-DINO-L/14 & {\footnotesize 12M vet radiographs}  & .762 & .864 & .103 & .220 & 72\% & \textbf{+4.3} & \textbf{+9.0} \\
RAPTOR-L/14   & {\footnotesize in-house vision--language} & .776 & .877 & .109 & .234 & 73\% & \textbf{+2.5} & \textbf{+7.6} \\
\midrule
VetDINOv3-L  & {\footnotesize stage 2}               & \textbf{.793} & \textbf{.889} & \textbf{.171} & \textbf{.309} & \textbf{75\%} & -- & -- \\
\bottomrule
\end{tabular}
\end{table}
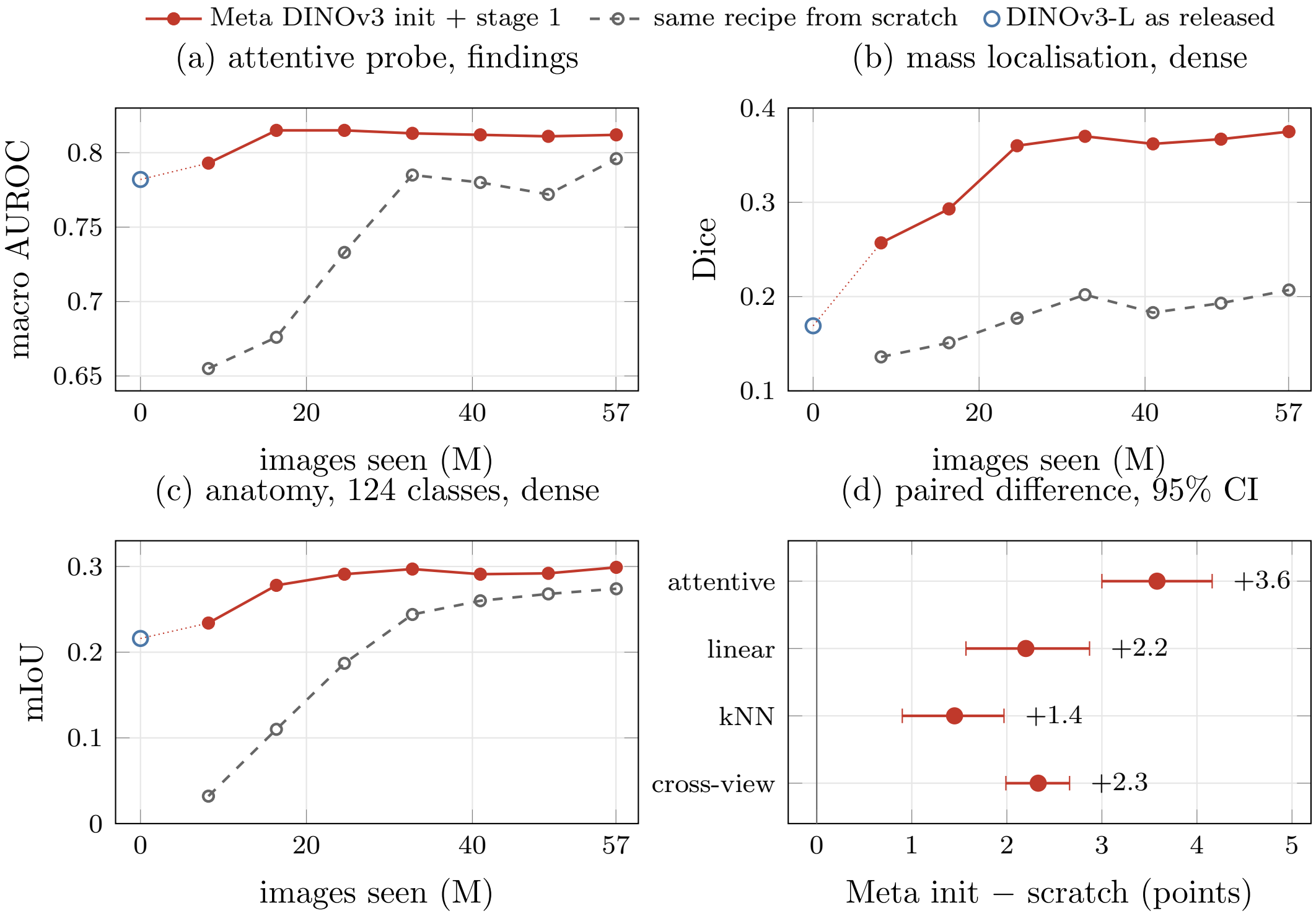
\begin{figure}[t]
\centering
\begin{tikzpicture}
\begin{groupplot}[
    group style={group size=2 by 2, horizontal sep=1.6cm, vertical sep=1.6cm},
    width=0.47\linewidth, height=4.6cm,
    xticklabel style={font=\scriptsize},
    yticklabel style={font=\scriptsize, /pgf/number format/fixed, /pgf/number format/precision=2},
    label style={font=\small},
    grid=major, grid style={gray!20},
    legend style={font=\scriptsize, draw=none, fill=none},
  ]
  \nextgroupplot[
      xmin=-3, xmax=60, xtick={0,20,40,57.3}, xticklabels={0,20,40,57},
      xlabel={images seen (M)}, ylabel={macro AUROC},
      ymin=0.64, ymax=0.83,
      title={\small (a) attentive probe, findings},
      legend to name=scratchlegend, legend columns=3,
      legend style={/tikz/every even column/.append style={column sep=6pt}},
    ]
    \addplot[oursc, thick, mark=*, mark size=1.6pt] coordinates
      {(8.19,0.793) (16.38,0.815) (24.58,0.815) (32.77,0.813) (40.96,0.812) (49.15,0.811) (57.34,0.812)};
    \addplot[black!60, thick, dashed, mark=o, mark size=1.6pt, mark options={solid}] coordinates
      {(8.19,0.655) (16.38,0.676) (24.58,0.733) (32.77,0.785) (40.96,0.780) (49.15,0.772) (57.34,0.796)};
    \addplot[genc, only marks, thick, mark=o, mark size=2.2pt] coordinates {(0,0.782)};
    \addplot[oursc, densely dotted, forget plot] coordinates {(0,0.782) (8.19,0.793)};
    \legend{Meta DINOv3 init + stage 1, same recipe from scratch, DINOv3-L as released}
  \nextgroupplot[
      xmin=-3, xmax=60, xtick={0,20,40,57.3}, xticklabels={0,20,40,57},
      xlabel={images seen (M)}, ylabel={Dice},
      ymin=0.10, ymax=0.40,
      title={\small (b) mass localisation, dense},
    ]
    \addplot[oursc, thick, mark=*, mark size=1.6pt] coordinates
      {(8.19,0.257) (16.38,0.293) (24.58,0.360) (32.77,0.370) (40.96,0.362) (49.15,0.367) (57.34,0.375)};
    \addplot[black!60, thick, dashed, mark=o, mark size=1.6pt, mark options={solid}] coordinates
      {(8.19,0.136) (16.38,0.151) (24.58,0.177) (32.77,0.202) (40.96,0.183) (49.15,0.193) (57.34,0.207)};
    \addplot[genc, only marks, thick, mark=o, mark size=2.2pt] coordinates {(0,0.169)};
    \addplot[oursc, densely dotted] coordinates {(0,0.169) (8.19,0.257)};
  \nextgroupplot[
      xmin=-3, xmax=60, xtick={0,20,40,57.3}, xticklabels={0,20,40,57},
      xlabel={images seen (M)}, ylabel={mIoU},
      ymin=0, ymax=0.33,
      title={\small (c) anatomy, 124 classes, dense},
    ]
    \addplot[oursc, thick, mark=*, mark size=1.6pt] coordinates
      {(8.19,0.234) (16.38,0.278) (24.58,0.291) (32.77,0.297) (40.96,0.291) (49.15,0.292) (57.34,0.299)};
    \addplot[black!60, thick, dashed, mark=o, mark size=1.6pt, mark options={solid}] coordinates
      {(8.19,0.032) (16.38,0.110) (24.58,0.187) (32.77,0.244) (40.96,0.260) (49.15,0.268) (57.34,0.274)};
    \addplot[genc, only marks, thick, mark=o, mark size=2.2pt] coordinates {(0,0.216)};
    \addplot[oursc, densely dotted] coordinates {(0,0.216) (8.19,0.234)};
  \nextgroupplot[
      symbolic y coords={xv,knn,lin,att}, ytick={xv,knn,lin,att},
      yticklabels={cross-view, kNN, linear, attentive},
      enlarge y limits=0.2,
      xmin=-0.3, xmax=5.2, xtick={0,1,2,3,4,5},
      xlabel={Meta init $-$ scratch (points)},
      title={\small (d) paired difference, 95\% CI},
      extra x ticks={0}, extra x tick labels={},
      extra x tick style={grid=major, grid style={black!60, thin}},
    ]
    \addplot[oursc, only marks, thick, mark=*, mark size=2.2pt,
             error bars/x dir=both, error bars/x explicit, error bars/error bar style={thick}]
      coordinates {
        (3.58,att) += (0.58,0) -= (0.58,0)
        (2.20,lin) += (0.67,0) -= (0.63,0)
        (1.45,knn) += (0.52,0) -= (0.55,0)
        (2.33,xv)  += (0.33,0) -= (0.34,0)
      };
    \node[font=\scriptsize, anchor=west] at (axis cs:4.25,att) {$+3.6$};
    \node[font=\scriptsize, anchor=west] at (axis cs:2.96,lin) {$+2.2$};
    \node[font=\scriptsize, anchor=west] at (axis cs:2.06,knn) {$+1.4$};
    \node[font=\scriptsize, anchor=west] at (axis cs:2.75,xv)  {$+2.3$};
\end{groupplot}
\node[anchor=south] at ($(group c1r1.north)!0.5!(group c2r1.north)+(0,0.55cm)$)
  {\pgfplotslegendfromname{scratchlegend}};
\end{tikzpicture}
\caption{\textbf{Starting from DINOv3 beats training from scratch on every probe.} Same ViT-L/16 model and multi-view stage-1 recipe, 57.3M radiographs at batch 4096. (a--c)~Frozen probes during training, on one fixed probe split: findings (attentive head, macro AUROC over 67 findings), mass localisation against rasterised boxes, and 124-class anatomy segmentation (training-image anatomy probe; the held-out one was not logged for the scratch run).
(d)~Gains of initialised DINOv3 at the final checkpoint with paired bootstrap 95\% CIs: findings probes over 5 random splits, cross-view top-1 over 2,000 held-out study pairs.}
\label{fig:scratch}
\end{figure}
\section{Anatomical Correspondence Across Species}\label{app:xspecies}
This section gives the full protocol and all results behind Sec.~\ref{sec:xspecies}. VET-DINO showed qualitatively that patch embeddings of one radiographic view retrieve the same anatomy in another view of the same study \cite{dourson2025vet}; here we quantify this and extend it to a second species.

\paragraph{Canine data.} 710 thoracic studies from our validation split, which the pretraining data excludes by image and study identifier. Each study contributes one ventrodorsal (VD) and one lateral (LAT) radiograph in which the heart is visible, both with the 124-class anatomy maps of Sec.~\ref{sec:method}. The view was assigned from the orientation of the segmented spine (24/24 correct in a visual audit).

\paragraph{Human data.} Open-I (Indiana University; 3,851 studies, 7,470 images, CC~BY-NC-ND) \cite{demner2016preparing}, of which 3,355 studies contain a frontal (PA/AP) and a lateral view; we draw 710 of these at random. Heart, lung, spine and scapula masks on the frontal view come from the public 14-structure PSPNet segmenter of TorchXRayVision \cite{cohen2020torchxrayvision}. No masks exist for human laterals. All organ labels, canine and human, are mapped to the four shared classes heart, lung, spine and scapula.

{\sloppy \paragraph{Models.} VetDINOv3-L, its initialisation DINOv3-L/16 \cite{dinov3}, VET-DINO-L/14 \cite{dourson2025vet}, and two human-radiology foundation models: RAD-DINO B/14, self-supervised on human chest radiographs \cite{perez2025exploring}, and MedSigLIP-448 (SigLIP So400M/14), trained with image--text pairs on more than 33M human medical images \cite{sellergren2026open}. All encoders see the same $32\times32$ token grid (512\,px for patch-16 and 448\,px for patch-14 models). We use L2-normalised final-layer patch tokens and, as global embedding, the class token (for MedSigLIP, the attention-pooling output; its text tower is not used).\par}

\paragraph{Protocol.} For an anchor patch of class $c$ in image $A$, we retrieve the most cosine-similar patch in image $B$ and count a hit if it also carries class $c$ (top-1). Chance is the area fraction of $c$ in $B$. Where $B$ has no labels (human LAT), we use cycle consistency $A\!\to\!B\!\to\!A$ and count a hit if the round trip returns inside $c$ in $A$; chance is then the area fraction of $c$ in $A$. Per-study scores are compared with a paired study-level bootstrap (10,000 resamples). As a check of the pipeline, the 124-class cross-view score on all 2,000 held-out canine pairs reproduces Table~\ref{tab:baselines} exactly for the shared baselines (DINOv3-L 0.340, RAD-DINO 0.280, VET-DINO-L 0.241); MedSigLIP reaches 0.249 and VetDINOv3-L 0.501 

\paragraph{Organ- and image-level tests.} \emph{Organ NC}: we average the patch embeddings of each organ per image and fit a nearest-centroid classifier (4 classes) on one species/view, tested on another (balanced accuracy). \emph{Same-study retrieval}: the class token of one view retrieves the other view of the same study among all 710 studies (R@1; chance 0.0014). \emph{View transfer}: a 1-NN frontal/lateral classifier fitted on canine class tokens and applied to human images (chance 0.5). \emph{Centroid cosine}: cosine similarity between the mean class token of all canine and all human images.

\begin{table}[ht]
\centering
\caption{\textbf{VetDINOv3-L minus each other model}, heart patch top-1 in points, with paired study-level bootstrap 95\% CI. \textbf{Bold}: CI above zero; \textit{italic}: CI below zero. $^\dagger$Cycle consistency.}
\label{tab:xspecies_delta}
\resizebox{\textwidth}{!}{%
\begin{tabular}{@{}lcccc@{}}
\toprule
anchor $\to$ target & vs.\ DINOv3-L & vs.\ VET-DINO-L & vs.\ RAD-DINO B & vs.\ MedSigLIP \\
\midrule
\multicolumn{5}{@{}l}{\textit{Within species}}\\
Dog LAT$\to$VD                    & \textbf{+12.1 [+9.6, +14.5]} & \textbf{+26.8 [+25.2, +28.4]} & \textbf{+30.9 [+29.2, +32.6]} & \textbf{+28.1 [+26.3, +29.8]} \\
Dog VD$\to$LAT                    & +0.1 [$-$2.4, +2.5] & \textbf{+15.6 [+14.2, +17.1]} & \textbf{+9.1 [+7.3, +10.9]} & \textit{$-$2.5 [$-$4.5, $-$0.4]} \\
Human PA$\to$LAT$\to$PA$^\dagger$ & \textbf{+17.0 [+15.2, +18.6]} & \textbf{+29.5 [+28.0, +31.0]} & \textbf{+25.4 [+24.1, +26.7]} & \textbf{+40.7 [+39.5, +42.1]} \\
\midrule
\multicolumn{5}{@{}l}{\textit{Across species}}\\
Dog VD$\to$Human PA               & +2.2 [$-$0.4, +4.8] & \textbf{+22.1 [+20.3, +23.7]} & \textit{$-$4.3 [$-$6.6, $-$2.0]} & \textbf{+4.1 [+1.8, +6.3]} \\
Human PA$\to$Dog VD               & \textbf{+13.3 [+11.7, +14.8]} & \textbf{+24.3 [+22.8, +25.8]} & \textbf{+6.2 [+5.0, +7.5]} & \textbf{+32.8 [+31.2, +34.4]} \\
Dog LAT$\to$Human PA              & \textit{$-$9.2 [$-$11.6, $-$6.9]} & \textbf{+13.0 [+11.5, +14.5]} & \textbf{+13.0 [+11.2, +14.7]} & \textbf{+13.5 [+11.9, +15.0]} \\
Human PA$\to$Dog LAT              & \textbf{+8.6 [+6.9, +10.3]} & \textbf{+19.3 [+18.0, +20.6]} & \textbf{+11.0 [+9.3, +12.7]} & \textbf{+20.1 [+18.7, +21.5]} \\
Dog LAT$\to$Human LAT$\to$Dog LAT$^\dagger$ & \textbf{+29.0 [+26.5, +31.3]} & \textbf{+68.6 [+67.1, +70.2]} & \textbf{+55.8 [+53.7, +58.1]} & \textbf{+76.0 [+74.6, +77.4]} \\
\bottomrule
\end{tabular}}
\end{table}

\begin{table}[ht]
\centering
\small
\setlength{\tabcolsep}{3.5pt}
\caption{\textbf{Organ- and image-level evidence.} Organ NC: nearest-centroid classification of mean organ embeddings (4 classes, balanced accuracy), fitted on one species/view and tested on another. Same study: retrieval of the other view of the same study among 710 studies (chance R@1 = .0014). View transfer: 1-NN frontal/lateral classifier fitted on canine class tokens, tested on human images (chance .5). CLS centroid cosine: lower means species are more separated. \textbf{Bold} indicates best per row.}
\label{tab:xspecies_organ}
\begin{tabular}{@{}lccccc@{}}
\toprule
metric & \shortstack{VetDINOv3\\-L (ours)} & \shortstack{DINOv3\\-L} & \shortstack{VET-\\DINO-L} & \shortstack{RAD-\\DINO B} & \shortstack{Med-\\SigLIP} \\
\midrule
Organ NC, dog LAT$\to$VD          & .809 & .763 & .736 & .619 & \textbf{.813} \\
Organ NC, dog VD$\to$human PA     & \textbf{.976} & .933 & .886 & .869 & .781 \\
Organ NC, dog LAT$\to$human PA    & .800 & .835 & .711 & \textbf{.941} & .723 \\
Organ NC, human PA$\to$dog VD     & .893 & \textbf{.899} & .691 & .898 & .791 \\
Organ NC, human PA$\to$dog LAT    & \textbf{.815} & .783 & .532 & .526 & .713 \\
\midrule
Same study, dog LAT$\to$VD (R@1)    & \textbf{.989} & .007 & .592 & .001 & .115 \\
Same study, human LAT$\to$PA (R@1)  & \textbf{.106} & .020 & .027 & .049 & \textbf{.106} \\
View transfer, dog$\to$human (1-NN) & .461 & \textbf{.575} & .408 & .557 & .502 \\
\midrule
CLS centroid cosine, dog vs.\ human & .06 & .86 & .82 & .13 & .64 \\
\bottomrule
\end{tabular}
\end{table}

\begin{figure}[ht]
\centering
\includegraphics[width=\textwidth]{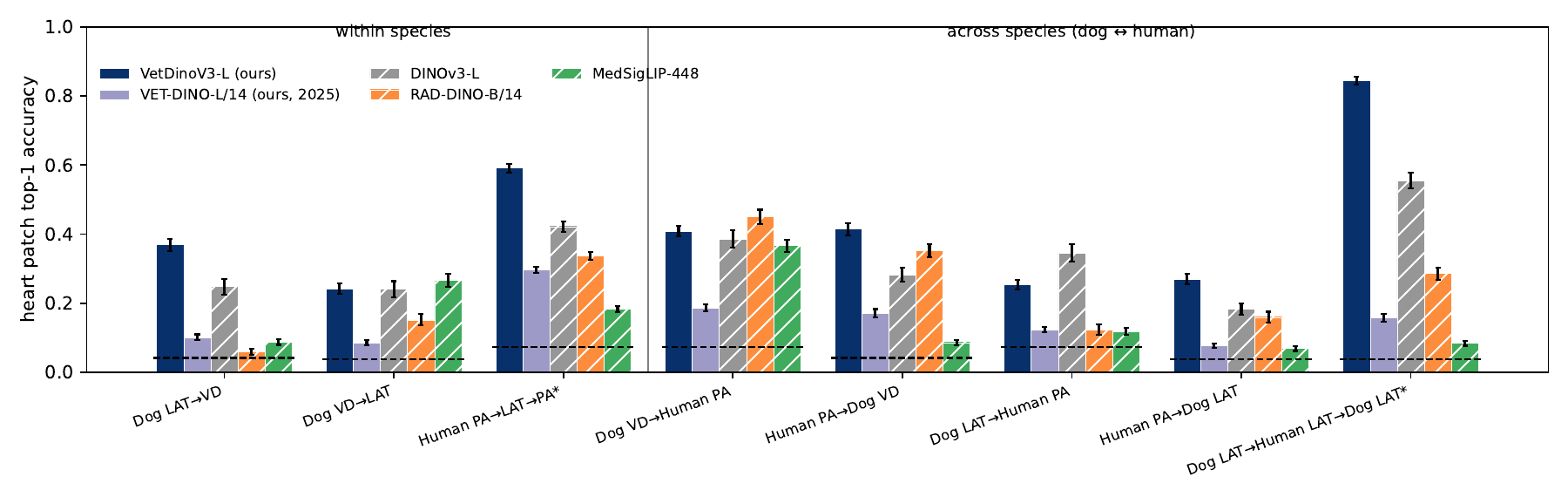}
\caption{\textbf{Heart patch top-1 retrieval} for all eight directions, with 95\% bootstrap CIs; dashed lines mark chance. * cycle consistency. Hatched: external models.}
\label{fig:xspecies_bars}
\end{figure}

\paragraph{Patch-level results.} Fig.~\ref{fig:xspecies_bars} and Table~\ref{tab:xspecies_delta} show all eight heart retrieval directions with CIs. VetDINOv3-L is significantly better than every other model in five of the eight directions. The three exceptions are: (i)~canine VD$\to$LAT, where it ties DINOv3-L and is slightly below MedSigLIP ($-$2.5 [$-$4.5, $-$0.4]); (ii)~canine VD$\to$human PA, where RAD-DINO is better ($-$4.3 [$-$6.6, $-$2.0]) and DINOv3-L is not significantly different; and (iii)~canine LAT$\to$human PA, where DINOv3-L is better ($-$9.2 [$-$11.6, $-$6.9]). Both cross-species exceptions match a canine anchor into a human frontal view, the target domain of RAD-DINO and plausibly closest to DINOv3's natural-image prior. The reverse directions, from human PA into canine views, are won by VetDINOv3-L in all cases. Against our earlier VET-DINO-L, VetDINOv3-L is better in all eight directions by 13--69 points, consistent with Sec.~\ref{sec:comparison}: veterinary data alone does not explain the gains, its combination with the generalist initialisation does. For the human PA$\to$LAT$\to$PA cycle, replacing the lateral by one from a different patient leaves the VetDINOv3-L score unchanged (0.603 vs.\ 0.591), confirming that the cycle tests anatomical consistency, not patient identity.

\paragraph{Organ-level results.} Organ-level transfer is less one-sided than patch retrieval (Table~\ref{tab:xspecies_organ}). VetDINOv3-L is best when fitting on canine VD and testing on human PA (0.976) and when fitting on human PA and testing on canine LAT (0.815), and within 0.006 of the best model for human PA$\to$canine VD. RAD-DINO is clearly best for canine LAT$\to$human PA (0.941 vs.\ 0.800), and MedSigLIP and VetDINOv3-L are on par for canine LAT$\to$VD. Mean organ embeddings average out the spatial detail that patch retrieval relies on, so these differences between strong models are small compared to those at patch level.

\begin{figure}[ht]
\centering
\includegraphics[width=\textwidth]{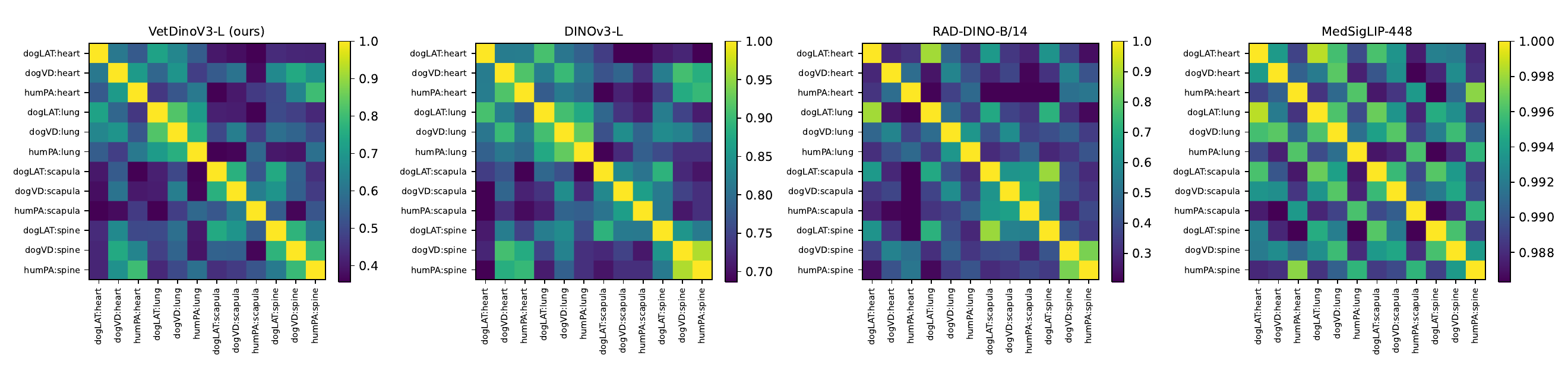}
\caption{\textbf{Cosine similarity between mean organ patch embeddings} (heart, lung, scapula, spine) of canine LAT, canine VD and human PA radiographs. Colour scales differ per model; MedSigLIP's range is 0.987--1.0.}
\label{fig:xspecies_organcos}
\end{figure}

\paragraph{Image-level results and species separation.} The class token of a canine lateral retrieves the VD radiograph of the same study among 710 candidates with R@1 = 0.989, against 0.592 for VET-DINO-L and below 0.12 for all models without multi-view training. This follows directly from training on views of one study as positive pairs. For human studies, VetDINOv3-L (0.106) ties MedSigLIP and exceeds RAD-DINO (0.049) and DINOv3-L (0.020). At the same time, veterinary training nearly orthogonalises the two species in the class token: the cosine between canine and human class-token centroids drops from 0.86 for DINOv3-L to 0.06, while canine VD and LAT centroids stay close (0.70) and human PA and LAT closer still (0.91). Consistently, a frontal/lateral classifier fitted on canine class tokens does not transfer to human images (0.461, chance 0.5). The class token therefore carries study and species identity, while the anatomy is shared at the level of the patch tokens (Fig.~\ref{fig:xspecies_organcos}): for VetDINOv3-L, the mean heart, lung, scapula and spine embeddings of canine and human radiographs form clear organ blocks across species and views. MedSigLIP's organ centroids are all nearly identical (cosine above 0.98), consistent with image--text training providing little pressure on dense features.

\begin{figure}[ht]
\centering
\includegraphics[width=\textwidth]{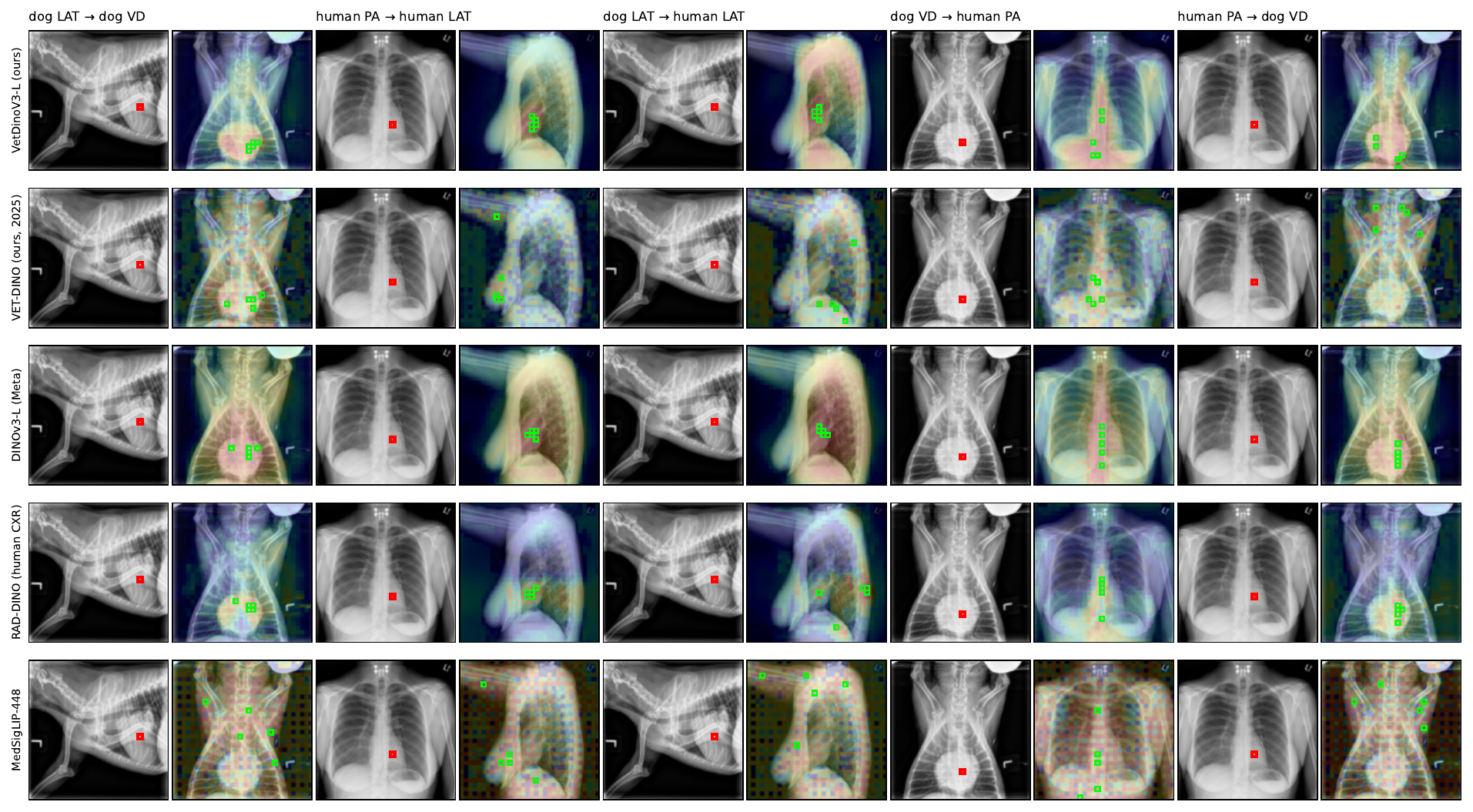}
\caption{\textbf{Cardiac patch correspondence within and across species.} A heart anchor patch (red) in the source view; cosine similarity of all patches in the target view (heat map) and the five most similar patches (green). On frontal/VD views the anchor is offset from the cardiac centroid toward the apex to avoid the superimposed spine.}
\label{fig:xspecies_heart}
\end{figure}

\begin{figure}[ht]
\centering
\includegraphics[width=\textwidth]{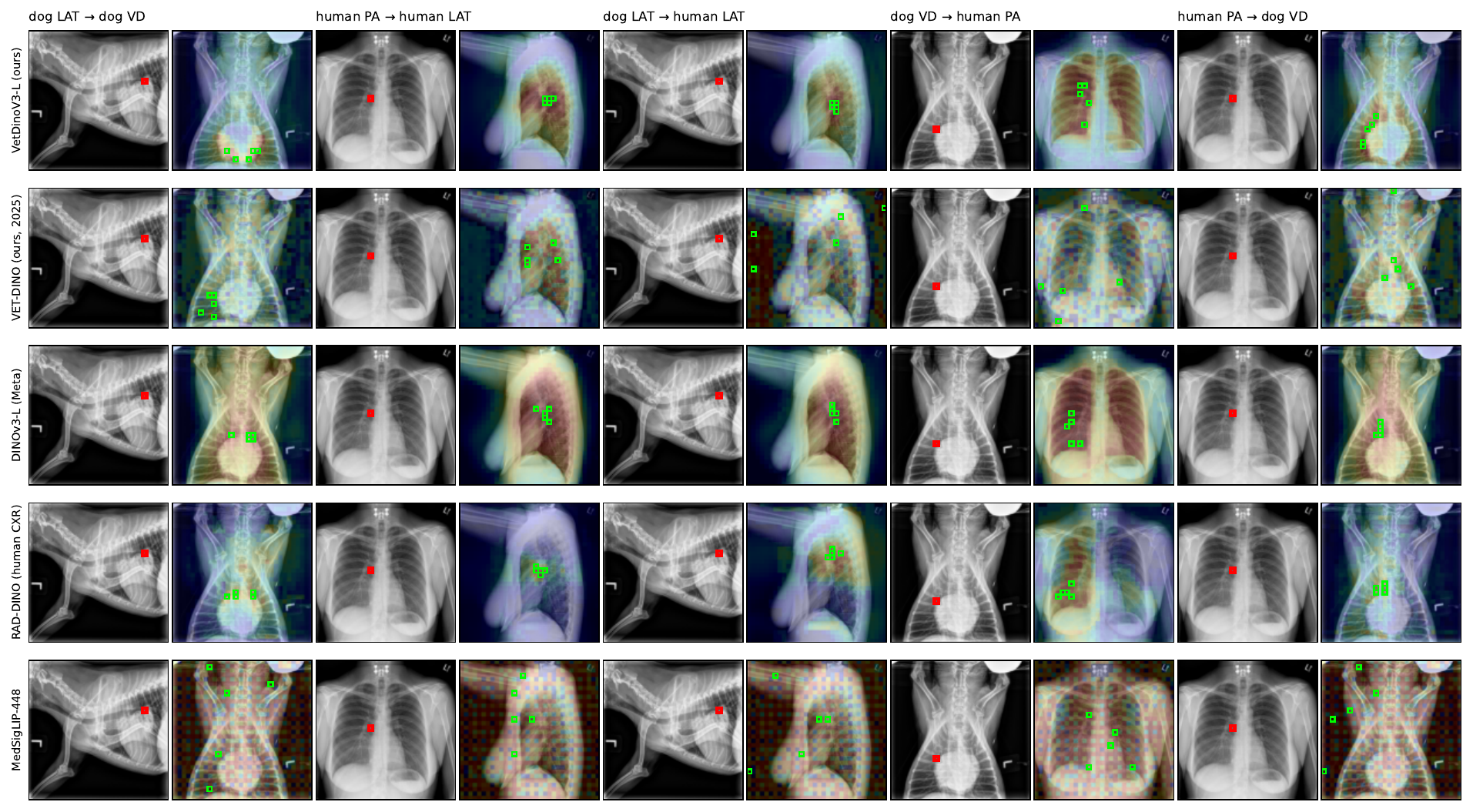}
\caption{\textbf{Lung patch correspondence within and across species}, as in Fig.~\ref{fig:xspecies_heart}.}
\label{fig:xspecies_lung}
\end{figure}

\begin{figure}[ht]
\centering
\includegraphics[width=\textwidth]{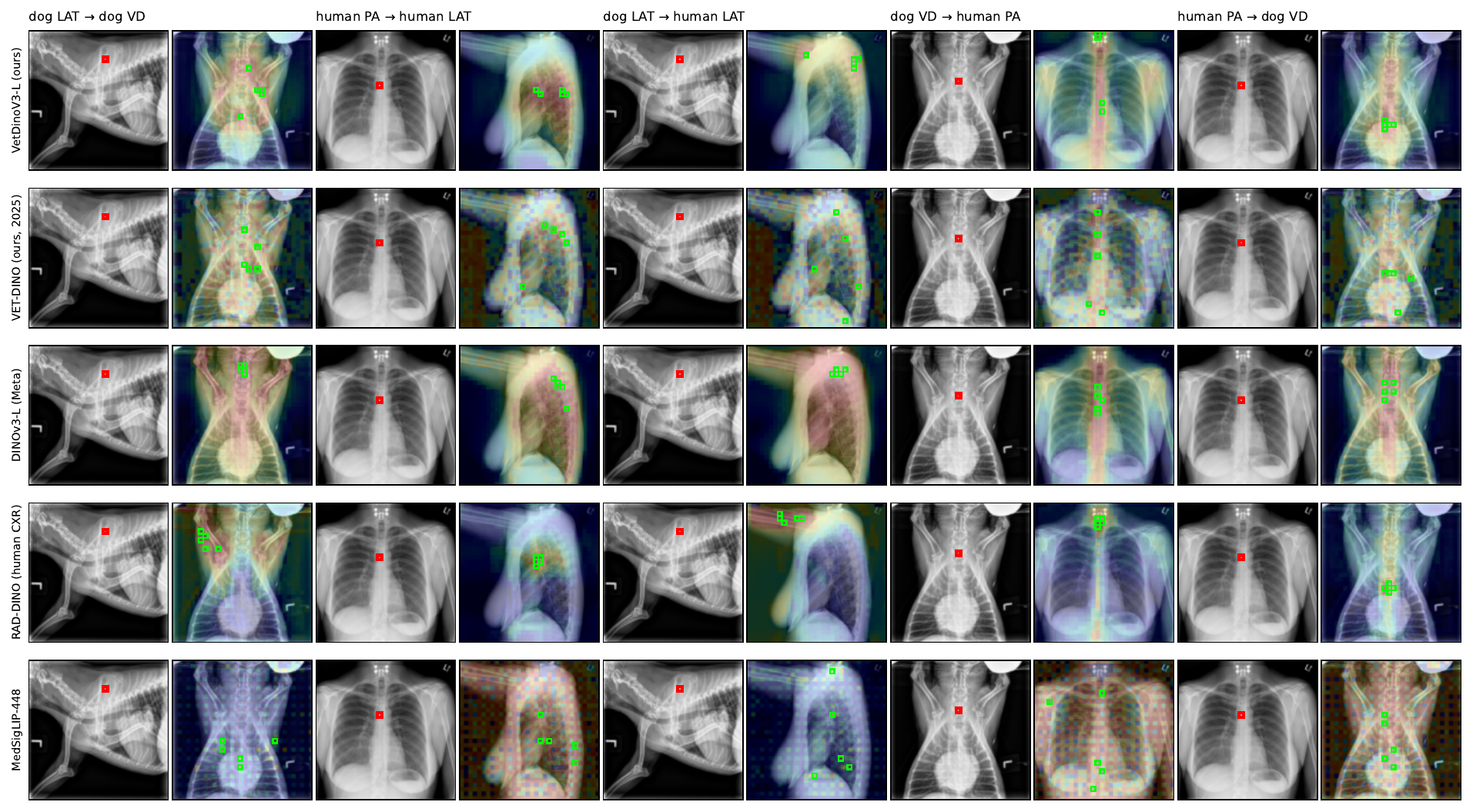}
\caption{\textbf{Spine patch correspondence within and across species}, as in Fig.~\ref{fig:xspecies_heart}.}
\label{fig:xspecies_spine}
\end{figure}

\paragraph{Qualitative examples.} Figs.~\ref{fig:xspecies_heart}--\ref{fig:xspecies_spine} show, for one canine and one human study not selected by score, the cosine similarity of an anchor patch to all patches of the target view for every model. In the cardiac example, VetDINOv3-L concentrates the similarity on the heart in both species, DINOv3-L spreads it over large parts of the thorax, and VET-DINO-L and MedSigLIP produce noisy, grid-like maps.

\paragraph{Limitations.} Human masks come from an automatic frontal-only segmenter, so human lateral views are scored only through cycle consistency. This is a weaker criterion than labelled retrieval, and it is high for all models on large structures such as the lung. The canine and human cohorts are paired by index, not by matched anatomy or body size. The four coarse classes hide finer correspondences such as cardiac chambers. Evaluation uses square resizing, which distorts the aspect ratio identically for all models. MedSigLIP is evaluated through its patch tokens and pooled output only.

\section{Human Radiology: Additional Results}\label{app:human}

\begin{figure}[p]
\centering
\includegraphics[width=\textwidth]{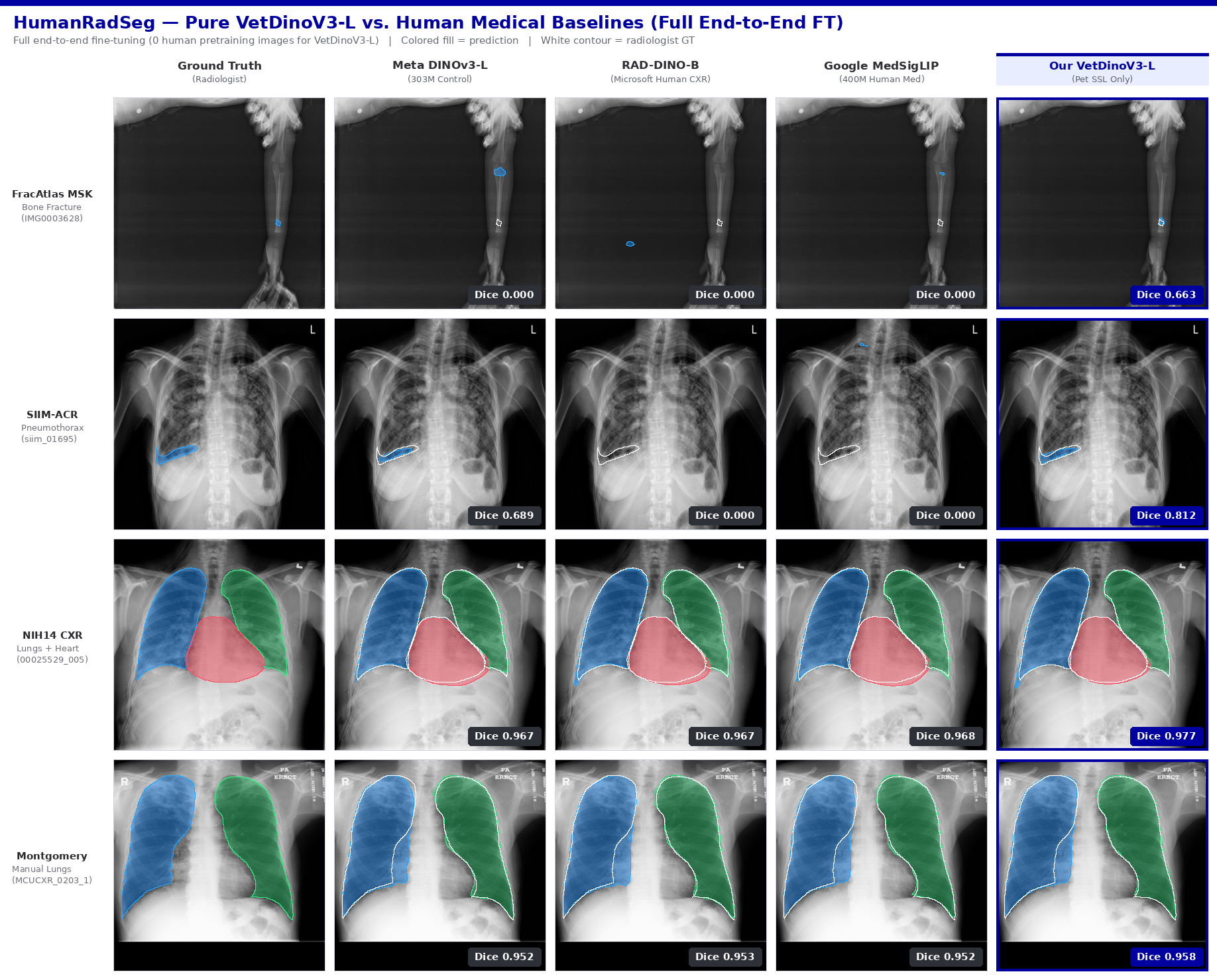}
\caption{\textbf{Human radiograph segmentation with full end-to-end fine-tuning}, same examples and layout as Fig.~\ref{fig:humanseg}.}
\label{fig:humanseg_ft}
\end{figure}

\begin{figure}[p]
\centering
\includegraphics[width=\textwidth]{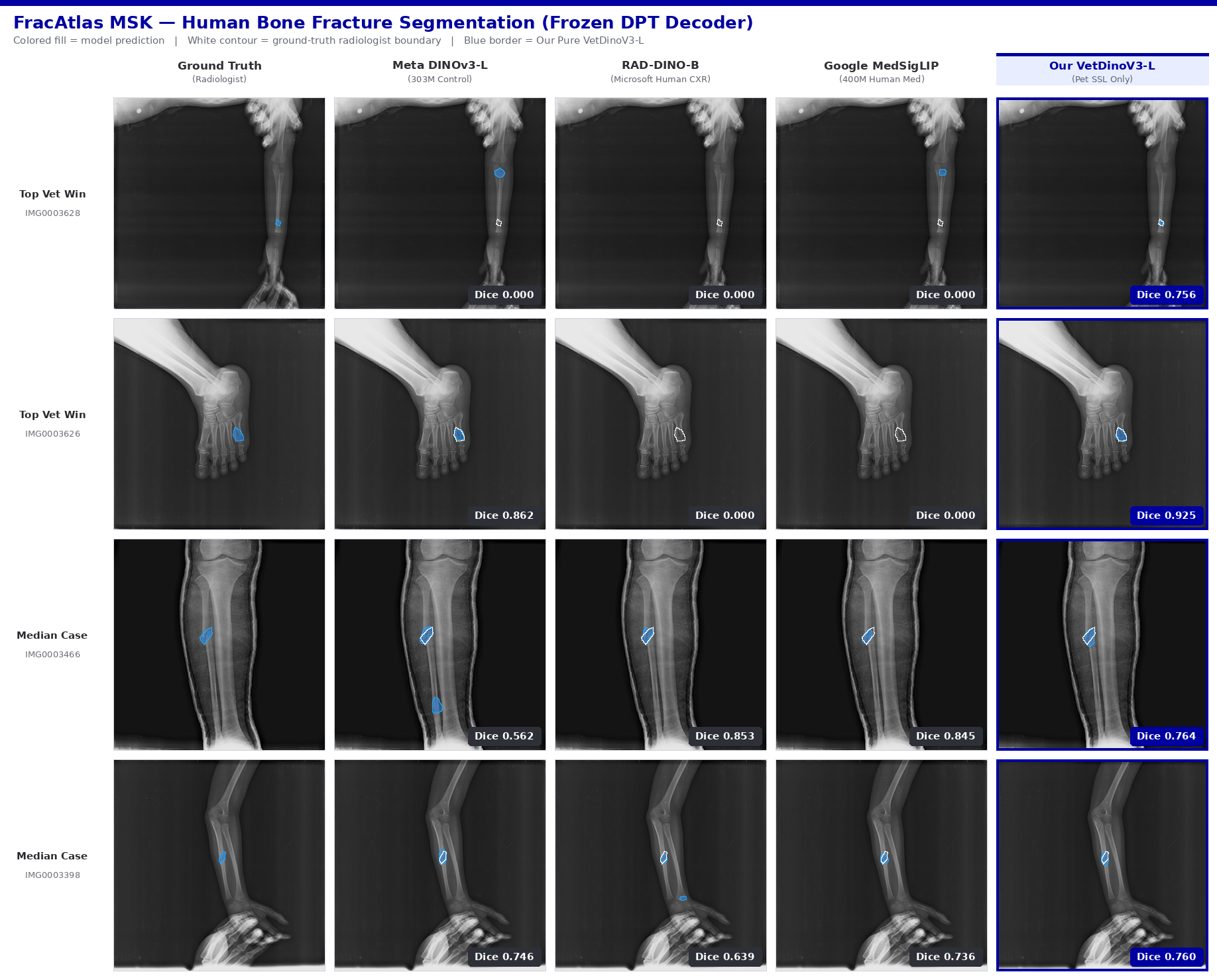}
\caption{\textbf{FracAtlas bone fracture segmentation}, frozen backbone, DPT decoder. Rows 1--2: largest advantage of VetDINOv3-L; rows 3--4: median cases.}
\label{fig:seg_frac_dpt}
\end{figure}

\begin{figure}[p]
\centering
\includegraphics[width=\textwidth]{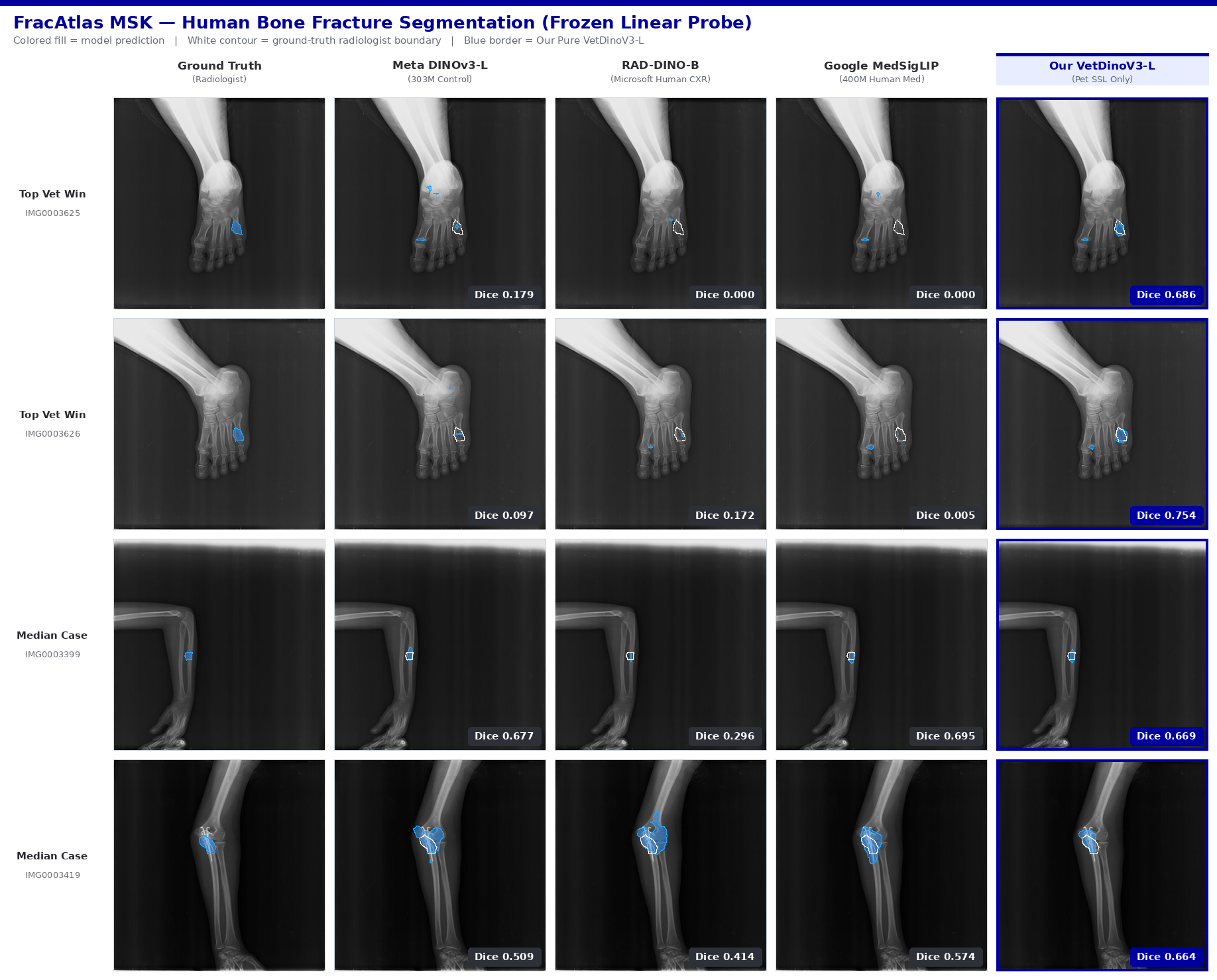}
\caption{\textbf{FracAtlas bone fracture segmentation}, frozen backbone, linear head on the patch tokens. Rows 1--2: largest advantage of VetDINOv3-L; rows 3--4: median cases.}
\label{fig:seg_frac_lin}
\end{figure}

\begin{figure}[p]
\centering
\includegraphics[width=\textwidth]{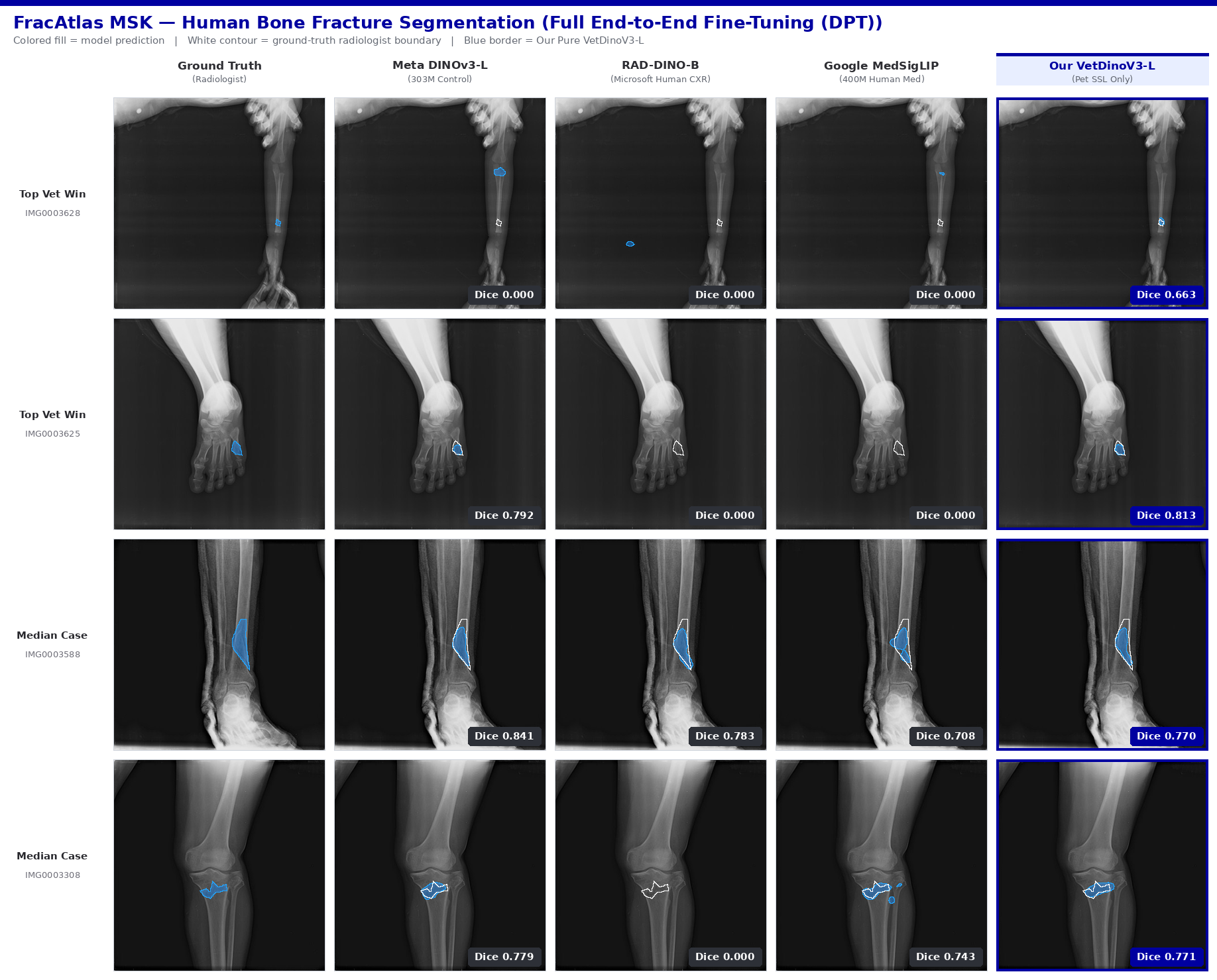}
\caption{\textbf{FracAtlas bone fracture segmentation}, full fine-tuning, DPT decoder. Rows 1--2: largest advantage of VetDINOv3-L; rows 3--4: median cases.}
\label{fig:seg_frac_ft}
\end{figure}

\begin{figure}[p]
\centering
\includegraphics[width=\textwidth]{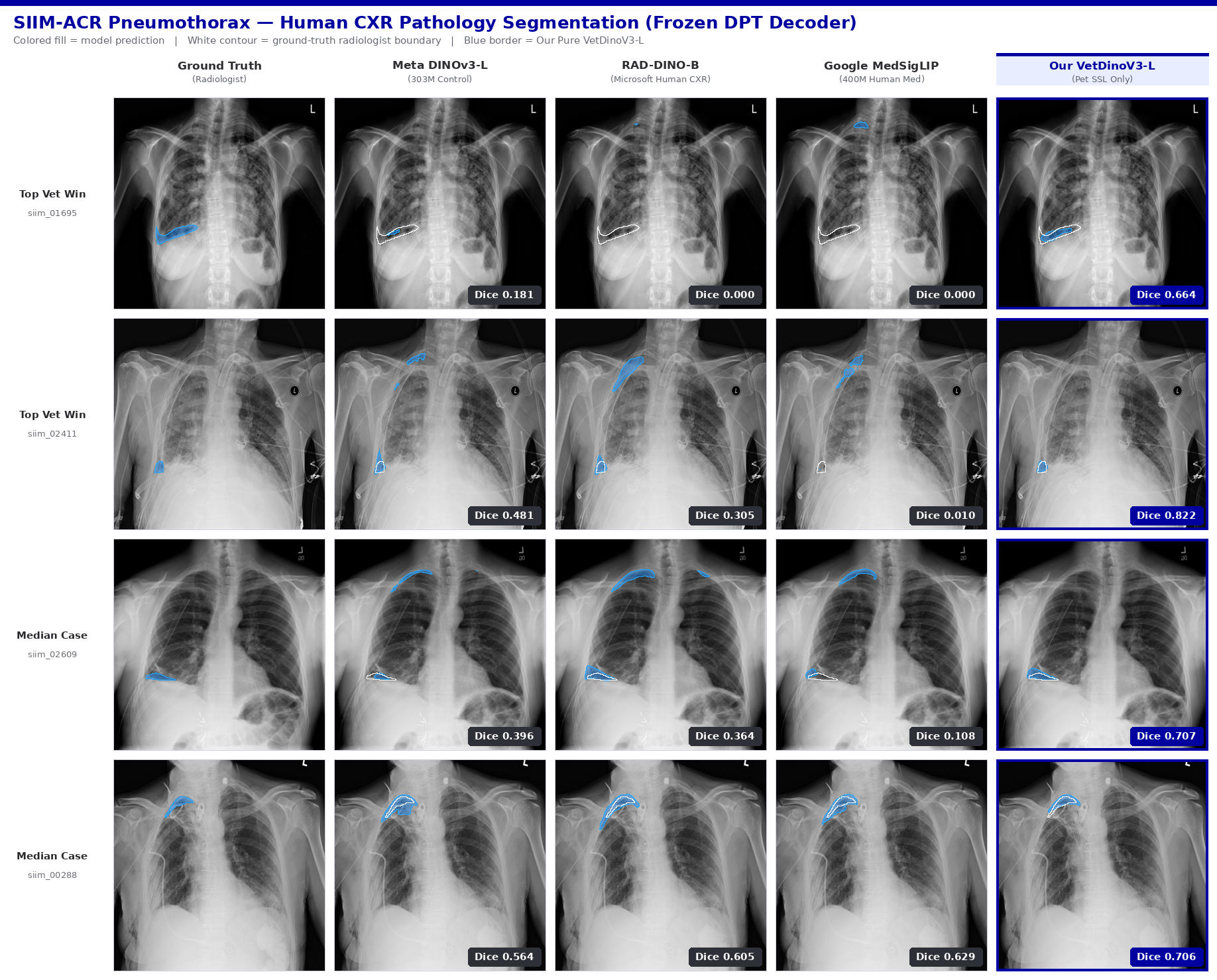}
\caption{\textbf{SIIM-ACR pneumothorax segmentation}, frozen backbone, DPT decoder. Rows 1--2: largest advantage of VetDINOv3-L; rows 3--4: median cases.}
\label{fig:seg_siim_dpt}
\end{figure}

\begin{figure}[p]
\centering
\includegraphics[width=\textwidth]{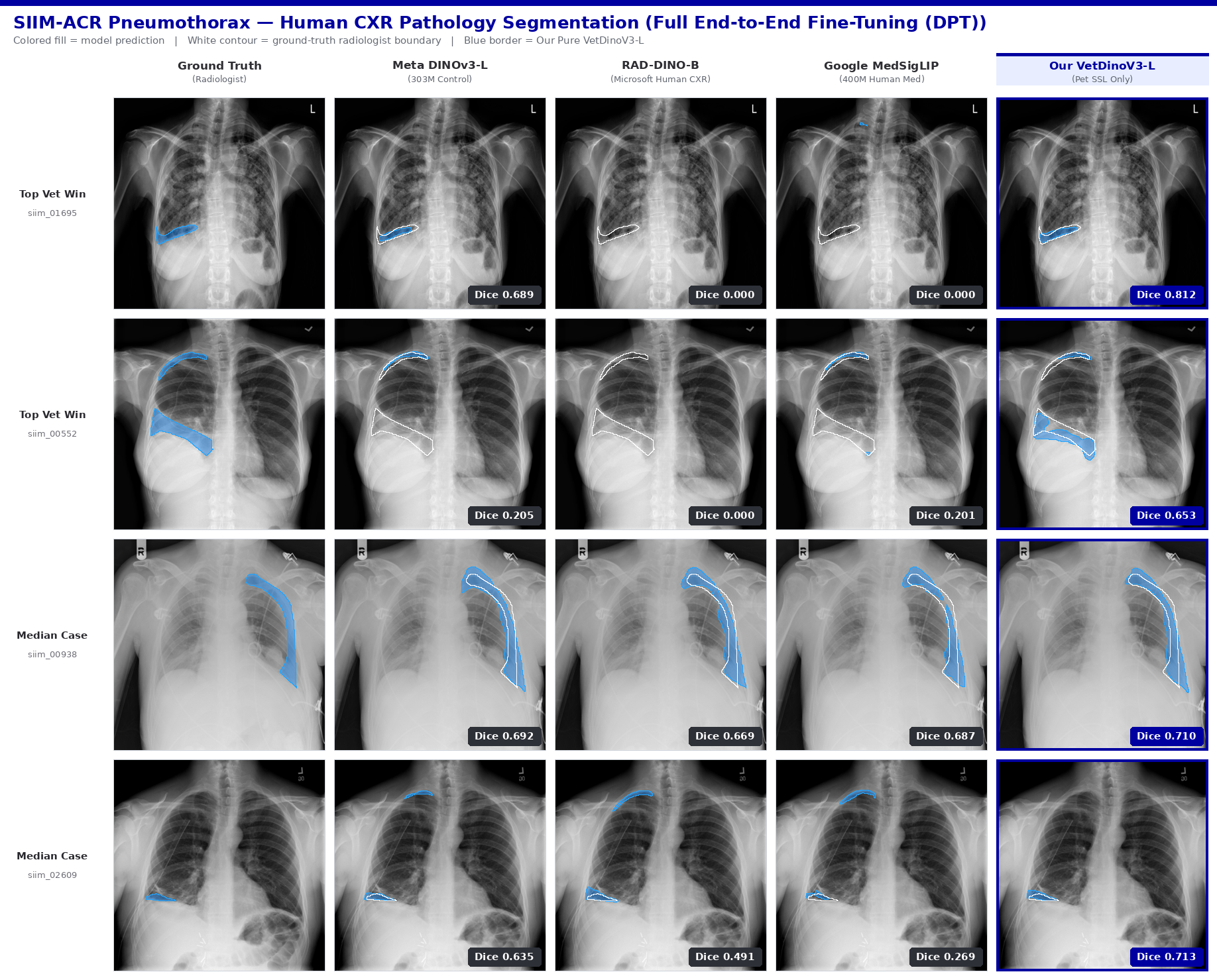}
\caption{\textbf{SIIM-ACR pneumothorax segmentation}, full fine-tuning, DPT decoder. Rows 1--2: largest advantage of VetDINOv3-L; rows 3--4: median cases.}
\label{fig:seg_siim_ft}
\end{figure}

\begin{figure}[p]
\centering
\includegraphics[width=\textwidth]{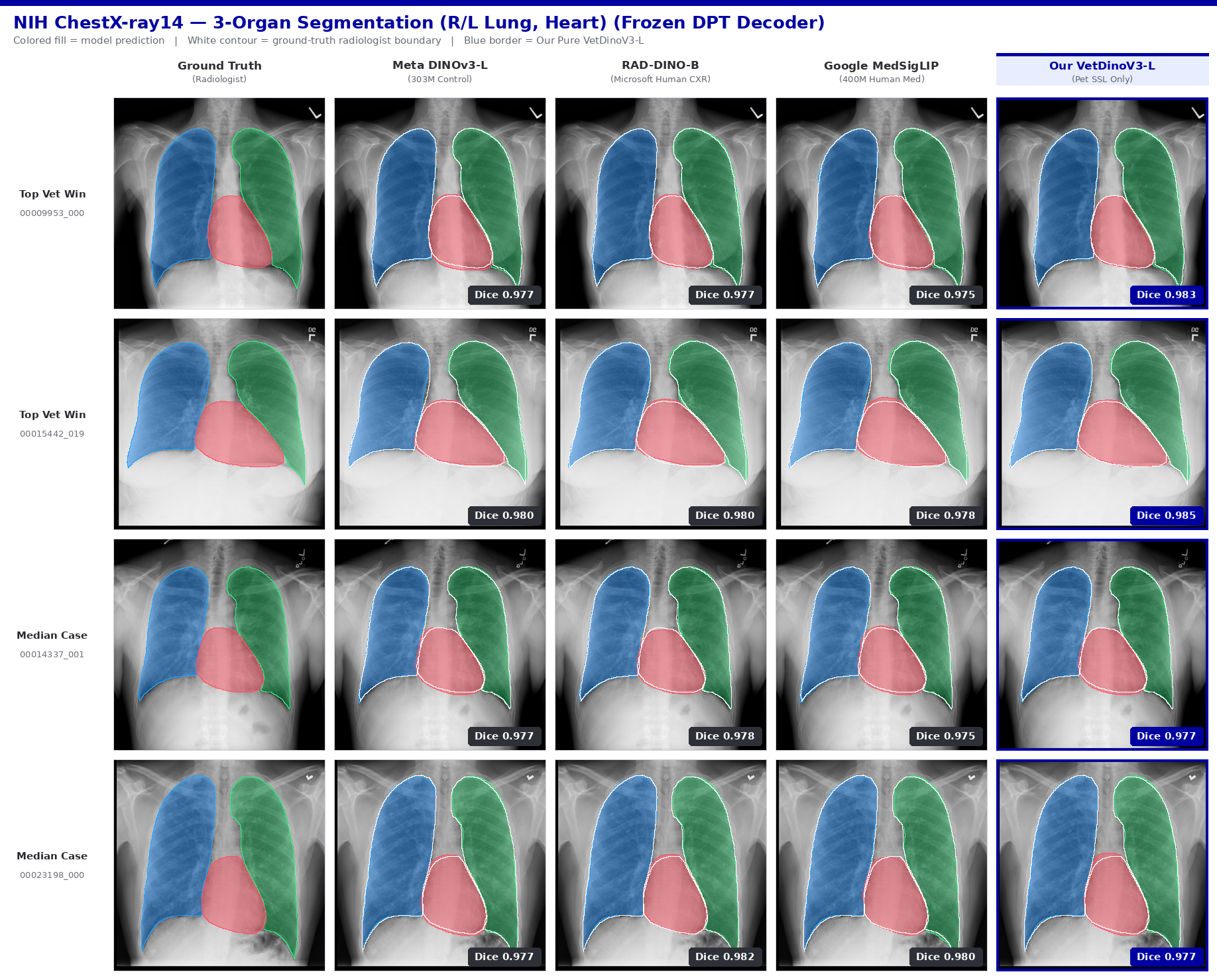}
\caption{\textbf{Lung and heart segmentation on ChestX-ray14} (CheXmask labels), frozen backbone, DPT decoder. Rows 1--2: largest advantage of VetDINOv3-L; rows 3--4: median cases.}
\label{fig:seg_chexmask}
\end{figure}

\begin{figure}[p]
\centering
\includegraphics[width=\textwidth]{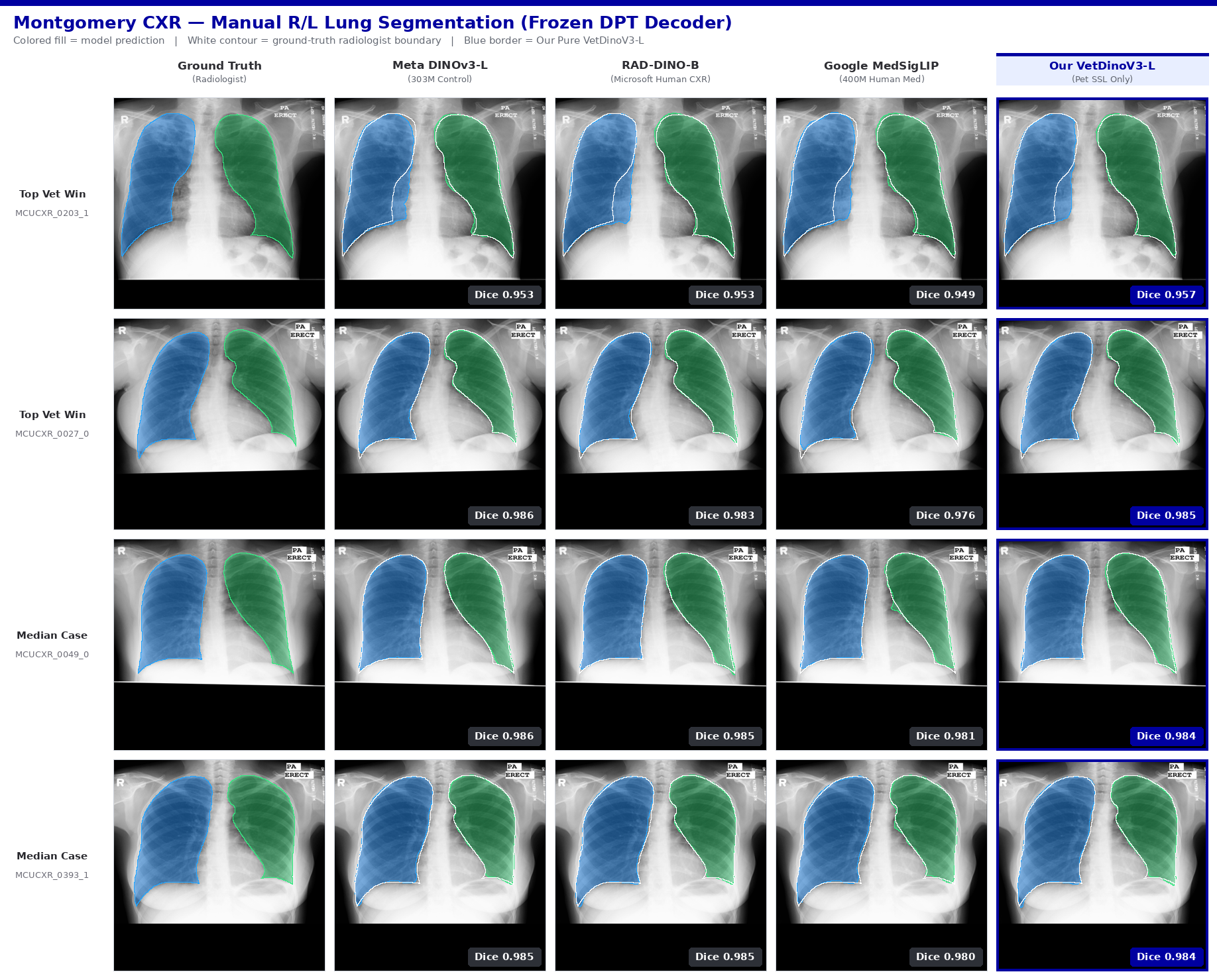}
\caption{\textbf{Lung segmentation on the Montgomery set}, frozen backbone, DPT decoder. Rows 1--2: largest advantage of VetDINOv3-L; rows 3--4: median cases.}
\label{fig:seg_mont}
\end{figure}

\paragraph{Segmentation protocol and examples.} All backbones are evaluated with the same DPT decoder \cite{ranftl2021vision}, either with the backbone frozen or with full end-to-end fine-tuning, and on FracAtlas additionally with a linear head on the frozen patch tokens. For each task, Figs.~\ref{fig:seg_frac_dpt}--\ref{fig:seg_mont} show two examples with the largest advantage of VetDINOv3-L (``Top Vet Win'') and two median cases (``Median Case''). Ground truth is drawn as a white contour, predictions as coloured fill. In the median cases all models produce reasonable masks and the differences are small; the clear advantages appear on small and subtle structures such as fractures and pneumothoraces. Full fine-tuning (Fig.~\ref{fig:humanseg_ft}) narrows some gaps, \eg DINOv3-L recovers the pneumothorax (Dice 0.689), while RAD-DINO and MedSigLIP still miss both the fracture and the pneumothorax of this example.

\begin{figure}[p]
\centering
\includegraphics[width=\textwidth]{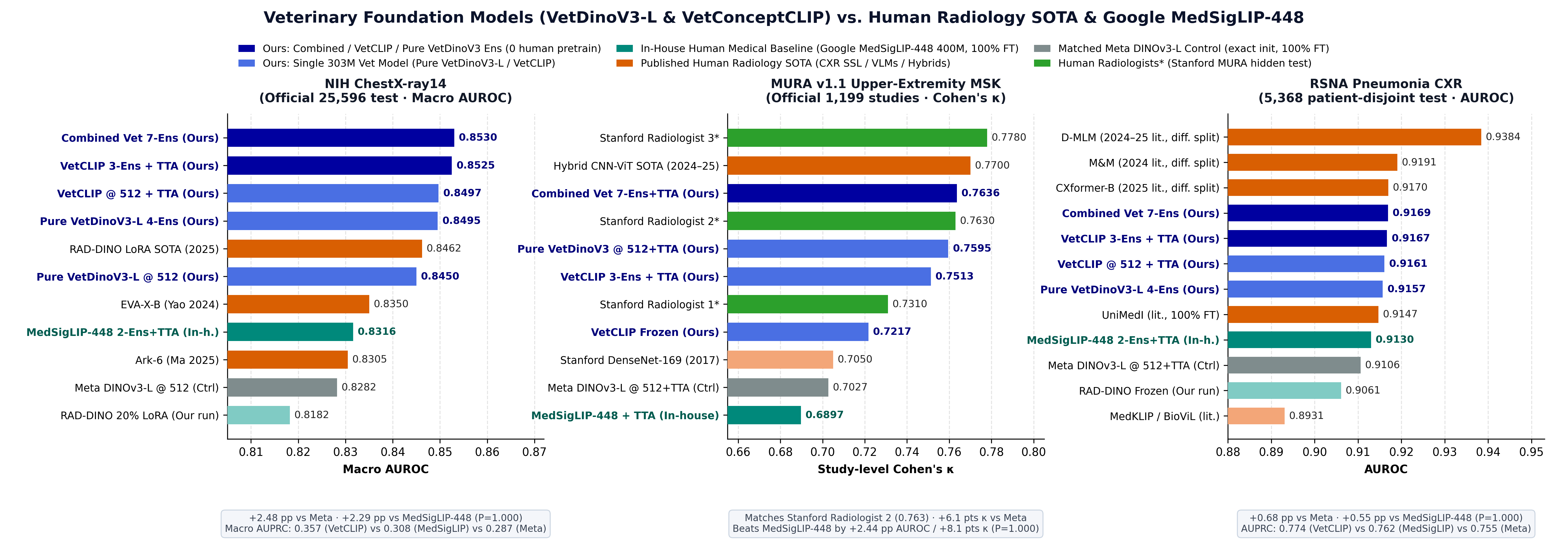}
\caption{\textbf{Veterinary models in the context of published human radiology results} on ChestX-ray14 (macro AUROC), MURA (study-level Cohen's $\kappa$), and RSNA Pneumonia (AUROC). Dark blue: ensembles of our models; light blue: single veterinary models; teal: in-house MedSigLIP-448; grey: DINOv3-L control with identical fine-tuning; orange: published results (``diff.\ split'': different test split); green: Stanford radiologists (MURA hidden test set). Not a matched comparison; see text.}
\label{fig:sota}
\end{figure}

\paragraph{All human benchmark results.} Fig.~\ref{fig:sota} shows all entries behind Table~\ref{tab:human}, including published results and two models that are not part of this paper: a veterinary image--report model (VetCLIP) and ensembles that combine it with VetDINOv3-L (``Combined''). The comparison is not under a matched protocol: our entries partly use ensembles and test-time augmentation, several published values were obtained on different splits, and the radiologist scores on MURA \cite{rajpurkar2017mura} were measured on the hidden test set, whereas we evaluate on the official validation set.

\begin{figure}[p]
\centering
\includegraphics[width=\textwidth]{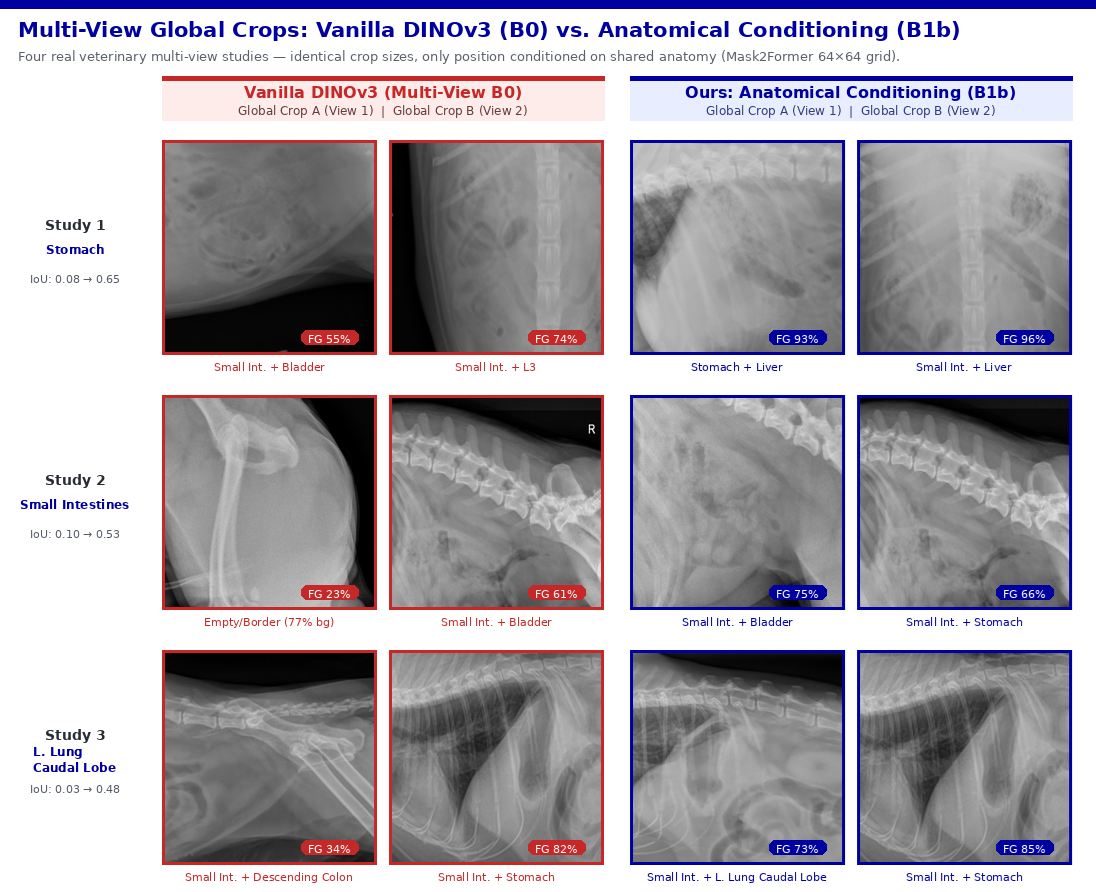}
\caption{\textbf{Global crop pairs from four veterinary multi-view studies.} Left: stock multi-view DINOv3 crops; right: anatomy-conditioned crops. FG: foreground share of the crop; below each crop, its main anatomy from the $64\times64$ anatomy map; left column: target class and anatomy IoU between the two crops (stock $\to$ conditioned).}
\label{fig:crop_examples}
\end{figure}

\paragraph{Anatomy-conditioned crops: examples.} Fig.~\ref{fig:crop_examples} shows the global crop pairs of four veterinary studies with stock multi-view crops and with anatomy-conditioned crops (Sec.~\ref{sec:method}). Crop scale and aspect ratio are identical; only the position is conditioned on an anatomy class present in both views. Stock crops frequently pair unrelated regions or mostly background (\eg 8\% foreground in study 1), whereas conditioned crops show the same anatomy in both views, raising the anatomy IoU between the two crops from 0.03--0.14 to 0.48--0.75 in these examples.

\begin{figure*}[t]
    \centering
    \includegraphics[width=0.8\textwidth]{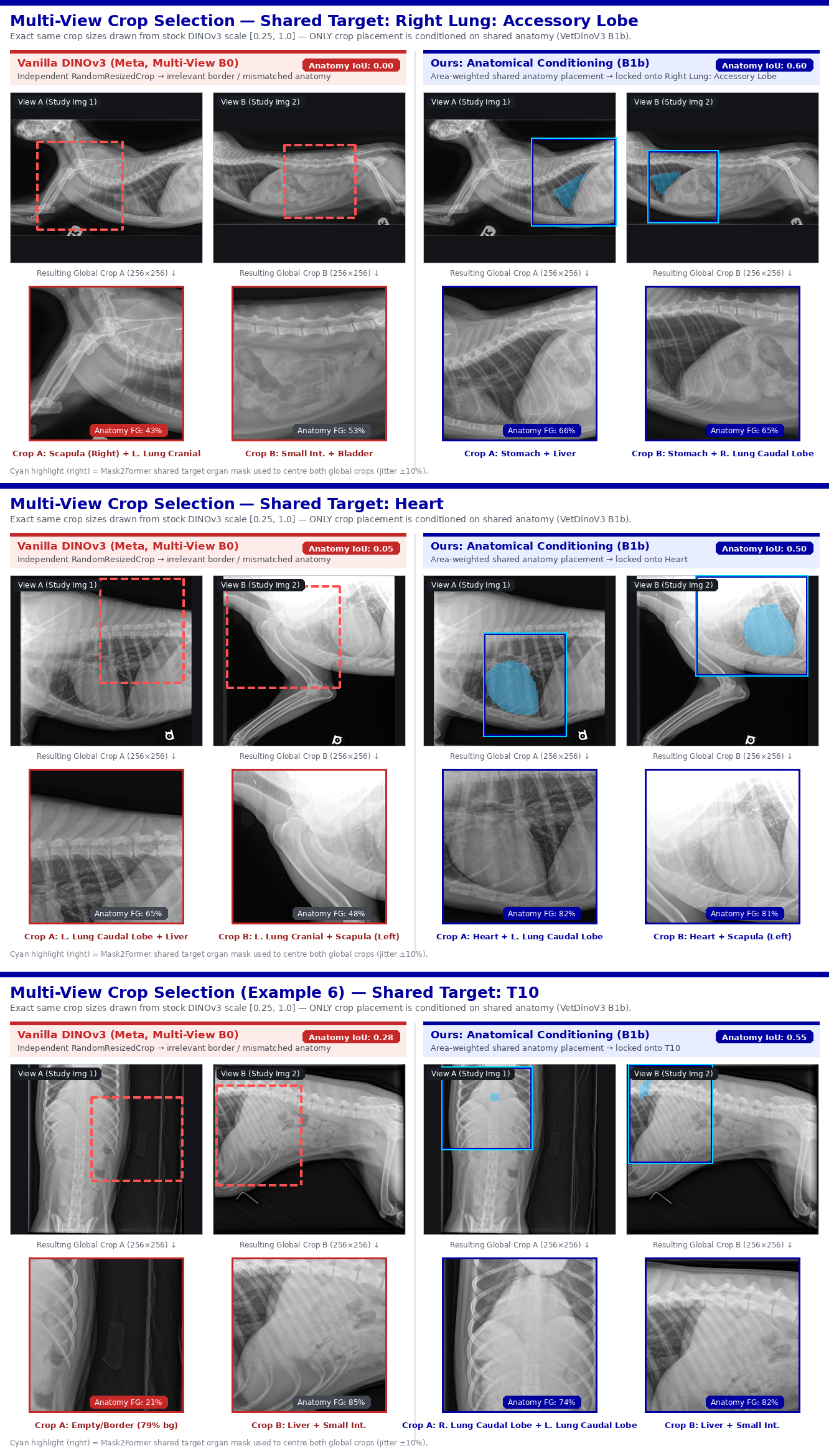}
    \caption{\textbf{Qualitative comparison of multi-view crop selection.}
    Vanilla DINOv3 (left) independently samples random crops across views,
    whereas VetDINOv3 (right) conditions crop placement on shared anatomical 
    structures while preserving the original crop-size distribution.
    Anatomical conditioning improves cross-view anatomical correspondence
    and reduces irrelevant background content. Cyan shows
    the shared anatomical targets.}
    \label{fig:anatomical_crop_selection}
\end{figure*}

\begin{figure*}[p]
    \centering
    \includegraphics[width=0.8\textwidth]{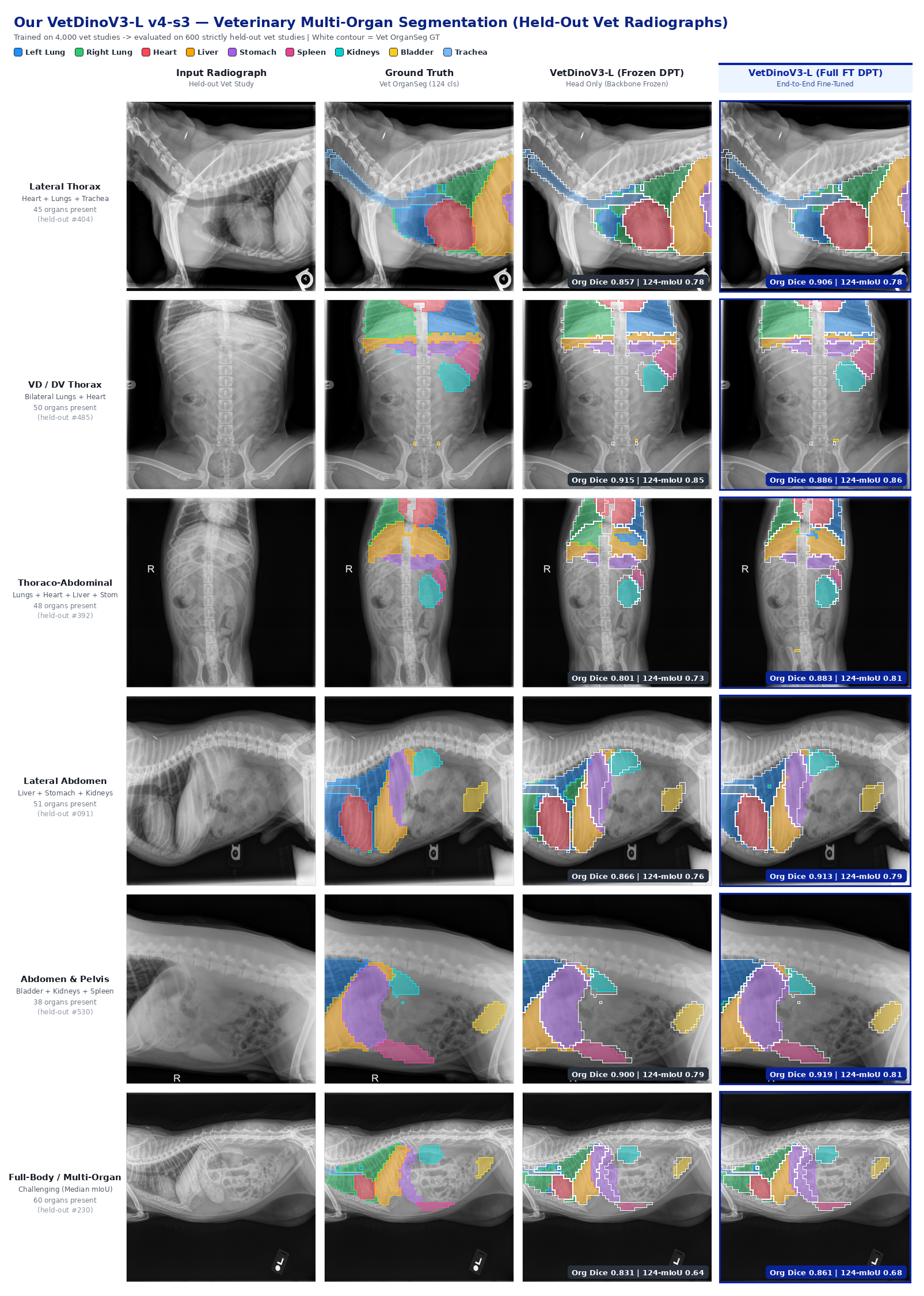}
    \caption{\textbf{Qualitative evaluation of VetDINOv3-L for veterinary 
	multi-organ segmentation on held-out radiographs.}
	From left to right: input radiograph, ground-truth segmentation, 
	predictions using a DPT decoder with a frozen VetDINOv3-L backbone, 
	and predictions after end-to-end fine-tuning. Examples span diverse 
	anatomical regions and radiographic projections, including thoracic, 
	abdominal, and full-body views. Colored overlays denote individual 
	organ classes, while white contours indicate ground-truth boundaries.
	Organ-level Dice and mean intersection over union across 124 classes 
	(mIoU) are reported for each example. End-to-end fine-tuning generally 
	improves segmentation accuracy and anatomical boundary delineation, 
	while the frozen backbone already demonstrates strong anatomical 
	representation capabilities.}
\end{figure*}
\begin{figure*}[p]
    \centering
    \includegraphics[width=0.8\textwidth]{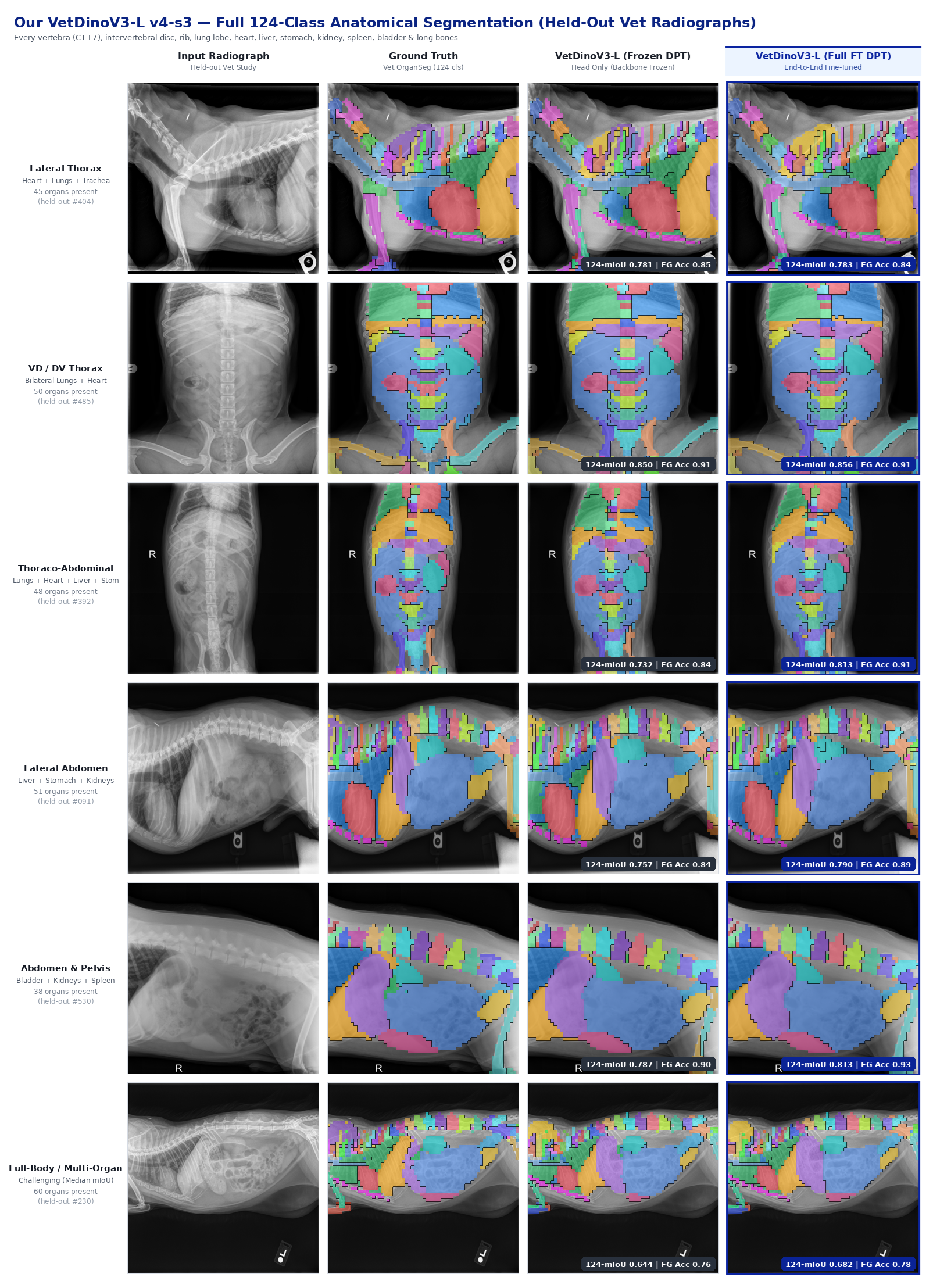}
	\caption{\textbf{Qualitative evaluation of VetDINOv3-L for veterinary 
	multi-organ segmentation on held-out radiographs.}
	From left to right: input radiograph, ground-truth segmentation, 
	predictions using a DPT decoder with a frozen VetDINOv3-L backbone, 
	and predictions after end-to-end fine-tuning. Examples span diverse 
	anatomical regions and radiographic projections, including thoracic, 
	abdominal, and full-body views. Colored overlays denote individual 
	organ classes, while white contours indicate ground-truth boundaries.
	Organ-level Dice and mean intersection over union across 124 classes 
	(mIoU) are reported for each example. End-to-end fine-tuning generally 
	improves segmentation accuracy and anatomical boundary delineation, 
	while the frozen backbone already demonstrates strong anatomical 
	representation capabilities.}
    \label{fig:seg_qualitative}
\end{figure*}

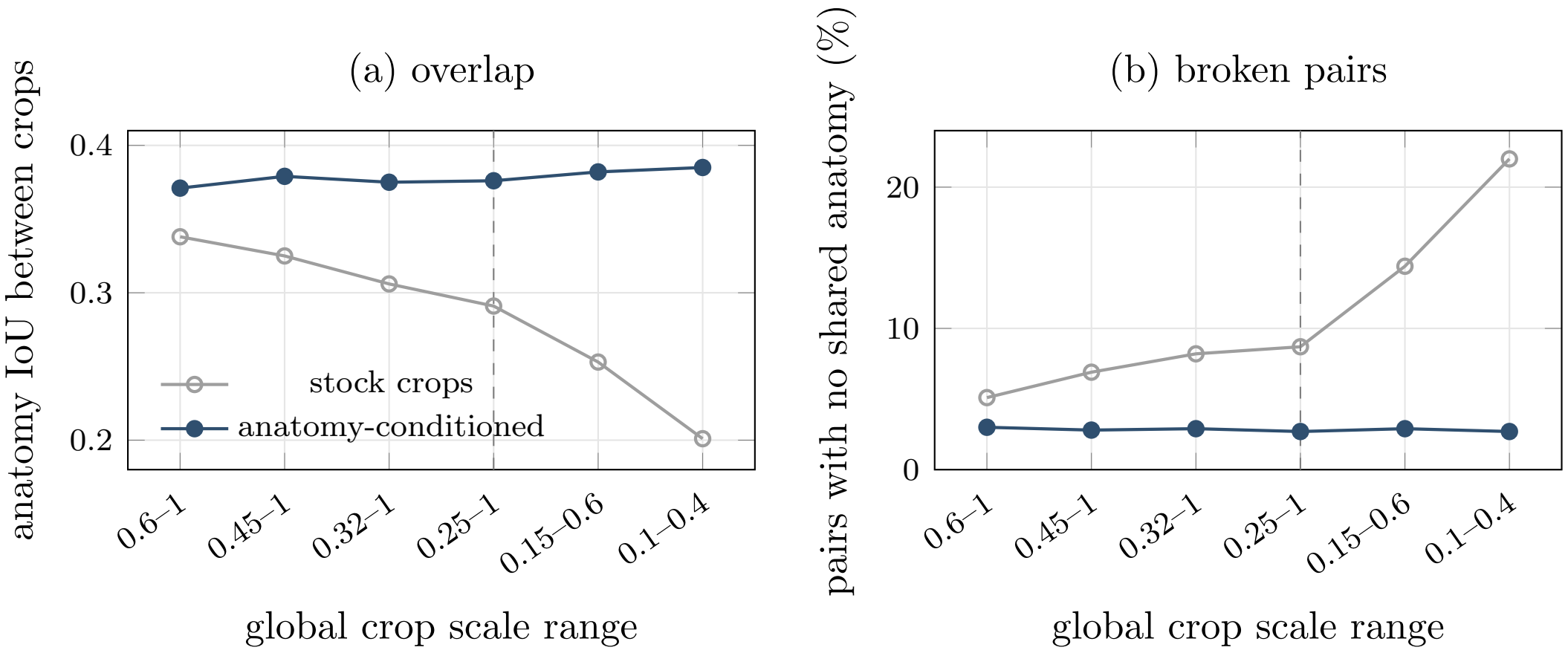
\begin{figure}[t]
\centering
\begin{tikzpicture}
\begin{groupplot}[
    group style={group size=2 by 1, horizontal sep=1.6cm},
    width=0.47\linewidth, height=4.6cm,
    symbolic x coords={a,b,c,d,e,f},
    xtick=data,
    xticklabels={{0.6--1},{0.45--1},{0.32--1},{0.25--1},{0.15--0.6},{0.1--0.4}},
    xticklabel style={rotate=35, anchor=north east, font=\scriptsize},
    yticklabel style={font=\scriptsize},
    xlabel={global crop scale range},
    label style={font=\small},
    grid=major, grid style={gray!20},
    every axis plot/.append style={thick, mark size=1.8pt},
    legend style={font=\scriptsize, draw=none, fill=none},
  ]
  \nextgroupplot[
      ylabel={anatomy IoU between crops},
      ymin=0.18, ymax=0.41,
      title={\small (a) overlap},
      legend pos=south west,
    ]
    \addplot[stockc, mark=o] coordinates
      {(a,0.338) (b,0.325) (c,0.306) (d,0.291) (e,0.253) (f,0.201)};
    \addplot[condc, mark=*] coordinates
      {(a,0.371) (b,0.379) (c,0.375) (d,0.376) (e,0.382) (f,0.385)};
    \legend{stock crops, anatomy-conditioned}
    \draw[dashed, gray] (axis cs:d,0.18) -- (axis cs:d,0.41);
  \nextgroupplot[
      ylabel={pairs with no shared anatomy (\%)},
      ymin=0, ymax=24,
      title={\small (b) broken pairs},
    ]
    \addplot[stockc, mark=o] coordinates
      {(a,5.1) (b,6.9) (c,8.2) (d,8.7) (e,14.4) (f,22.0)};
    \addplot[condc, mark=*] coordinates
      {(a,3.0) (b,2.8) (c,2.9) (d,2.7) (e,2.9) (f,2.7)};
    \draw[dashed, gray] (axis cs:d,0) -- (axis cs:d,24);
\end{groupplot}
\end{tikzpicture}
\caption{\textbf{Anatomy-conditioned global crops prevent meaningless pairs.} For two radiographs of the same study, we draw the two global crops either with stock DINO random resized crops or centred on an
anatomy class present in both views (area-weighted class choice, centre jitter 0.1; crop size
unchanged).
}
\label{fig:anatcrops}
\end{figure}

\section{Shared Anatomy, Separate Species}\label{app:cross_spec}
\paragraph{Within species.} VetDINOv3-L improves canine LAT$\to$VD retrieval over its initialisation by 12.1 points [+9.6, +14.5] and over both human-radiology models by 28--31 points, and is on par with DINOv3-L from VD to LAT (Table~\ref{tab:xspecies}). This view invariance carries over to humans: heart patches of a PA view sent to the lateral and back return to the heart in 59.1\% of cases, against 33.7\% for RAD-DINO, which was trained on human chest radiographs. A lateral from a different patient gives the same score (0.603), so this reflects a consistent anatomical code, not patient matching.

\paragraph{Across species.} Human heart patches find the canine heart more often with VetDINOv3-L than with any other model, in both canine views. Canine heart patches sent to a human lateral and back return to the canine heart in 84.4\% of cases (DINOv3-L 55.5\%, RAD-DINO 28.6\%). The advantage is not universal: matching a canine anchor into a human frontal view, RAD-DINO's training domain, works better with RAD-DINO (from VD) and DINOv3-L (from LAT). A nearest-centroid classifier fitted on canine organ embeddings labels human organs with 0.976 balanced accuracy (DINOv3-L 0.933, RAD-DINO 0.869).

\paragraph{Anatomy is shared, species is separated.} Unlike the patch tokens, the class token separates the species almost completely: the cosine between canine and human class-token centroids is 0.06 for VetDINOv3-L, against 0.86 for DINOv3-L. VetDINOv3-L thus encodes \emph{which organ} a region shows in a largely species-agnostic local code and \emph{which species and study} an image belongs to in its global token, which is consistent with its transfer to the human benchmarks in Sec.~\ref{sec:human}.

\begin{table}[t]
\centering
\small
\setlength{\tabcolsep}{4pt}
\caption{\textbf{Cardiac patches retrieve the heart across views and across species.} Heart patch top-1 retrieval: share of cardiac anchor patches whose most similar patch in the target image is cardiac (710 canine and 710 human studies). $^\dagger$Cycle consistency, as the target view is unlabelled. Paired 95\% CIs in App.~\ref{app:xspecies}, Table~\ref{tab:xspecies_delta}. \textbf{Bold} indicates best per row.}
\label{tab:xspecies}
\begin{tabular}{@{}lcccccc@{}}
\toprule
anchor $\to$ target & \shortstack{VetDINOv3\\-L (ours)} & \shortstack{DINOv3\\-L} & \shortstack{VET-\\DINO-L} & \shortstack{RAD-\\DINO B} & \shortstack{Med-\\SigLIP} & chance \\
\midrule
\multicolumn{7}{@{}l}{\textit{Within species}}\\
Dog LAT$\to$VD                          & \textbf{.369} & .248 & .101 & .060 & .088 & .042 \\
Dog VD$\to$LAT                          & .242 & .242 & .086 & .151 & \textbf{.267} & .039 \\
Human PA$\to$LAT$\to$PA$^\dagger$       & \textbf{.591} & .422 & .296 & .337 & .184 & .074 \\
\midrule
\multicolumn{7}{@{}l}{\textit{Across species}}\\
Dog VD$\to$Human PA                     & .408 & .385 & .187 & \textbf{.451} & .367 & .074 \\
Human PA$\to$Dog VD                     & \textbf{.415} & .282 & .172 & .352 & .086 & .042 \\
Dog LAT$\to$Human PA                    & .253 & \textbf{.346} & .123 & .124 & .119 & .074 \\
Human PA$\to$Dog LAT                    & \textbf{.270} & .183 & .077 & .160 & .069 & .039 \\
Dog LAT$\to$Hum.\ LAT$\to$Dog LAT$^\dagger$ & \textbf{.844} & .555 & .158 & .286 & .084 & .039 \\
\bottomrule
\end{tabular}
\end{table}

\begin{figure}[t]
\centering
\includegraphics[width=\textwidth]{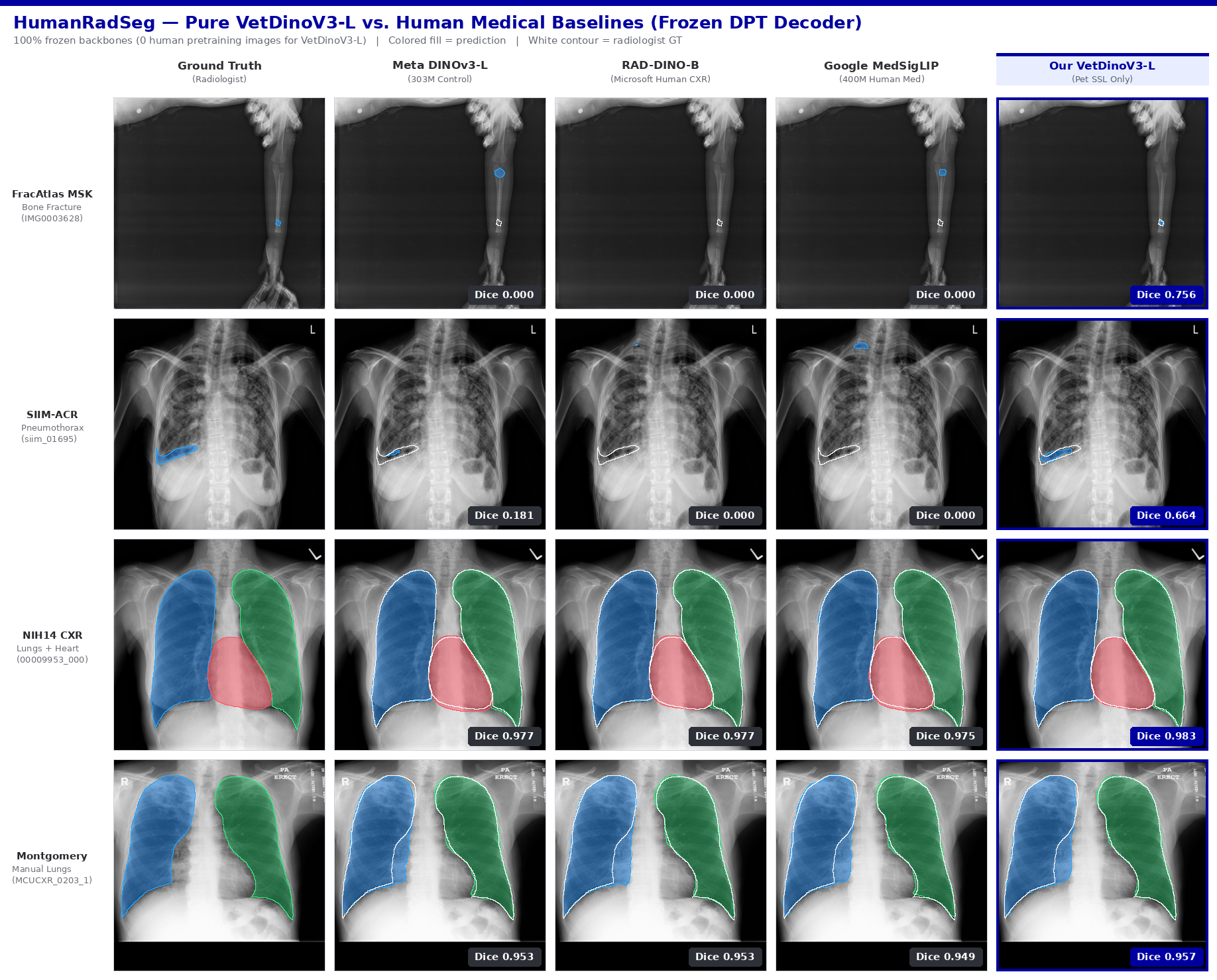}
\caption{\textbf{Human radiograph segmentation with frozen backbones} (DPT decoder). Columns: radiologist ground truth, DINOv3-L, RAD-DINO-B, MedSigLIP, and VetDINOv3-L, which has seen no human radiographs in pretraining. Coloured fill: prediction; white contour: ground truth; per-image Dice in the corner. Rows: FracAtlas bone fracture, SIIM-ACR pneumothorax, ChestX-ray14 lungs and heart (CheXmask), Montgomery lungs. Selected examples; median cases in App.~\ref{app:human}.}
\label{fig:humanseg}
\end{figure}

\end{document}